\documentclass[12pt]{article}
\usepackage[utf8]{inputenc}
\usepackage[T1]{fontenc}
\usepackage{amsmath,amsthm,amssymb,amsfonts}
\usepackage{mathtools}
\usepackage{bm}
\usepackage{graphicx}
\usepackage{subcaption}
\usepackage{float}
\usepackage{placeins}
\usepackage{booktabs,multirow,array}
\usepackage{enumitem}
\usepackage{natbib}
\usepackage{xcolor}
\usepackage[a4paper, left=2cm, right=2cm, top=2.4cm, bottom=2.4cm]{geometry}
\usepackage[protrusion=false,expansion=true]{microtype}
\usepackage[title]{appendix}
\usepackage{tikz}
\usetikzlibrary{arrows.meta,positioning}
\usepackage[parfill]{parskip}
\usepackage{algorithm}
\usepackage[noend]{algpseudocode}
\algrenewcommand\algorithmicrequire{\textbf{Input:}}
\algrenewcommand\algorithmicensure{\textbf{Output:}}
\usepackage{setspace}
\usepackage[colorlinks,linkcolor=red,anchorcolor=blue,citecolor=blue,urlcolor=blue]{hyperref}
\usepackage{bookmark}
\usepackage[capitalize,noabbrev]{cleveref}

\theoremstyle{plain}
\newtheorem{theorem}{Theorem}[section]
\newtheorem{lemma}[theorem]{Lemma}
\newtheorem{proposition}[theorem]{Proposition}
\newtheorem{corollary}[theorem]{Corollary}
\theoremstyle{definition}
\newtheorem{definition}[theorem]{Definition}
\newtheorem{assumption}[theorem]{Assumption}

\theoremstyle{remark}

\newcommand{\E}{\mathbb{E}}
\newcommand{\R}{\mathbb{R}}

\newcommand{\Var}{\operatorname{Var}}

\newcommand{\diag}{\operatorname{diag}}

\newcommand{\Cov}{\operatorname{Cov}}

\DeclareMathOperator*{\argmin}{arg\,min}

\newcommand{\I}{\mathbb{I}}
\newcommand{\se}{\widehat{\mathrm{se}}}
\newcommand{\Gs}{\mathcal{G}}
\newcommand{\Pg}{\mathsf{P}}

\newif\ifshowrevisions
\showrevisionstrue
\definecolor{revisionred}{RGB}{190,25,25}
\newcommand{\revisioncolor}{\ifshowrevisions\color{revisionred}\fi}

\newif\ifinstruction
\instructiontrue

\title{\Large{\textbf{Statistical Inference for Prompt-Dependent Pareto Ranking in Multi-Objective LLM Evaluation}}}
\author{
    Xiuqi Han\textsuperscript{1}\quad
    Yuantong Li\textsuperscript{2}\quad
    Zhan Li\textsuperscript{2}\quad
    Peng Wu\textsuperscript{2}\quad
    Will Wei Sun\textsuperscript{1,2}%
    \thanks{Corresponding author. Daniels School of Business,
    Purdue University. Email: \texttt{sun244@purdue.edu}.}
    \\[0.6em]
    \normalsize
    \textsuperscript{1}Purdue University
    \qquad
    \textsuperscript{2}Meta AI
}

\date{}

\begin{document}
\maketitle

\begin{abstract}
Large language models (LLMs) are increasingly evaluated across
competing objectives, such as helpfulness, accuracy, and
conciseness. The trade-offs among these objectives can vary
substantially across prompts, and sampling uncertainty can
fundamentally alter which models appear Pareto-optimal.
We develop a statistical framework for prompt-dependent Pareto
ranking in multi-objective LLM evaluation from noisy, vector-valued
pairwise comparisons. We introduce a prompt-dependent multivariate Bradley--Terry
model that captures prompt heterogeneity and cross-objective
dependence through Ising-type interactions. We show that these
interactions can reverse the ordering of models implied by their
latent abilities, motivating a ranking target based on
prompt-specific average-win probabilities. Statistical inference
for this target is challenging because the scores are nonlinear
functions of the underlying parameters, and Pareto membership
depends discontinuously on the signs of many correlated score
differences. We establish the asymptotic distribution of the
estimated score differences and construct simultaneous
confidence intervals across all model pairs and objectives.
Building on these results, we develop a Pareto certification
procedure that classifies models as certified non-dominated,
certified dominated, or unresolved. The procedure provides
asymptotically valid inner and outer confidence sets for the
prompt-specific Pareto frontier. An application to UltraFeedback reveals
prompt-dependent trade-offs between helpfulness and conciseness
and illustrates how uncertainty quantification distinguishes
statistically supported Pareto-optimal models from those whose
frontier membership remains uncertain.
\end{abstract}
\noindent%

\doublespacing
\section{Introduction}\label{sec:intro}

Pairwise human-preference evaluation has become a central mechanism for comparing large language models (LLMs). Arena-style platforms collect side-by-side comparisons of responses and aggregate them into public leaderboards, often using Bradley--Terry or Elo-type procedures \citep{bradley1952rank,luce1959individual,chiang2024chatbotarena}. These leaderboards are easy to interpret, but they compress a multi-dimensional evaluation problem into a single scalar ranking. A model can be strong at mathematical reasoning but weak at safety-sensitive instruction following; another can be concise and low cost but less factual. A single global leaderboard does not reveal these tradeoffs.

The problem is further complicated by prompt heterogeneity: a model that wins on creative writing may lose on symbolic reasoning, and a low-cost model may suffice for simple classification but not for long-horizon agentic tasks. Prompt-to-Leaderboard (P2L) addresses this by learning a map from a prompt to a vector of Bradley--Terry coefficients \citep{frick2025prompt}, turning the question from ``Which model is best overall?'' to ``Which model is best for this prompt?'' However, existing prompt-dependent ranking methods remain primarily scalar: each comparison produces a single preference vote, resulting in a one-dimensional leaderboard for each prompt.

At the same time, fine-grained evaluation frameworks recognize that LLM quality cannot be summarized by one label. HELM evaluates models across many scenarios and metrics, FLASK reports skill-level scores for each instruction \citep{liang2023helm,ye2024flask}, and reward-model benchmarks compare across chat, reasoning, and safety categories \citep{lambert2024rewardbench}. These works provide richer measurements but leave open a statistical question: how should models be ranked, and uncertainty quantified, once each comparison carries several objectives? Averaging hides tradeoffs, fitting one Bradley--Terry model per objective ignores their dependence, and separate leaderboards give no statistically principled Pareto frontier.

This paper addresses that question. 
Our input is the outcome of each paired comparison, in which two models, systems, or agentic workflows are compared on several objectives for a given prompt, yielding a vector of objective-wise wins and losses. The objectives may be semantic criteria such as correctness or conciseness, operational criteria such as latency and cost, or skills from a fine-grained protocol. The target is a prompt-specific average-win profile: for every model and objective, the probability that the model beats a uniformly drawn opponent on that objective at the prompt. The uniform opponent defines the averaging in the target; it does not require the observed comparisons to sample model pairs uniformly. From this profile one can form objective-wise or weighted leaderboards, Pareto frontiers, and uncertainty statements on their pairwise gaps.

The central modeling difficulty is that objective-wise comparison outcomes are not independent. If a model wins on reasoning, it may be more likely to win on correctness; if it wins on helpfulness, it may be less likely to win on conciseness; if a high-cost workflow wins on accuracy, it may lose on latency. Treating each objective independently can therefore produce miscalibrated inference. 
We consider a prompt-dependent multivariate Bradley--Terry model, in which every objective has its own prompt-dependent latent ability, and an Ising-type interaction matrix $W$, shared across models and prompts, records which objectives tend to be won or lost together and which trade off. With a single objective the model is the usual prompt-dependent Bradley--Terry model, and when the interactions vanish it reduces to independent objective-wise models. Ignoring this dependence can distort joint uncertainty quantification, particularly when conclusions require simultaneous statements across objectives, and a scalar leaderboard hides that a model may lie on a tradeoff frontier rather than being globally superior.

Modeling dependence across objectives introduces a fundamental technical challenge in defining the appropriate ranking target. In the scalar Bradley--Terry model, rankings by latent abilities and average win probabilities coincide. Once objectives interact, however, the latent ability gap represents only the baseline term in the conditional log-odds of winning, and the resulting ranking can reverse the ordering induced by marginal win probabilities (Proposition~\ref{prop:order}). We therefore define the ranking target through the prompt-specific average-win profile, which measures each model's probability of beating a uniformly drawn opponent on each objective at a given prompt. Since these probabilities can vary substantially across prompts, both the objective-wise rankings and the Pareto frontier are inherently prompt-dependent. Our framework accommodates such heterogeneity through a single fitted model, allowing us to identify which models are Pareto-optimal \emph{for a given prompt}.

Having defined the prompt-specific Pareto frontier, a second fundamental
statistical challenge arises in determining which conclusions about frontier
membership are supported by the data. Even when the average-win profiles
are estimated accurately, small estimation errors can substantially alter
the estimated frontier because Pareto membership is a discontinuous
function of the underlying scores. For example, when one model outperforms
another on all but one objective, a small perturbation in the remaining
objective can change their dominance relationship. Moreover, establishing
Pareto optimality requires examining multiple, highly correlated comparisons
across models and objectives. The objective on which a model outperforms
a competitor may differ across competitors, making conventional pointwise inference insufficient for
controlling erroneous conclusions across the frontier.

\begin{figure}[htbp]
    \centering
    \begin{subfigure}[b]{0.65\textwidth}
        \centering
        \includegraphics[width=\textwidth]
        {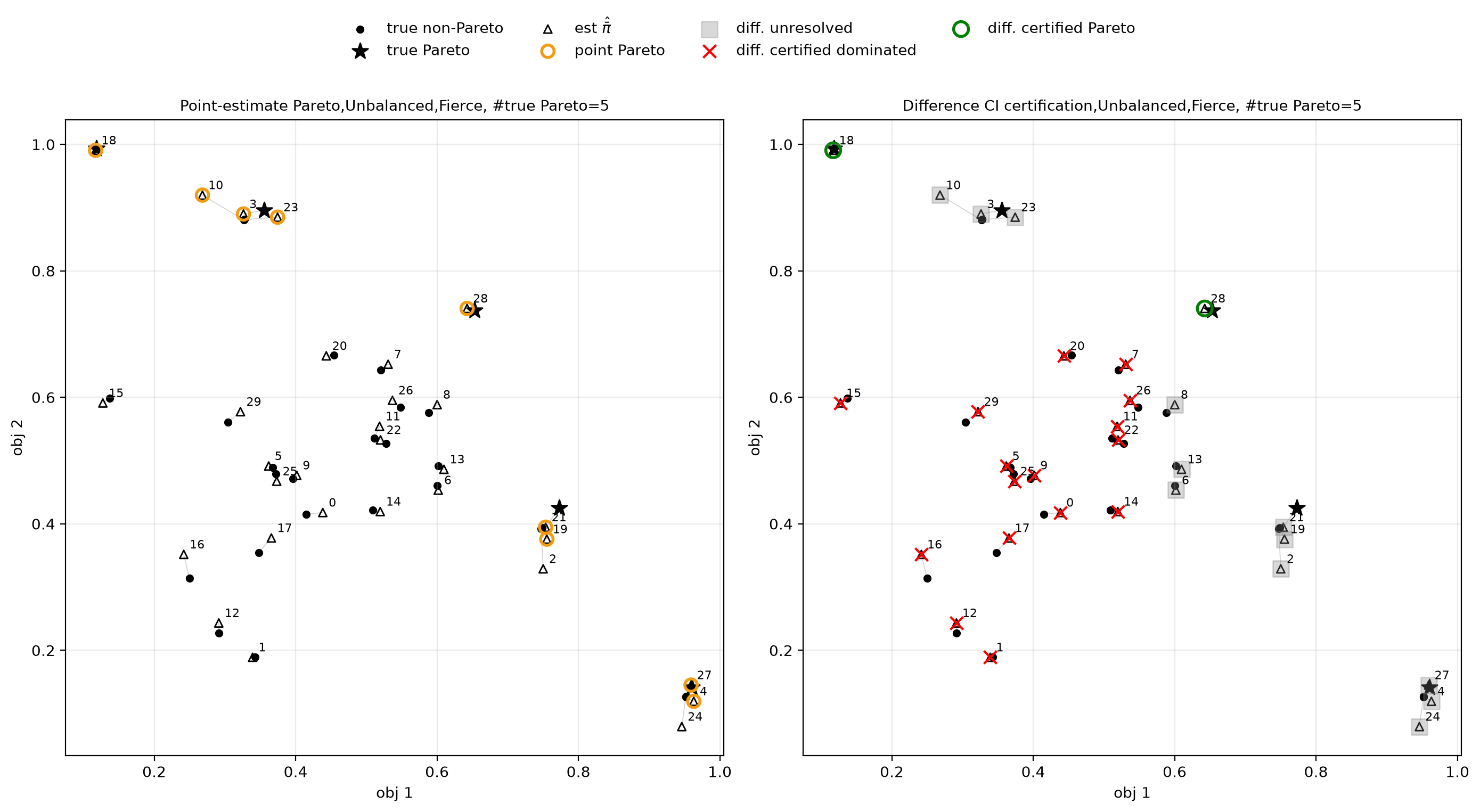}
        \caption{Point estimation (left) and Pareto certification (right).}
        \label{fig:combos-simple}
    \end{subfigure}
    \hfill
    \begin{subfigure}[b]{0.33\textwidth}
        \centering
        \includegraphics[width=\textwidth]
        {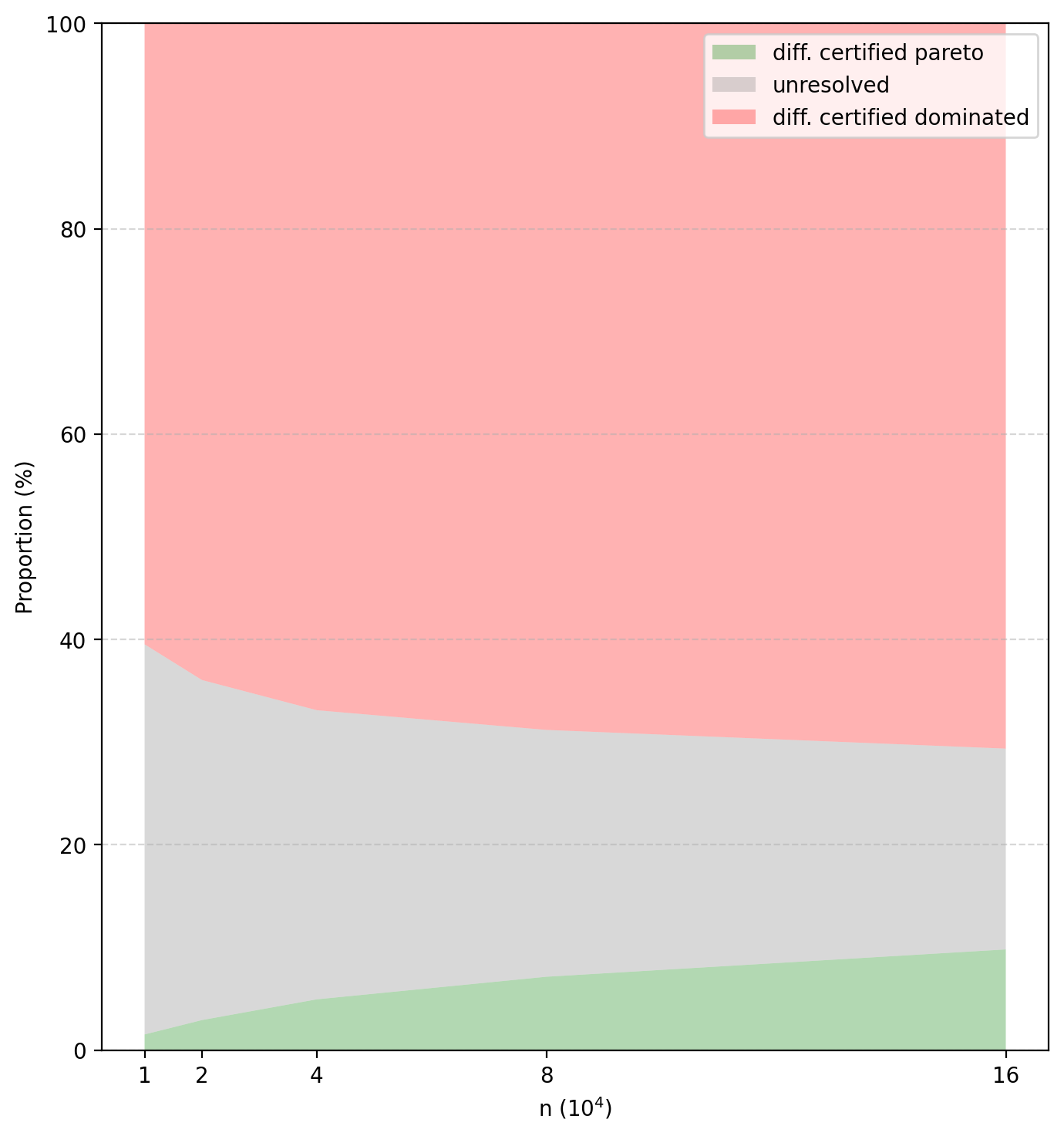}
        \caption{Certification outcomes versus sample size.}
        \label{fig:frac-n}
    \end{subfigure}
    \caption{Statistical certification of the Pareto frontier.
    (a) A simulated example with five truly non-dominated models.
    Point estimation incorrectly identifies several dominated models
    as Pareto-optimal, whereas statistical certification leaves their
    status unresolved.
    (b) Proportions of certified non-dominated, certified dominated,
    and unresolved models as the sample size increases, averaged over
    simulation replications and evaluation prompts in a separate
    experiment.}
    \label{fig:intro-cert}
\end{figure}

Uncertainty quantification also has important practical implications.
Incorrectly declaring a model Pareto-optimal may lead to unnecessary
evaluation costs, whereas prematurely excluding a competitive
model may eliminate a valuable trade-off among objectives. These two types
of errors motivate a statistical framework that distinguishes models for
which the evidence supports a definitive conclusion from those for which
additional evidence is needed. To this end, we construct simultaneous
confidence intervals for average-win differences across all model pairs
and objectives at a given prompt, and assign each model one of three
labels: \emph{certified non-dominated}, \emph{certified dominated}, or
\emph{unresolved}. The resulting procedure provides both an inner and an
outer confidence set for the population Pareto frontier. The inner set
identifies models whose Pareto optimality is statistically supported,
while the outer set provides a principled shortlist for decision makers
seeking to avoid prematurely eliminating Pareto-optimal models. \Cref{fig:intro-cert} illustrates the benefits of statistical certification.
In panel~(a), the point-estimate frontier includes several truly dominated
models, whereas our procedure leaves their status unresolved and certifies
models for which the evidence is sufficiently strong. Panel~(b) shows
that the proportion of unresolved models decreases as the sample size
increases, illustrating the trade-off between statistical reliability and
the ability to distinguish competing models. 

The preceding discussion motivates two closely related statistical
questions. How can we estimate prompt-specific ranking targets while
accounting for dependence among objectives? How can we translate
uncertainty in these estimates into statistically valid statements about
an entire Pareto frontier? Addressing these questions requires developing
inferential tools for nonlinear ranking functionals and their induced
set-valued targets. Our main contributions are threefold.

\begin{itemize}[leftmargin=1.5em]

\item \textbf{Multivariate preference modeling and ranking targets.}
We develop a prompt-dependent multivariate Bradley--Terry model that
captures both heterogeneity across prompts and dependence among
objectives through an Ising-type interaction structure. We establish
identifiability of the model and asymptotic normality of the conditional
maximum likelihood estimator under appropriate connectivity and
regularity conditions. A fundamental distinction from classical
Bradley--Terry models is that interactions among objectives can reverse
the ordering induced by latent abilities
(Proposition~\ref{prop:order}). This observation motivates a
probability-based ranking framework in which the prompt-specific
average-win profile provides a common and interpretable target for
multi-objective ranking and Pareto analysis.

\item \textbf{Simultaneous inference for nonlinear ranking functionals.}
The average-win profile depends nonlinearly on both the latent ability
parameters and the interaction matrix. Moreover, comparisons against
shared opponents induce substantial dependence among the estimated
scores. We derive an explicit characterization of the sensitivity of
average-win probabilities to the model parameters, revealing how
interactions transmit changes in latent abilities across objectives
(Proposition~\ref{prop:Wsens}). Building on this characterization,
we develop a simultaneous inference procedure for average-win
differences that accounts for dependence across both models and
objectives. We further establish the consistency of a truncated
bootstrap covariance estimator (Proposition~\ref{prop:boot}),
addressing the technical difficulty that weak convergence of the
bootstrap distribution alone does not guarantee convergence of its
second moments. We extend the procedure to clustered comparisons
arising from multiple evaluations of the same prompt.

\item \textbf{Statistical certification of the Pareto frontier.}
We develop an inferential framework for the Pareto frontier, a
nonsmooth, set-valued functional of the underlying average-win
profiles. The key idea is to translate simultaneous confidence
intervals for smooth score differences into confidence sets for
frontier membership. Specifically, let $\mathcal{P}^{\star}(z)$ denote
the population Pareto frontier at a prespecified prompt $z$, and let
$\widehat{\mathcal{P}}(z)$ and $\widehat{\mathcal{F}}(z)$ denote the
sets of certified non-dominated and certified dominated models,
respectively. Under our regularity conditions, we establish that
\[
    \liminf_{L\to\infty}
    \mathbb{P}\left\{
        \widehat{\mathcal{P}}(z)
        \subseteq \mathcal{P}^{\star}(z)
        \subseteq [M]\setminus\widehat{\mathcal{F}}(z)
    \right\}
    \geq 1-\alpha.
\]
This result provides simultaneous inner and outer confidence sets for
the entire Pareto frontier and controls the probability of any erroneous
certification across all models. Importantly, the validity guarantee
does not require a minimum separation between competing models.
Under the additional condition that all pairwise average-win
differences are nonzero, we establish that both confidence sets
converge to the population Pareto frontier with probability tending
to one (Proposition~\ref{prop:cert-consistent}).
\end{itemize}

\subsection{Related work and positioning}

\noindent\textbf{LLM evaluation across prompts and objectives.}
Chatbot Arena aggregates pairwise preferences into an overall ranking
\citep{zheng2023judging,chiang2024chatbotarena}.
\citet{frick2025prompt} learn how model abilities vary with the prompt,
and \citet{li2026lowrankrank} pool information across tasks to estimate
task-specific rankings and certify top-$K$ membership.
A single prompt can also elicit conflicting judgments. One response
may be more helpful and the other more concise. Even the overall win
probability for this pair leaves the frequency of such disagreements
undetermined.
FLASK evaluates the skills relevant to each instruction
\citep{ye2024flask}, and UltraFeedback provides several ratings per
response \citep{cui2023ultrafeedback}.
\citet{chen2026ordinal} model ordinal ratings jointly and derive
comparison models under restrictions on their joint law.
We observe a vector of wins and losses for each response pair and
estimate how often each model wins on each objective against a
uniformly drawn opponent at a given prompt.

\medskip
\noindent\textbf{Multivariate paired comparisons and rank inference.}
Multivariate extensions of the Bradley--Terry model
\citep{bradley1952rank} allow judgments on different attributes of
the same pair to be associated
\citep{fienberg1976log,dittrich2006modelling}.
A complementary literature develops inference for abilities and ranks
from scalar comparisons
\citep{gao2023uncertainty,fan2024covariates}
and simultaneous confidence sets for ranks
\citep{mogstad2024inference}.
For LLMs, \citet{wang2025diagram} construct confidence diagrams for
contextual rankings, and \citet{he2026bayesian} use posterior ranking
uncertainty to guide the collection of new comparisons.
Our construction builds on \citet{avelarmenendez2026prompt}, who
obtain prompt-specific rank sets from simultaneous intervals for
utility differences.
\citet{frauen2026nonparametric} develop inference for ranking scores
averaged over prompts, including average win probabilities
(Borda scores).
We seek simultaneous inference for Borda score differences at a given
prompt. When objectives interact, the probability of a win on
helpfulness can depend on the relative strengths of both models on
brevity. An interval for the latent ability gap on helpfulness alone
then gives incomplete information about the corresponding Borda
score gap. We derive how uncertainty in the abilities and interactions
propagates to these gaps and account for their dependence through
shared opponents.

\medskip
\noindent\textbf{Statistical inference for Pareto frontiers.}
Existing work studies Pareto set identification from noisy
evaluations of individual alternatives
\citep{zuluaga2013active,auer2016pareto,andradottir2021pareto},
confidence-region-based screening \citep{zhao2026screening},
and risk control through Pareto testing \citep{laufer2023pareto}.
Closest to our work, \citet{shan2026beyond} develop an adaptive
sampling procedure for Pareto frontier identification in
multi-objective LLM arenas. Their framework queries one objective
per comparison and exploits the equivalence between latent ability
and Borda rankings under objective-specific Bradley--Terry models.
This equivalence can fail in our setting, where interactions among
jointly observed objectives can alter the Pareto frontier itself.
Their order-preserving reduction therefore does not directly extend
to our model. Furthermore, their goal is adaptive exact frontier
identification under positive classification gaps. Our goal is to quantify uncertainty in the prompt-specific Pareto
frontier, while accounting for
dependence among objectives. We construct simultaneous inner and
outer confidence sets for the population Pareto frontier that remain
asymptotically valid even when some population score differences
are zero.

\section{Model, Pareto Targets, and Estimation}\label{sec:model}

This section introduces the statistical model and defines the quantities used for estimation.

\subsection{Vector-valued comparisons and the Ising--BTL model}\label{sec:setup}

Let $[M]=\{1,\dots,M\}$ index the models (or agentic systems) under comparison. A prompt is mapped by a feature map $\phi(\cdot)$ (e.g., a pretrained embedding or hand-crafted statistics) to $\mathbf z=\phi(\text{prompt})\in\R^d$. Features are treated as exogenous covariates, and an intercept can be included by appending a constant coordinate to $\mathbf z$. Each comparison involves two distinct models and is scored on $p$ objectives. The data are $\mathcal D=\{(A_k,B_k,\mathbf z_k,\mathbf y_k)\}_{k=1}^L$, where $A_k\neq B_k\in[M]$ and $\mathbf y_k\in\{-1,1\}^p$, with $y_{k,i}=1$ if $A_k$ wins on objective $i$ and $y_{k,i}=-1$ if $B_k$ wins. We write $\mathcal Y=\{-1,1\}^p$ for the outcome space and $\mathbf Y=(Y_1,\ldots,Y_p)^\top$ for a generic outcome.

To motivate the model, consider first an arbitrary strictly positive distribution on $\mathcal Y$. Let $P_{\mathbf s}=P(\mathbf Y=\mathbf s)>0$, $\mathbf s\in\{-1,1\}^p$. Since $\I(\mathbf y=\mathbf s)=\prod_{i=1}^p\frac{1+y_is_i}{2}$,
\[
\ln P(\mathbf Y=\mathbf y)=\sum_{\mathbf s}\I(\mathbf y=\mathbf s)\ln P_{\mathbf s}
=\vartheta_\emptyset+\sum_i\vartheta_{\{i\}}y_i+\sum_{i<j}\vartheta_{\{i,j\}}y_iy_j+\cdots+\vartheta_{[p]}\prod_iy_i,
\]
with $\vartheta_{\mathcal K}=2^{-p}\sum_{\mathbf s}\big(\prod_{i\in\mathcal K}s_i\big)\ln P_{\mathbf s}$ for $\mathcal K\subseteq[p]$, i.e.\ the Walsh--Hadamard coefficients of $\ln P_{\mathbf s}$. Every strictly positive distribution on $\{-1,1\}^p$ has such a representation. For $p=1$, $\vartheta_{\{1\}}=\tfrac12\ln(P_+/P_-)$ is half the log-odds, which in the Bradley--Terry model equals $\tfrac12(r_A-r_B)$. We truncate this expansion at second order and let the first-order coefficients depend on the model pair and the prompt; for $p>2$ the result is a second-order approximation to a general positive outcome distribution, not a saturated representation.

Specifically, model $A$ has objective-$i$ ability $r_{A,i}(\mathbf z)=\bm\beta_{A,i}^\top\mathbf z$ with sensitivity vector $\bm\beta_{A,i}\in\R^d$, and for a model pair $(A,B)$ and prompt feature $\mathbf z$,
\begin{equation}\label{eq:model}
P(\mathbf y\mid A,B,\mathbf z)=\frac{1}{Z(A,B,\mathbf z)}\exp\Big(\sum_{i=1}^p\theta_i(A,B\mid\mathbf z)y_i+\sum_{i<j}w_{ij}y_iy_j\Big),
\end{equation}
with $\theta_i(A,B\mid\mathbf z)=\tfrac12[r_{A,i}(\mathbf z)-r_{B,i}(\mathbf z)]=\tfrac12(\bm\beta_{A,i}-\bm\beta_{B,i})^\top\mathbf z$, where $W=(w_{ij})$ is a symmetric, zero-diagonal interaction matrix shared across all models and prompts. The partition function is $Z(A,B,\mathbf z)=\sum_{\mathbf y'\in\{-1,1\}^p}\exp\big(\sum_i\theta_i(A,B\mid\mathbf z)y_i'+\sum_{i<j}w_{ij}y_i'y_j'\big)$.

The first- and second-order parameters have distinct interpretations. The second-order terms capture dependence among objective-wise wins and losses: if $w_{ij}>0$, objectives $i$ and $j$ tend to be won or lost together (synergy), and if $w_{ij}<0$ they trade off. More precisely, $w_{ij}$ is a \emph{conditional} association: it is one quarter of the log odds ratio between $Y_i$ and $Y_j$ given all other coordinates, because $e^{w_{ij}y_iy_j}$ is the only factor of \eqref{eq:model} that couples $y_i$ and $y_j$, and it adds $w_{ij}$ to the log-probability of each of the two concordant configurations of $(y_i,y_j)$ and $-w_{ij}$ to each of the two discordant ones. The first-order parameter $r_{A,i}-r_{B,i}$ is the \emph{conditional baseline log-odds} of objective $i$ after removing the interaction effects. It is a latent capability score, not the observable marginal log-odds of winning, and this distinction will determine the ranking target in Section~\ref{sec:targets}.

The model satisfies exchange consistency and contains the BTL model as a special case.
\begin{lemma}[Exchange consistency]\label{lem:symmetry}
$P(-\mathbf y\mid B,A,\mathbf z)=P(\mathbf y\mid A,B,\mathbf z)$; consequently $\pi_{BA,i}=1-\pi_{AB,i}$ and $\pi_{AA,i}=\tfrac12$ by convention, where $\pi_{AB,i}$ denotes the probability that $A$ beats $B$ on objective $i$, defined formally in Section~\ref{sec:targets}.
\end{lemma}
\begin{lemma}[Independent case]\label{lem:independent}
If $W=0$ the coordinates of $\mathbf Y$ are conditionally independent with $P(Y_i=1\mid A,B,\mathbf z)=\sigma\big(r_{A,i}(\mathbf z)-r_{B,i}(\mathbf z)\big)$, where $\sigma(x)=(1+e^{-x})^{-1}$. For $p=1$ the model reduces to the (prompt-dependent) Bradley--Terry model.
\end{lemma}

It is convenient to write \eqref{eq:model} as an exponential family. Define the natural parameter and sufficient statistic
\(
\eta(A,B,\mathbf z)=\big(\theta_1,\dots,\theta_p,w_{12},\dots,w_{p-1,p}\big)^\top,~
T(\mathbf y)=\big(y_1,\dots,y_p,y_1y_2,\dots,y_{p-1}y_p\big)^\top\in\R^{p+\binom p2},
\)
so that $\ln P(\mathbf y\mid A,B,\mathbf z)=\eta^\top T(\mathbf y)-\ln Z(\eta)$. Then
\[
\nabla_\eta\ln Z(\eta)=\mu(\eta)\coloneqq\E_\eta[T(\mathbf Y)],\qquad
\nabla^2_\eta\ln Z(\eta)=\mathcal J(\eta)\coloneqq\Cov_\eta[T(\mathbf Y)].
\]
The first $p$ coordinates of $\mu$ are the marginal means $\mu_i(\eta)=\E_\eta[Y_i]=\mathbf e_i^\top\mu(\eta)$, $i\in[p]$, and
\begin{equation}\label{eq:gradm}
\nabla_\eta \mu_i(\eta)=\mathcal J(\eta)\mathbf e_i .
\end{equation}
We write $C(\eta)=\Cov_\eta(\mathbf Y)\in\R^{p\times p}$ for the upper-left block of $\mathcal J(\eta)$, with entries $C_{ij}(\eta)=\Cov_\eta(Y_i,Y_j)$. Conditioning on the other coordinates gives these moments a form that is used repeatedly below. By \eqref{eq:model}, $P(Y_i=1\mid\mathbf Y_{-i})=\sigma\big(2\theta_i+2\sum_{l\neq i}w_{il}Y_l\big)$, so $\E_\eta[Y_i\mid\mathbf Y_{-i}]=\tanh\big(\theta_i+\sum_{l\neq i}w_{il}Y_l\big)$, and the tower property together with $Y_i^2=1$ gives
\begin{equation}\label{eq:muC}
\begin{gathered}
\mu_i(\eta)=\E_\eta\Big[\tanh\Big(\theta_i+\textstyle\sum_{l\neq i}w_{il}Y_l\Big)\Big],\\
C_{ii}(\eta)=1-\mu_i(\eta)^2,\qquad C_{ij}(\eta)=\Cov_\eta\Big(Y_j,\ \tanh\Big(\theta_i+\textstyle\sum_{l\neq i}w_{il}Y_l\Big)\Big)\quad(j\neq i).
\end{gathered}
\end{equation}
If $W=0$, the hyperbolic tangent no longer depends on $\mathbf Y_{-i}$, so $\mu_i=\tanh\theta_i$ and $C$ is diagonal. Because $\mathcal Y$ is finite, $\ln Z$ is real-analytic in $\eta$, and because $T$ is bounded, all derivatives of $\ln Z$ of order $\ge2$ (the cumulants of $T$) are bounded uniformly over $\eta\in\R^{p+\binom p2}$.

\subsection{Average-win scores and the Pareto frontier}\label{sec:targets}

For a model pair $(A,B)$ and prompt $\mathbf z$, the probability that $A$ beats $B$ on objective $i$ is
\[
\pi_{AB,i}(\mathbf z)\coloneqq P(Y_i=+1\mid A,B,\mathbf z)=\frac{1+\E(Y_i\mid A,B,\mathbf z)}{2}=\tfrac12\big\{1+\mu_i\big(\eta_{AB}(\mathbf z)\big)\big\},
\]
with $\eta_{AB}(\mathbf z)=\eta(A,B,\mathbf z)$. When $W=0$, $\mu_i=\tanh(\theta_i)$ and $\pi_{AB,i}=\sigma(2\theta_i)=\sigma(r_{A,i}-r_{B,i})$, which is exactly the separate-BTL probability of Lemma~\ref{lem:independent}; in that case the latent scores can be used for ranking, as independent BTL fits implicitly do. When $W\neq0$, \eqref{eq:muC} shows that $\mu_i$ averages $\tanh(\theta_i+\sum_{l\neq i}w_{il}Y_l)$ over the outcomes on the other objectives, whose distribution depends on all of $\theta_1,\dots,\theta_p$ and on $W$. The marginal log-odds $2\,\mathrm{atanh}(\mu_i)$ therefore generally differs from $2\theta_i$, so the observable win probability $\pi_{AB,i}$ is no longer a function of $r_{A,i}-r_{B,i}$ alone, and Proposition~\ref{prop:order}(b) below shows that the two can even have opposite signs.

We therefore rank models on objective $i$ at prompt $\mathbf z$ by the average-win score against a uniform opponent, $\bar\pi_{A,i}(\mathbf z)\coloneqq\tfrac1{M-1}\sum_{B\neq A}\pi_{AB,i}(\mathbf z)\in[0,1]$, and collect these scores in the matrix $\bar\pi(\mathbf z)\in[0,1]^{M\times p}$, with rows $\bar\pi_A(\mathbf z)=(\bar\pi_{A,1},\dots,\bar\pi_{A,p})^\top$. The latent abilities $r_{A,i}(\mathbf z)$ are treated as nuisance parameters and are not the ranking target. The following result formalizes why.
\begin{proposition}[Order preservation and reversal]\label{prop:order}
Fix $\mathbf z$ and $i$.
(a) If $W=0$, then for all $A\neq A'$, $r_{A,i}(\mathbf z)>r_{A',i}(\mathbf z)$ if and only if $\bar\pi_{A,i}(\mathbf z)>\bar\pi_{A',i}(\mathbf z)$; ranking by $r$ and ranking by $\bar\pi$ coincide.
(b) If $W\neq0$, the equivalence can fail. With $M=2$, $p=2$, $w_{12}=1.5$ and $r_A(\mathbf z)-r_B(\mathbf z)=(1,-4)^\top$, model $A$ has the larger latent score on objective $1$, yet $\bar\pi_{A,1}(\mathbf z)\approx0.156<0.844\approx\bar\pi_{B,1}(\mathbf z)$.
\end{proposition}
In part~(b), $2\theta_1=1$ and $2\theta_2=-4$, so that $P(Y_1=1)=(1+e)/(1+e+e^{-4}+e^{3})\approx0.156$ and the marginal log-odds is about $-1.69<0$, even though the conditional baseline log-odds is $1>0$: model $A$ is so far behind on the second objective, and the two objectives are so strongly coupled, that it loses on the first one as well.

This distinction bears directly on the classical multivariate paired-comparison literature. \citet{dittrich2006modelling} write the multivariate Bradley--Terry model as a log-linear model whose association parameters between attribute-wise decisions play the role of $W$, in a setting with few objects, complete designs and no covariates, and they rank objects by attribute-specific worth parameters. These worths are conditional log-odds, like our $r_{A,i}$, so by Proposition~\ref{prop:order}(b) a ranking based on them can contradict how often an object actually wins on that attribute as soon as the associations are nonzero. This is why our leaderboards and Pareto frontiers are built on the marginal win probabilities rather than on the latent abilities.

All targets of inference are functions of $\bar\pi(\mathbf z)$. The rank of $A$ on objective $i$ is determined by the order of $\{\bar\pi_{A,i}(\mathbf z)\}_{A\in[M]}$ (rank $1$ is the largest, with a fixed ordering convention for equal scores) and does not involve the latent scores. For a weight vector $\bm\lambda\in\R^p_{\ge0}$ expressing a user preference, the weighted leaderboard is $\sum_i\lambda_i\bar\pi_{A,i}(\mathbf z)$. Our main target is the Pareto frontier. Model $A$ is \emph{dominated} if there is $B\neq A$ with $\bar\pi_{B,i}(\mathbf z)\ge\bar\pi_{A,i}(\mathbf z)$ for all $i$ and $\bar\pi_{B,i}(\mathbf z)>\bar\pi_{A,i}(\mathbf z)$ for some $i$; otherwise it is \emph{non-dominated}. The Pareto frontier $\mathcal P^\star(\mathbf z)$ is the set of non-dominated models, and $\mathcal F^\star(\mathbf z)=[M]\setminus\mathcal P^\star(\mathbf z)$. If $B$ is strictly better than $A$ on every objective we say that $A$ is \emph{strictly dominated}. When no two models have the same score on any objective, the two notions coincide. The certification rules of Section~\ref{sec:uq} only make strict statements and are valid under either convention.

Ranks and the Pareto frontier are all determined by the score differences
\[
d_{AA',i}(\mathbf z)\coloneqq\bar\pi_{A,i}(\mathbf z)-\bar\pi_{A',i}(\mathbf z),\qquad A<A',\ i\in[p],
\]
which are the quantities on which we carry out inference. We index them by $s=(A,A',i)$ and collect them over a set $\mathcal S\subseteq\{(A,A',i):A<A'\in[M],\,i\in[p]\}$ of such triples. Common choices are $\mathcal S_i=\{(A,A',i):A<A'\}$ (all pairs within objective $i$) and $\mathcal S_{\rm all}$ (all pairs and objectives). We seek simultaneous confidence rectangles for $\{d_s\}_{s\in\mathcal S}$ and, from them, certified non-dominated / certified dominated / unresolved labels for the Pareto frontier. The pairwise gaps $\sum_i\lambda_i d_{AA',i}(\mathbf z)$ of a weighted leaderboard are linear in the score differences, so all inferential statements extend to them directly, and simultaneous rank confidence sets are obtained from the same rectangles as a by-product (Appendix~\ref{app:rank}).

\subsection{Identifiability and conditional maximum likelihood}\label{sec:est}

The likelihood depends on $\bm\beta$ only through $\bm\beta_{A,i}-\bm\beta_{B,i}$, so it is invariant to $\bm\beta_{A,i}\mapsto\bm\beta_{A,i}+\bm c_i$. We impose the zero-sum gauge
\begin{equation}\label{eq:gauge}
\sum_{A=1}^M\bm\beta_{A,i}=\mathbf 0,\qquad i\in[p]
\end{equation}
(an anchor-model constraint is equivalent). Collect
\[
\tilde\beta=\big(\bm\beta_{1,1}^\top,\dots,\bm\beta_{1,p}^\top,\ \bm\beta_{2,1}^\top,\dots,\bm\beta_{2,p}^\top,\ \dots,\ \bm\beta_{M,1}^\top,\dots,\bm\beta_{M,p}^\top\big)^\top=\sum_{A=1}^M\sum_{i=1}^p\mathbf e_A\otimes\mathbf e_i\otimes\bm\beta_{A,i}\in\R^{Mpd},
\]
\[
w=(w_{12},\dots,w_{p-1,p})^\top\in\R^{\binom p2},\qquad \tilde\psi=(\tilde\beta^\top,w^\top)^\top\in\R^{Mpd+\binom p2},
\]
where $\mathbf e_A\in\R^M$ and $\mathbf e_i\in\R^p$ are standard basis vectors; that is, the sensitivity vectors are stacked model by model and, within each model, objective by objective.
Let $\Gs=\{\tilde\psi:\text{\eqref{eq:gauge} holds}\}$ be the gauge subspace, of dimension $q_{\Gs}=(M-1)pd+\binom p2$, and let $\Pg$ be the orthogonal projector onto $\Gs$ ($\Pg$ centers $\tilde\beta$ over models and acts as the identity on $w$).

The natural parameter is linear in $\tilde\psi$. Define $\tilde z_{AB,i}=(\mathbf e_A\otimes\mathbf e_i\otimes\mathbf z)-(\mathbf e_B\otimes\mathbf e_i\otimes\mathbf z)$ with $\mathbf e_A,\mathbf e_B\in\R^M$, $\mathbf e_i\in\R^p$, so that $\Delta_{AB,i}(\mathbf z)\coloneqq r_{A,i}(\mathbf z)-r_{B,i}(\mathbf z)=\tilde\beta^\top\tilde z_{AB,i}=2\theta_i(A,B\mid\mathbf z)$. Extend $\check z_{AB,i}=(\tilde z_{AB,i}^\top,\mathbf 0_{\binom p2}^\top)^\top$, so $\Delta_{AB,i}=\check z_{AB,i}^\top\tilde\psi$. Then
\begin{equation}\label{eq:D}
\eta_{AB}(\mathbf z)=D_{AB,\mathbf z}\tilde\psi,\qquad
D_{AB,\mathbf z}=\big(\tfrac12\check Z_{AB,\mathbf z}^\top,\ [\,0\ \ I_{\binom p2}\,]^\top\big)^\top,
\end{equation}
where the $i$-th row of $\check Z_{AB,\mathbf z}$ is $\check z_{AB,i}^\top$. We write $D_k=D_{A_kB_k,\mathbf z_k}$ and $\eta_k=D_k\tilde\psi$.

\begin{assumption}[Model and sampling]\label{ass:design}
\begin{enumerate}[label=(\roman*),leftmargin=2em,itemsep=0pt]
\item \emph{Correct specification.} Conditionally on $(A_k,B_k,\mathbf z_k)$, $\mathbf y_k$ is drawn from \eqref{eq:model} with true parameter $\tilde\psi^\star\in\Gs$.
\item \emph{Sampling.} The tuples $(A_k,B_k,\mathbf z_k,\mathbf y_k)$, $k=1,\dots,L$, are i.i.d., and $\E\|\mathbf z_k\|^3<\infty$. The dimensions $M,p,d$ are fixed as $L\to\infty$.
\item \emph{Connectivity and design richness.} Let $\mathcal E=\{\{A,B\}:P(\{A_k,B_k\}=\{A,B\})>0\}$. The comparison graph $([M],\mathcal E)$ is connected, and $\E[\mathbf z_k\mathbf z_k^\top\mid\{A_k,B_k\}=\{A,B\}]\succ0$ for every $\{A,B\}\in\mathcal E$.
\end{enumerate}
\end{assumption}
Condition (iii) requires a connected comparison graph and sufficiently rich prompt features on each observed pair. It plays the role of the connectivity and covariate-richness conditions of \citet{avelarmenendez2026prompt}, and like theirs it does not require every pair to be compared. Condition (ii) replaces their bounded features and bounded utilities by a third-moment condition (see Appendix~\ref{app:asymp}).

\begin{proposition}[Identifiability and information]\label{prop:ident}
Under Assumption~\ref{ass:design}, $\tilde\psi$ is identified within $\Gs$: if $\tilde\psi,\tilde\psi'\in\Gs$ induce the same conditional law of $\mathbf y$ for almost every $(A,B,\mathbf z)$, then $\tilde\psi=\tilde\psi'$. Moreover, the limiting information $\bar{\mathcal I}=\E\big[D_{AB,\mathbf z}^\top\mathcal J(\eta^\star_{AB}(\mathbf z))D_{AB,\mathbf z}\big]$ exists and is positive definite on $\Gs$, so $\Pg\bar{\mathcal I}\Pg$ has rank $q_{\Gs}$.
\end{proposition}

We estimate $\tilde\psi$ by conditional maximum likelihood. The CMLE solves
\begin{equation}\label{eq:cmle}
\hat{\tilde\psi}\in\argmin_{\tilde\psi\in\Gs}\ \ell_L(\tilde\psi),\qquad
\ell_L(\tilde\psi)=\sum_{k=1}^L\Big[\ln Z(\eta_k)-\eta_k^\top T(\mathbf y_k)\Big].
\end{equation}
The likelihood is conditional on the observed pairs and prompts, whose distribution does not involve $\tilde\psi$.
\begin{proposition}\label{prop:score}
$\nabla_{\tilde\psi}\ell_L=-\sum_kD_k^\top\{T(\mathbf y_k)-\mu(\eta_k)\}$ and $\nabla^2_{\tilde\psi}\ell_L=\sum_kD_k^\top\mathcal J(\eta_k)D_k\succeq0$. Hence \eqref{eq:cmle} is convex.
\end{proposition}
The (average) information is estimated by $\hat{\bar{\mathcal I}}=\frac1L\sum_kD_k^\top\mathcal J(\hat\eta_k)D_k$, $\hat\eta_k=D_k\hat{\tilde\psi}$. As in logistic regression, a finite-sample minimizer may fail to exist under complete separation; under Assumption~\ref{ass:design} it exists and is unique on $\Gs$ with probability tending to one (Appendix~\ref{app:asymp}).

The interaction matrix enters the information directly. The $\tilde\beta$-block of the per-comparison information is $\tfrac14\tilde Z_{AB,\mathbf z}^\top C(\eta_{AB})\tilde Z_{AB,\mathbf z}=\tfrac14\sum_{i,j}C_{ij}(\eta_{AB})\,\tilde z_{AB,i}\tilde z_{AB,j}^\top$, where $\tilde Z_{AB,\mathbf z}$ stacks the rows $\tilde z_{AB,i}^\top$. If $W=0$, $C$ is diagonal with $\tfrac14C_{ii}=\sigma'(\Delta_{AB,i})$, and the information is the sum of $p$ separate BTL informations. If $W\neq0$, the off-diagonal $C_{ij}$ couple the objectives, so the covariance of $\hat{\tilde\beta}$, and hence every standard error below, accounts for the dependence among objectives. A working model that treats the objectives as independent would, with its model-based information, use a block-diagonal score covariance, which is wrong whenever $C_{ij}\neq0$.

The partition function and its derivatives are evaluated exactly by enumerating all $2^p$ outcomes with a log-sum-exp, at cost $O(L\,2^p\,p^2)$ per evaluation; parameter estimation is then carried out numerically by L-BFGS with strong-Wolfe line search on the average loss $\ell_L/L$. The gauge \eqref{eq:gauge} is enforced by re-centering the parameters at each evaluation, and $W$ is parameterized by its strict lower triangle (symmetric, zero diagonal).

Three simpler working models serve as baselines, each obtained from \eqref{eq:model} by removing one ingredient. Constant multivariate BTL is the joint model \eqref{eq:model} with $\theta_i(A,B)=\tfrac12(r_{A,i}-r_{B,i})$ free of $\mathbf z$; it captures dependence but not prompt heterogeneity. Separate BTL fits $p$ independent prompt-dependent BTL models, $P(Y_i=1\mid A,B,\mathbf z)=\sigma(2\theta_i)$ with $\theta_i=\tfrac12(S_{A,i}-S_{B,i})^\top\mathbf z$, $S\in\R^{M\times p\times d}$; this corresponds to $W=0$ and ignores dependence among objectives. The scalarized, prompt-dependent BTL collapses $\mathbf y$ to a single label $\mathrm{sign}(\sum_i y_i)$ and fits a scalar BTL with $\theta(A,B\mid\mathbf z)=\tfrac12(S_A-S_B)^\top\mathbf z$, $S\in\R^{M\times d}$; every objective receives the same win probability $\sigma(2\theta)$, so it cannot display trade-offs. The Separate and Scalar baselines minimize the logistic losses $-\sum\ln\sigma(2y\theta)$ with the corresponding $\theta$, and Constant multivariate BTL is fitted by the CMLE above. We refer to the proposed model and to these three baselines as Prompt-MV, Constant-MV, Separate and Scalar.

\subsection{Computing the leaderboard}\label{sec:alg-est}

\Cref{alg:est} summarizes the computation for the proposed model. All comparisons are used to fit $\hat{\tilde\psi}$; for a prompt of interest $\mathbf z$, the fitted natural parameters are pushed through the mean map to obtain pairwise win probabilities, which are averaged over opponents to give $\hat{\bar\pi}(\mathbf z)$ and differenced over pairs of models to give $\hat d_{\mathcal S_{\rm all}}(\mathbf z)$. The fit does not depend on $\mathbf z$, so the last steps can be repeated for any number of prompts at negligible cost.

\begin{algorithm}[h]
\caption{Prompt-MV: average-win leaderboard and score differences}\label{alg:est}
\begin{algorithmic}[1]
\Require comparisons $\mathcal D=\{(A_k,B_k,\mathbf z_k,\mathbf y_k)\}_{k=1}^L$; prompt $\mathbf z$
\Ensure estimate $\hat{\tilde\psi}$; leaderboard $\hat{\bar\pi}(\mathbf z)\in[0,1]^{M\times p}$; score differences $\hat d_{\mathcal S_{\rm all}}(\mathbf z)$
\State $\hat{\tilde\psi}\gets\argmin_{\tilde\psi\in\Gs}\ell_L(\tilde\psi)$ \Comment{CMLE, Eq.~\eqref{eq:cmle}}
\For{each pair of models $A<B$}
  \State $\hat\eta_{AB}(\mathbf z)\gets D_{AB,\mathbf z}\hat{\tilde\psi}$ \Comment{natural parameter, Eq.~\eqref{eq:D}}
  \For{$i=1,\dots,p$}
    \State $\hat\pi_{AB,i}(\mathbf z)\gets\tfrac12\{1+\mu_i(\hat\eta_{AB}(\mathbf z))\}$, \ $\hat\pi_{BA,i}(\mathbf z)\gets1-\hat\pi_{AB,i}(\mathbf z)$ \Comment{win probabilities}
  \EndFor
\EndFor
\State $\hat{\bar\pi}_{A,i}(\mathbf z)\gets\frac1{M-1}\sum_{B\neq A}\hat\pi_{AB,i}(\mathbf z)$ for all $A\in[M]$, $i\in[p]$ \Comment{average-win scores}
\State $\hat d_{AA',i}(\mathbf z)\gets\hat{\bar\pi}_{A,i}(\mathbf z)-\hat{\bar\pi}_{A',i}(\mathbf z)$ for all $(A,A',i)\in\mathcal S_{\rm all}$ \Comment{score differences}
\State \Return $\hat{\tilde\psi}$, $\hat{\bar\pi}(\mathbf z)$, $\hat d_{\mathcal S_{\rm all}}(\mathbf z)$
\end{algorithmic}
\end{algorithm}


The average-win target depends nonlinearly on all abilities and on the interaction matrix, so a valid statement about the frontier requires propagating parameter uncertainty to the average-win differences, which we do next.

\section{Uncertainty-Aware Pareto Certification}\label{sec:uq}

\Cref{alg:est} returns point estimates. We now attach uncertainty to the score differences and convert it into statements about the Pareto frontier certification.

\subsection{From parameter uncertainty to score-gap uncertainty}\label{sec:delta}

For a fixed prompt $\mathbf z$ the map from $\tilde\psi$ to a leaderboard quantity factors as
\[
\tilde\psi\xrightarrow{\,D_{AB,\mathbf z}\,}\eta_{AB}(\mathbf z)\xrightarrow{\,\mu_i(\cdot)\,}\mu_i\xrightarrow{\,(1+\cdot)/2\,}\pi_{AB,i}\xrightarrow{\,\frac1{M-1}\sum_{B\ne A}\,}\bar\pi_{A,i}.
\]
Only the step $\eta\mapsto \mu_i$ is nonlinear, and by \eqref{eq:gradm}, $\mathbf j_{AB,i}(\mathbf z)\coloneqq\nabla_{\tilde\psi}\pi_{AB,i}(\mathbf z)=\tfrac12D_{AB,\mathbf z}^\top\mathcal J\big(\eta_{AB}(\mathbf z)\big)\mathbf e_i$ and
\(
\mathbf g_{A,i}(\mathbf z)\coloneqq\nabla_{\tilde\psi}\bar\pi_{A,i}(\mathbf z)=\frac1{2(M-1)}\sum_{B\neq A}D_{AB,\mathbf z}^\top\mathcal J\big(\eta_{AB}(\mathbf z)\big)\mathbf e_i .
\)
Equivalently, in block form,
\[\mathbf g_{A,i}(\mathbf z)=\frac1{M-1}\sum_{B\ne A}\Big(\tfrac14\textstyle\sum_{j}C_{ij}(\eta_{AB})\,\tilde z_{AB,j}\ ;\ \tfrac12\Cov_{\eta_{AB}}(Y_i,\,Y_jY_l)_{j<l}\Big).\]
The block form shows where the interaction matrix enters: the ability coefficients on objective $j$ move the score on objective $i$ through $C_{ij}(\eta_{AB})$, which depends on $W$ through the whole exponential family, so the rate at which $\bar\pi$ responds to $\bm\beta$ is $W$-dependent. The next result makes this dependence explicit.

\begin{proposition}[$W$-dependence of the score sensitivity]\label{prop:Wsens}
For $\eta=\eta_{AB}(\mathbf z)$ and $\theta_i=\theta_i(A,B\mid\mathbf z)$,
\begin{align*}
\frac{\partial \pi_{AB,i}}{\partial \bm\beta_{A,j}}&=\tfrac14\,C_{ij}(\eta)\,\mathbf z=-\frac{\partial \pi_{AB,i}}{\partial \bm\beta_{B,j}},
&\frac{\partial \pi_{AB,i}}{\partial w_{jl}}&=\tfrac12\,\Cov_\eta(Y_i,\,Y_jY_l),
\end{align*}
and $\partial\pi_{AB,i}/\partial\bm\beta_{C,j}=0$ for $C\notin\{A,B\}$, where $C_{ij}(\eta)$ is given by \eqref{eq:muC}.
\end{proposition}

Through \eqref{eq:muC}, $W$ enters these sensitivities via the argument of the hyperbolic tangent, where $\theta_i$ is shifted by the outcomes on the other objectives, weighted by $w_{il}$. The rate on objective $i$ itself, $\tfrac14\{1-\mu_i(\eta)^2\}$, thus depends on how the model stands on the coupled objectives, and ability on objective $j$ moves the win probability on objective $i$ whenever the two objectives are coupled, directly through $w_{ij}$ or through other objectives. Appendix~\ref{app:sens} gives a first-order expansion around $W=0$.

The gradients are combined with the sampling distribution of the estimator.
\begin{theorem}[Asymptotic normality]\label{thm:asymp}
Under Assumption~\ref{ass:design},
$\hat{\tilde\psi}\xrightarrow{p}\tilde\psi^\star$ and $\sqrt L(\hat{\tilde\psi}-\tilde\psi^\star)\xrightarrow{d}\mathcal N(0,\Sigma_\infty)$,
where $\Sigma_\infty=(\Pg\bar{\mathcal I}\Pg)^\dagger$.
Moreover, the information-based estimator $\widehat{\Sigma}_\infty=(\Pg\widehat{\bar{\mathcal I}}\Pg)^\dagger$ is consistent for $\Sigma_\infty$.
\end{theorem}
Under correct specification the information equality holds, so the information-based estimator needs no sandwich correction. For finite-sample uncertainty quantification, let $\widehat V_{\tilde\psi}$ denote an estimator of $\operatorname{Cov}(\hat{\tilde\psi})$. For the proposed CMLE, an information-based estimator is $\widehat V_{\tilde\psi}^{\,F}=L^{-1}\widehat{\Sigma}_\infty$, and Theorem~\ref{thm:asymp} gives $L\widehat V_{\tilde\psi}^{\,F}\xrightarrow{p}\Sigma_\infty$. Alternatively, a nonparametric bootstrap draws $L$ comparisons from the data with replacement and refits the model on each resample. The refit needs a definition on every resample, because with positive probability a resample is completely separated, in the sense of logistic regression, and its likelihood then has no finite maximizer. We therefore let $\hat{\tilde\psi}^{*}$ be the unique minimizer of the loss \eqref{eq:cmle} over $\Gs$ on a resample when it exists, and an arbitrary measurable finite point of $\Gs$ otherwise. The full-data estimate $\hat{\tilde\psi}$ is defined in the same way.

Even when every refit is finite, the bootstrap covariance can fail. Under Assumption~\ref{ass:design} the bootstrap distribution of $\sqrt L(\hat{\tilde\psi}^{*}-\hat{\tilde\psi})$ consistently estimates that of $\sqrt L(\hat{\tilde\psi}-\tilde\psi^\star)$ \citep{mammen1992bootstrap}, but convergence in distribution does not give convergence of second moments \citep{shaotu1995jackknife}: a resample of tiny probability can have a refit so large that the untruncated bootstrap variance diverges (Appendix~\ref{app:boot} gives an example). Following \citet{shao1990bootstrap,shao1992truncation}, we therefore truncate each replicate before computing the covariance. We replace $\hat{\tilde\psi}^{*}$ by
\[
\hat{\tilde\psi}^{*}_{\tau}=\hat{\tilde\psi}+\min\Big\{1,\frac{\tau_L}{\sqrt L\,\|\hat{\tilde\psi}^{*}-\hat{\tilde\psi}\|}\Big\}\big(\hat{\tilde\psi}^{*}-\hat{\tilde\psi}\big),
\]
which caps the normalized deviation $\sqrt L\|\hat{\tilde\psi}^{*}_\tau-\hat{\tilde\psi}\|$ at $\tau_L$. This is a radial version of Shao's truncation at level $\tau_L/\sqrt L$. The bootstrap covariance estimator $\widehat V_{\tilde\psi}^{\,B}$ is the sample covariance of $B_{\rm boot}$ conditionally independent copies $\hat{\tilde\psi}^{*1}_\tau,\ldots,\hat{\tilde\psi}^{*B_{\rm boot}}_\tau$ of $\hat{\tilde\psi}^{*}_\tau$. The level $\tau_L$ must grow so that the cap does not change the limit, and it may not grow faster than $\sqrt L$, so that the cap stays effective on the rare resamples where the refit is poor.
\begin{proposition}[Consistency of the truncated bootstrap covariance]\label{prop:boot}
Under Assumption~\ref{ass:design}, suppose that $\tau_L\to\infty$, $\tau_L\le C\sqrt L$ for a finite constant $C$, and $B_{\rm boot}\to\infty$. Then $L\widehat V_{\tilde\psi}^{\,B}\xrightarrow{p}\Sigma_\infty$.
\end{proposition}
The proof (Appendix~\ref{app:boot}) shows that the normalized truncated replicate $\sqrt L(\hat{\tilde\psi}^{*}_\tau-\hat{\tilde\psi})$ converges in conditional distribution to $\mathcal N(0,\Sigma_\infty)$ and has a conditional fourth moment that is bounded in probability; together these give convergence of the conditional covariance. The fourth-moment bound starts from the resampled score at $\hat{\tilde\psi}$. On most resamples the loss is strongly convex near $\hat{\tilde\psi}$, so a bound on the score becomes a bound on the refit error, and the cap $\tau_L$ controls the remaining resamples, whose conditional probability is small enough that even a capped error of order $\sqrt L$ contributes little.

For either estimator, then, $L\widehat V_{\tilde\psi}\xrightarrow{p}\Sigma_\infty$, and this is all that the results below require of $\widehat V_{\tilde\psi}$. Under correct specification the two estimators have the same limit. The bootstrap has the further advantage that it targets the sandwich covariance when the information equality fails, for a misspecified working model or, when prompts rather than comparisons are resampled, for comparisons that share a prompt (Appendix~\ref{app:misspec}). We use $\widehat V_{\tilde\psi}^{\,B}$, and all standard errors below are computed from $\widehat V_{\tilde\psi}$.

Standard errors are now available at each level of the chain. For the latent gap, which is linear in the parameters, $\se^2(\hat\Delta_{AB,i})=\check z_{AB,i}^\top\widehat V_{\tilde\psi}\check z_{AB,i}$. For the pairwise win probability, which is nonlinear, $\se^2(\hat\pi_{AB,i})=\mathbf j_{AB,i}^\top\widehat V_{\tilde\psi}\mathbf j_{AB,i}$, with $\mathbf j_{AB,i}$ evaluated at $\hat{\tilde\psi}$. The inferential target is the average-win difference. For $A<A'$, $d_{AA',i}(\mathbf z)=\bar\pi_{A,i}(\mathbf z)-\bar\pi_{A',i}(\mathbf z)$ has gradient $\mathbf d_{AA',i}(\mathbf z)=\mathbf g_{A,i}(\mathbf z)-\mathbf g_{A',i}(\mathbf z)$. For the plug-in standard error, define
\[
\hat{\mathbf g}_{A,i}(\mathbf z)
=\mathbf g_{A,i}(\mathbf z)\big|_{\tilde\psi=\hat{\tilde\psi}},
\qquad
\hat{\mathbf d}_{AA',i}(\mathbf z)
=\hat{\mathbf g}_{A,i}(\mathbf z)-\hat{\mathbf g}_{A',i}(\mathbf z).
\]
Then
\[
\se^2_{AA',i}(\mathbf z)=\hat{\mathbf d}_{AA',i}^\top\widehat V_{\tilde\psi}\,\hat{\mathbf d}_{AA',i}
=\hat{\mathbf g}_{A,i}^\top\widehat V_{\tilde\psi}\hat{\mathbf g}_{A,i}+\hat{\mathbf g}_{A',i}^\top\widehat V_{\tilde\psi}\hat{\mathbf g}_{A',i}-2\,\hat{\mathbf g}_{A,i}^\top\widehat V_{\tilde\psi}\hat{\mathbf g}_{A',i}.
\]
The cross term arises because $\bar\pi_{A,i}$ and $\bar\pi_{A',i}$ share the parameter $\tilde\psi$ and the common opponents. Since $d_{A'A,i}=-d_{AA',i}$, only the $\binom M2$ pairs with $A<A'$ are needed. By Proposition~\ref{prop:Wsens}, the $\bm\beta_{C,j}$-component of $\mathbf d_{AA',i}$ for a common opponent $C\notin\{A,A'\}$ is $-\frac{1}{4(M-1)}\{C_{ij}(\eta_{AC})-C_{ij}(\eta_{A'C})\}\mathbf z$; it is generally nonzero, so the shared opponents contribute to the variance of the difference through $W$ as well.
\begin{corollary}[Delta method]\label{cor:delta}
Under Assumption~\ref{ass:design}, $\sqrt L\{\hat d_{AA',i}(\mathbf z)-d_{AA',i}(\mathbf z)\}\xrightarrow{d}\mathcal N(0,V_{ss}(\mathbf z))$ with $s=(A,A',i)$ and $V_{ss}=\mathbf d_{AA',i}^\top\Sigma_\infty\mathbf d_{AA',i}$. Jointly over $s\in\mathcal S$ the limit is $\mathcal N(0,V_{\mathcal S}(\mathbf z))$ with $V_{\mathcal S}=G_{\mathcal S}\Sigma_\infty G_{\mathcal S}^\top$ and $G_{\mathcal S}(\mathbf z)=[\mathbf d_s(\mathbf z)^\top]_{s\in\mathcal S}$.
\end{corollary}

\subsection{Max-type simultaneous confidence regions}\label{sec:maxt}

A Pareto label depends on the signs of many score differences at once, so pointwise intervals are not enough. For a family $\mathcal S$ of triples as in Section~\ref{sec:targets}, define
\[
\mathcal T_{\rm symm}=\max_{s\in\mathcal S}\Big|\frac{\hat d_s-d_s}{\se_s}\Big|,
\]
let $\hat t_{\rm symm}(\alpha,\mathbf z)$ be an estimate of its $(1-\alpha)$-quantile, and define the simultaneous confidence rectangle
\[
C_{\rm symm,L}(1-\alpha,\mathcal S,\mathbf z)=\prod_{s\in\mathcal S}\big[\hat d_s\pm\hat t_{\rm symm}\se_s\big].
\]
We use a \emph{max-type} critical value because $\mathcal T_{\rm symm}\le t$ holds iff all individual intervals $[\hat d_s\pm t\se_s]$ cover simultaneously; the marginal quantile $z_{1-\alpha/2}$ does not control this event. 
The critical values are obtained by a parametric Gaussian bootstrap. Compute $\hat G_{\mathcal S}(\mathbf z)$ at $\hat{\tilde\psi}$, $\hat V_{\mathcal S}=\hat G_{\mathcal S}\widehat V_{\tilde\psi}\hat G_{\mathcal S}^\top$, $\hat\Gamma_{\mathcal S}=\diag(\sqrt{\hat V_{\mathcal S,ss}})$ and $\hat R_{\mathcal S}=\hat\Gamma_{\mathcal S}^{-1}\hat V_{\mathcal S}\hat\Gamma_{\mathcal S}^{-1}$. For $b=1,\dots,B_{\rm par}$ draw $\mathbf Z^{(b)}\sim\mathcal N(0,\hat R_{\mathcal S})$ and set $\mathcal T^{(b)}_{\rm symm}=\max_s|Z^{(b)}_s|$; $\hat t_{\rm symm}$ is the empirical $(1-\alpha)$-quantile of $\{\mathcal T^{(b)}_{\rm symm}\}_{b=1}^{B_{\rm par}}$. Because $d_{AA'',i}=d_{AA',i}+d_{A'A'',i}$, $\hat V_{\mathcal S}$ has rank at most $(M-1)p$ and is singular by construction when $M\ge3$ (a finite number of bootstrap refits can reduce its rank further); draws are therefore generated through an eigendecomposition of $\hat R_{\mathcal S}$ keeping only eigenvalues above a small tolerance. 

\begin{theorem}[Simultaneous coverage]\label{thm:maxt}
Under Assumption~\ref{ass:design}, let $\widehat V_{\tilde\psi}$ be $\widehat V_{\tilde\psi}^{\,F}$, or $\widehat V_{\tilde\psi}^{\,B}$ under the conditions of Proposition~\ref{prop:boot}. Suppose that the fixed prompt feature satisfies $\mathbf z\neq\mathbf 0$ and that $B_{\rm par}\to\infty$.
Then
$\lim_{L\to\infty}P\{d_{\mathcal S}(\mathbf z)\in C_{\rm symm,L}(1-\alpha,\mathcal S,\mathbf z)\}=1-\alpha$.
\end{theorem}
The condition $\mathbf z\neq\mathbf 0$ only excludes the zero vector, so it always holds when $\mathbf z$ contains an intercept. It is equivalent to $V_{ss}(\mathbf z)>0$ for every $s\in\mathcal S$ (Appendix~\ref{app:maxt}), so every score difference has a nondegenerate limit in Corollary~\ref{cor:delta}. At $\mathbf z=\mathbf 0$ all abilities vanish, every win probability equals $0.5$.

\subsection{Pareto certification}\label{sec:cert}

We now invert the rectangle into Pareto labels. Take $\mathcal S=\mathcal S_{\rm all}$ and $C_{\rm symm,L}$ with endpoints $[L_s,U_s]=[\hat d_s\pm\hat t_{\rm symm}\se_s]$. For $A<A'$ the forward bound is $L_{AA',i}$; the reverse bound is $L_{A'A,i}\coloneqq-U_{AA',i}$ (because $d_{A'A,i}=-d_{AA',i}$). 
\begin{definition}[Certification]\label{def:cert}
Model $A$ is
\begin{itemize}[leftmargin=1.5em,itemsep=0pt]
\item \emph{certified dominated} if $\exists A'\ne A$ with $L_{A'A,i}>0$ for all $i\in[p]$;
\item \emph{certified non-dominated} if for all $A'\neq A$, $\exists i$ with $L_{AA',i}>0$;
\item \emph{unresolved} otherwise.
\end{itemize}
\end{definition}
We write $\widehat{\mathcal P}(\mathbf z)$ and $\widehat{\mathcal F}(\mathbf z)$ for the sets of certified non-dominated and certified dominated models; by Theorem~\ref{thm:pareto-valid} below, certified non-dominated models belong to the true Pareto frontier. The three-way label avoids over-claiming Pareto membership when models are statistically close. The two certified sets are disjoint (a certified dominated $A$ has some $A'$ with $U_{AA',i}<0$ for all $i$, hence no $i$ with $L_{AA',i}>0$). For an $M\times p$ matrix of scores, with one row per model, we write $\mathrm{PF}(\cdot)$ for the set of models whose rows are non-dominated, so that $\mathcal P^\star(\mathbf z)=\mathrm{PF}(\bar\pi(\mathbf z))$, and we call $\mathrm{PF}(\hat{\bar\pi}(\mathbf z))$ the point-estimate frontier; it labels every model but ignores uncertainty.
\begin{theorem}[Validity]\label{thm:pareto-valid}
Under the conditions of Theorem~\ref{thm:maxt} with $C_{\rm symm,L}(1-\alpha,\mathcal S_{\rm all},\mathbf z)$, with asymptotic probability at least $1-\alpha$ every certified dominated model is truly (strictly) dominated and every certified non-dominated model belongs to $\mathcal P^\star(\mathbf z)$.
\end{theorem}
A strictly dominated model is not on the frontier, so the theorem bounds the frontier from both sides: with asymptotic probability at least $1-\alpha$,
\[
\widehat{\mathcal P}(\mathbf z)\subseteq\mathcal P^\star(\mathbf z)\subseteq[M]\setminus\widehat{\mathcal F}(\mathbf z).
\]
The certified non-dominated models are a confidence subset of the frontier, and the models that are not certified dominated, that is, the certified non-dominated and the unresolved ones, are a confidence superset of it.
Validity controls false certification; the next result shows that the price paid for it, the unresolved class, disappears in large samples when no score difference is exactly zero.
\begin{proposition}[Certification becomes complete]\label{prop:cert-consistent}
Under the conditions of Theorem~\ref{thm:pareto-valid}, suppose in addition that $d_s(\mathbf z)\neq0$ for every $s\in\mathcal S_{\rm all}$. Then
\[
P\big\{\text{the certified non-dominated set equals }\mathcal P^\star(\mathbf z)\text{ and the certified dominated set equals }\mathcal F^\star(\mathbf z)\big\}\to1,
\]
so the fraction of unresolved models converges to zero in probability.
\end{proposition}
The rate at which the unresolved class empties is governed by the smallest standardized gap $\min_s|d_s|/\sqrt{V_{ss}}$: models whose scores nearly coincide on every objective, or that are rarely compared (large $V_{ss}$), stay unresolved longest, as \cref{fig:intro-cert} illustrates.

\Cref{alg:cert} states the complete procedure. It continues from \cref{alg:est}: the comparisons are resampled to estimate the covariance of $\hat{\tilde\psi}$, the delta method carries it to the score differences, the Gaussian bootstrap provides one critical value for the whole family $\mathcal S_{\rm all}$, and the intervals are read according to Definition~\ref{def:cert}. The same rectangle also yields simultaneous rank confidence sets for every objective (Appendix~\ref{app:rank}).

Two features of the procedure deserve emphasis. Because $\hat{\bar\pi}_{A,i}$ and $\hat{\bar\pi}_{A',i}$ share parameters and opponents, their difference has a covariance that cannot be recovered from marginal intervals for the two scores; the inference is therefore built on the differences themselves. And multiplicity is handled once: a single rectangle, calibrated to the strong dependence among the differences, makes every sign statement behind the labels hold simultaneously, with no further correction when passing from differences to labels or from one model to the whole frontier.

\begin{algorithm}[h]
\caption{Prompt-MV: simultaneous inference on score differences and Pareto certification}\label{alg:cert}
\begin{algorithmic}[1]
\Require comparisons $\mathcal D$; prompt $\mathbf z$; output $\hat{\tilde\psi}$, $\hat{\bar\pi}(\mathbf z)$, $\hat d_{\mathcal S_{\rm all}}(\mathbf z)$ of \cref{alg:est}; level $\alpha$; bootstrap sizes $B_{\rm boot}$, $B_{\rm par}$; truncation level $\tau_L$
\Ensure simultaneous intervals $[L_s,U_s]$, $s\in\mathcal S_{\rm all}$; label of every model
\For{$b=1,\dots,B_{\rm boot}$} \Comment{covariance of $\hat{\tilde\psi}$}
  \State Draw $L$ comparisons from $\mathcal D$ with replacement and refit the CMLE \eqref{eq:cmle} to obtain $\hat{\tilde\psi}^{*b}\in\Gs$
  \State $\hat{\tilde\psi}^{*b}_\tau\gets\hat{\tilde\psi}+\min\{1,\tau_L/(\sqrt L\,\|\hat{\tilde\psi}^{*b}-\hat{\tilde\psi}\|)\}(\hat{\tilde\psi}^{*b}-\hat{\tilde\psi})$ \Comment{truncation}
\EndFor
\State $\widehat V_{\tilde\psi}\gets$ sample covariance of $\hat{\tilde\psi}^{*1}_\tau,\dots,\hat{\tilde\psi}^{*B_{\rm boot}}_\tau$
\State $\hat{\mathbf g}_{A,i}(\mathbf z)\gets\frac1{2(M-1)}\sum_{B\neq A}D_{AB,\mathbf z}^\top\mathcal J(\hat\eta_{AB}(\mathbf z))\mathbf e_i$ for all $(A,i)$; \quad $\hat G_{\mathcal S}\gets\big[(\hat{\mathbf g}_{A,i}-\hat{\mathbf g}_{A',i})^\top\big]_{(A,A',i)\in\mathcal S_{\rm all}}$ \Comment{delta method}
\State $\hat V_{\mathcal S}\gets\hat G_{\mathcal S}\widehat V_{\tilde\psi}\hat G_{\mathcal S}^\top$; \quad $\se_s\gets\sqrt{\hat V_{\mathcal S,ss}}$; \quad $\hat R_{\mathcal S}\gets\hat\Gamma_{\mathcal S}^{-1}\hat V_{\mathcal S}\hat\Gamma_{\mathcal S}^{-1}$ with $\hat\Gamma_{\mathcal S}=\diag(\se_s)$
\For{$b=1,\dots,B_{\rm par}$} \Comment{max-type calibration}
  \State Draw $\mathbf Z^{(b)}\sim\mathcal N(0,\hat R_{\mathcal S})$ and set $\mathcal T^{(b)}_{\rm symm}\gets\max_{s\in\mathcal S_{\rm all}}|Z^{(b)}_s|$
\EndFor
\State $\hat t_{\rm symm}\gets$ empirical $(1-\alpha)$-quantile of $\{\mathcal T^{(b)}_{\rm symm}\}_{b=1}^{B_{\rm par}}$
\State $L_s\gets\hat d_s-\hat t_{\rm symm}\se_s$, \ $U_s\gets\hat d_s+\hat t_{\rm symm}\se_s$ for $s\in\mathcal S_{\rm all}$; reverse bounds $L_{A'A,i}\gets-U_{AA',i}$
\For{each model $A\in[M]$} \Comment{Pareto labels}
  \If{there is $A'\neq A$ with $L_{A'A,i}>0$ for all $i\in[p]$}
    \State label $A$ \emph{certified dominated}
  \ElsIf{for every $A'\neq A$ there is $i$ with $L_{AA',i}>0$}
    \State label $A$ \emph{certified non-dominated}
  \Else
    \State label $A$ \emph{unresolved}
  \EndIf
\EndFor
\State \Return $\{[L_s,U_s]\}_{s\in\mathcal S_{\rm all}}$ and the labels
\end{algorithmic}
\end{algorithm}

\section{Experiments}\label{sec:exp}

We complement the theory with simulations, in which the truth is known, and with a study of the UltraFeedback data. The simulations ask three questions: does modeling the interaction matrix and the prompt improve the point estimates of the win probabilities and of $\bar\pi$; are the simultaneous intervals and certified labels valid, and what happens to working models that ignore $W$ or the prompt; and when does certification change the answer relative to the point estimate? Formal metric definitions, numerical settings and pseudocode are in Appendix~\ref{app:exp}.

\subsection{Simulation design}\label{sec:exp-design}\label{sec:exp-dgp}

All synthetic data are generated from model \eqref{eq:model}. 
Sensitivities are $\beta^\star_{A,i,h}=\varsigma_{A,i,h}\,\xi_{A,i,h}$, $h\in[d]$, with $\xi\sim\mathcal N(1,0.35^2)$, $\varsigma\sim\mathrm{Unif}\{\pm1\}$, then centered across models, $\beta^\star_{A,i,h}\leftarrow\beta^\star_{A,i,h}-\frac1M\sum_{A'}\beta^\star_{A',i,h}$ (so \eqref{eq:gauge} holds). The interaction matrix has strictly-lower entries $|w^\star_{ij}|\sim\mathrm{Unif}[\omega,1.5\,\omega]$ with independent random signs, mirrored to be symmetric with zero diagonal; the default is $\omega=2$. Each record draws an ordered pair of distinct models $(A,B)$ uniformly, so either model of a pair is equally likely to be listed first, draws $\mathbf z\sim\mathcal N(0,I_d)$, computes $\theta^\star_i(A,B\mid\mathbf z)=\tfrac12(\bm\beta^\star_{A,i}-\bm\beta^\star_{B,i})^\top\mathbf z$ and samples $\mathbf y\sim P(\cdot\mid A,B,\mathbf z)$ from the exact $2^p$-state Ising distribution \eqref{eq:model}. This design satisfies Assumption~\ref{ass:design}: all pairs are compared, $\E[\mathbf z\mathbf z^\top]=I_d$, and the Gaussian features have finite third moments.

The mechanism has a small number of adjustable parameters: the number of models $M$, the number of objectives $p$, the feature dimension $d$, the number of records $n$, the interaction scale $\omega$, and the distribution over model pairs, which is uniform unless stated otherwise. Each experiment below generates its data by this mechanism and varies one or two of these parameters while holding the others fixed; the values are listed in \cref{tab:exp-overview} of Appendix~\ref{app:exp}. When prediction on unseen comparisons is evaluated, the $n$ records are split at random into a training set containing a fraction $\tau$ of them, whose size is the $L$ of Section~\ref{sec:est}, and a validation set that is used only for the prediction criteria. Because the data-generating process is a Prompt-MV model with parameter $\tilde\psi^\star=(\tilde\beta^\star,w^\star)$, which is centered and hence in the gauge, all true quantities are available by exact enumeration of $\mathcal Y$. We write $\pi^\star_{AB,i}(\mathbf z)$, $\bar\pi^\star(\mathbf z)$ and $d^\star_{\mathcal S}(\mathbf z)$ for the pairwise win probabilities, the average-win scores and the score differences evaluated at $\tilde\psi^\star$. Leaderboard quantities are evaluated at $Q$ prompts $\mathbf z_1,\dots,\mathbf z_Q\overset{iid}\sim\mathcal N(0,I_d)$, which are drawn once and reused by all methods and replications. 

We compare four methods shown in \cref{tab:methods}. Scalar produces one win probability per model pair and prompt; to compare it on $p$ objectives we assign this probability to every objective, so the $p$ columns of its average-win matrix coincide and its score differences are identical across objectives. All methods are fitted to the same training comparisons with the same optimizer and passed through the same pipeline, from win probabilities to $\bar\pi$, score differences and, for inference, the bootstrap and max-type calibration of Section~\ref{sec:uq} (details in Appendix~\ref{app:exp-methods}).

\begin{table}[htbp]
\centering\small
\begin{tabular}{p{2.3cm}p{6cm}p{2.3cm}p{4cm}}
\toprule
Method & Fitted by & Number of parameters & Pairwise win probability $\pi^{(m)}_{AB,i}(\mathbf z;\tilde\psi)$\\
\midrule
Prompt-MV & CMLE with $(\tilde\beta,W)$ & $Mpd+\binom p2$ & $\frac{1+\mu_i(D_{AB,\mathbf z}\tilde\psi)}2$\\
Constant-MV & CMLE with $(r,W)$, $\mathbf z$-free & $Mp+\binom p2$ & $\frac{1+\mu_i(\frac12(r_A-r_B),w)}2$\\
Separate & per-objective logistic, $S\in\R^{M\times p\times d}$ & $Mpd$ & $\sigma((S_{A,i}-S_{B,i})^\top\mathbf z)$\\
Scalar & logistic on sign label, $S\in\R^{M\times d}$ & $Md$ & $\sigma((S_A-S_B)^\top\mathbf z)$ (all $i$)\\
\bottomrule
\end{tabular}
\caption{The four methods compared. Average-win scores, score differences and Jacobians follow from the last column by averaging over $B\ne A$, differencing over pairs of models, and the chain rule of Section~\ref{sec:delta}.}
\label{tab:methods}
\end{table}

Each experiment is repeated over $R$ Monte Carlo replications with freshly generated data, and we report averages with Monte Carlo standard errors. Point estimation is assessed by the marginal prediction error $E^{\rm marg}$, the distance between estimated and true pairwise win probabilities of a validation comparison normalized by $\sqrt p$; the average-win error $E^{\bar\pi}$, the root mean squared error of the leaderboard $\bar\pi$ over the $Q$ evaluation prompts; the joint error $E^{\rm joint}$, the Kullback--Leibler divergence from the true distribution of $\mathbf y$ on $\{-1,1\}^p$ to the fitted one, averaged over validation comparisons; and the parameter errors $E^{r}$ (latent scores) and $E^{W}=\|\hat W-W^\star\|_2$, where $\|\cdot\|_2$ is the Euclidean norm of the entries. For inference, each method's covariance is obtained from $B_{\rm boot}$ bootstrap refits and each prompt's critical value from $B_{\rm par}$ Gaussian draws. The joint coverage is the proportion of replication-prompt pairs in which every interval covers the true difference, the probability bounded in Theorem~\ref{thm:maxt}; we also report the average width and the RMSE of $\hat d$. For Pareto labels, precision is the proportion of certified models whose label is correct and recall the proportion of truly Pareto models certified as such.

\subsection{Point estimation and prediction}\label{sec:exp-point}

\begin{figure}[htbp]
    \centering
    \begin{subfigure}[b]{0.32\textwidth}
        \centering
        \includegraphics[width=\textwidth]{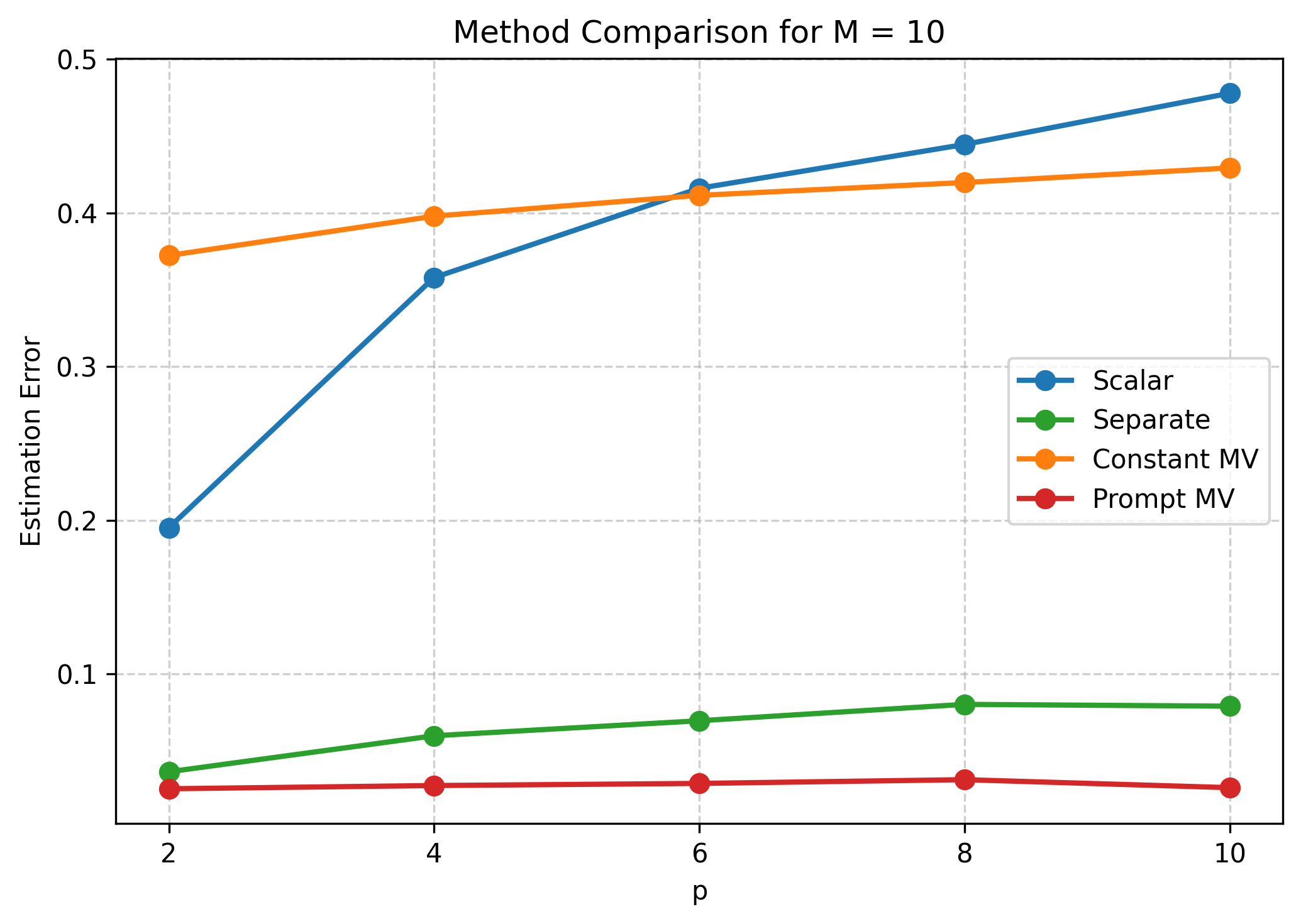}
        \caption{$M = 10$}
        \label{fig:pM-10}
    \end{subfigure}
    \hfill
    \begin{subfigure}[b]{0.32\textwidth}
        \centering
        \includegraphics[width=\textwidth]{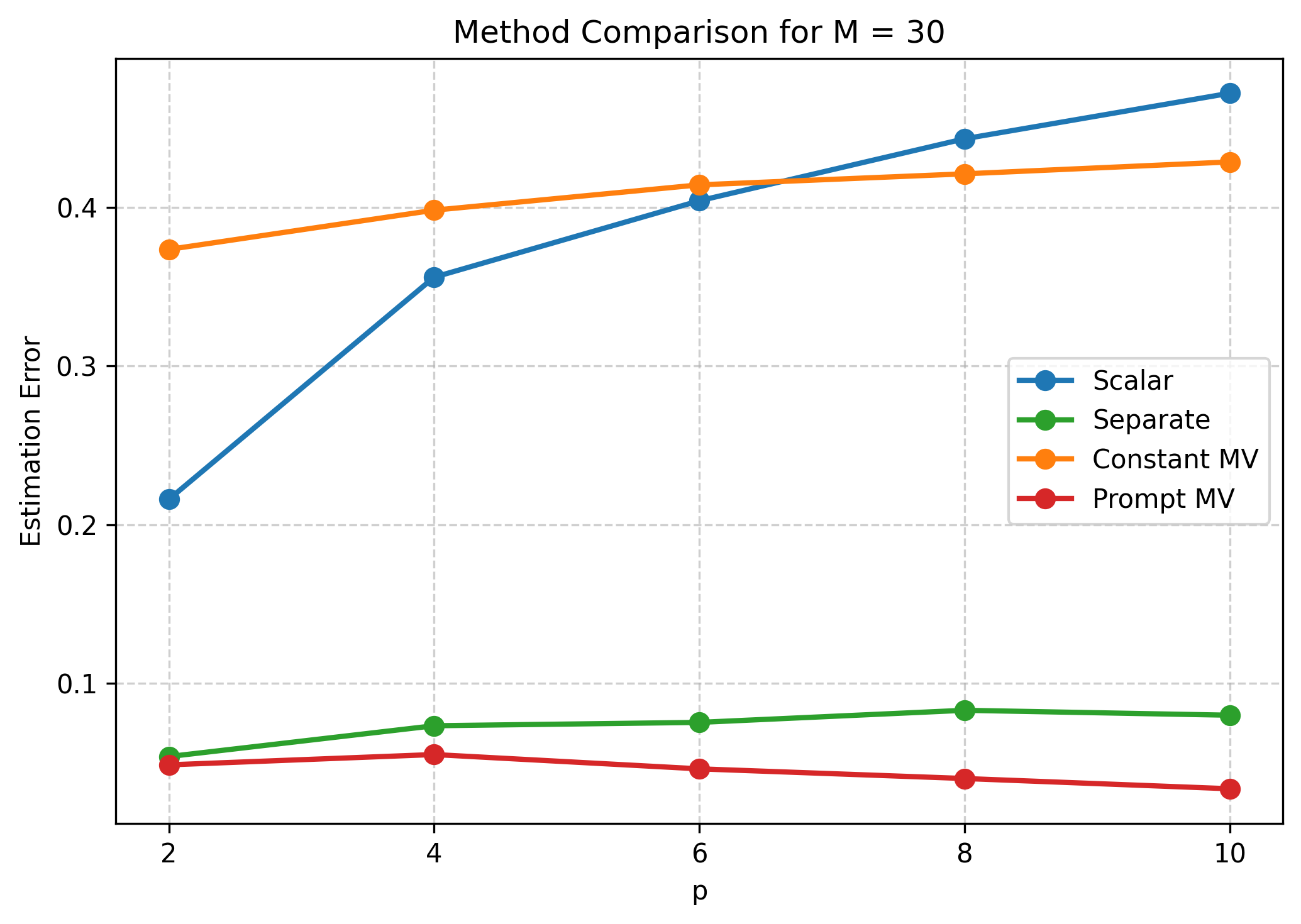}
        \caption{$M = 30$}
        \label{fig:pM-30}
    \end{subfigure}
    \hfill
    \begin{subfigure}[b]{0.32\textwidth}
        \centering
        \includegraphics[width=\textwidth]{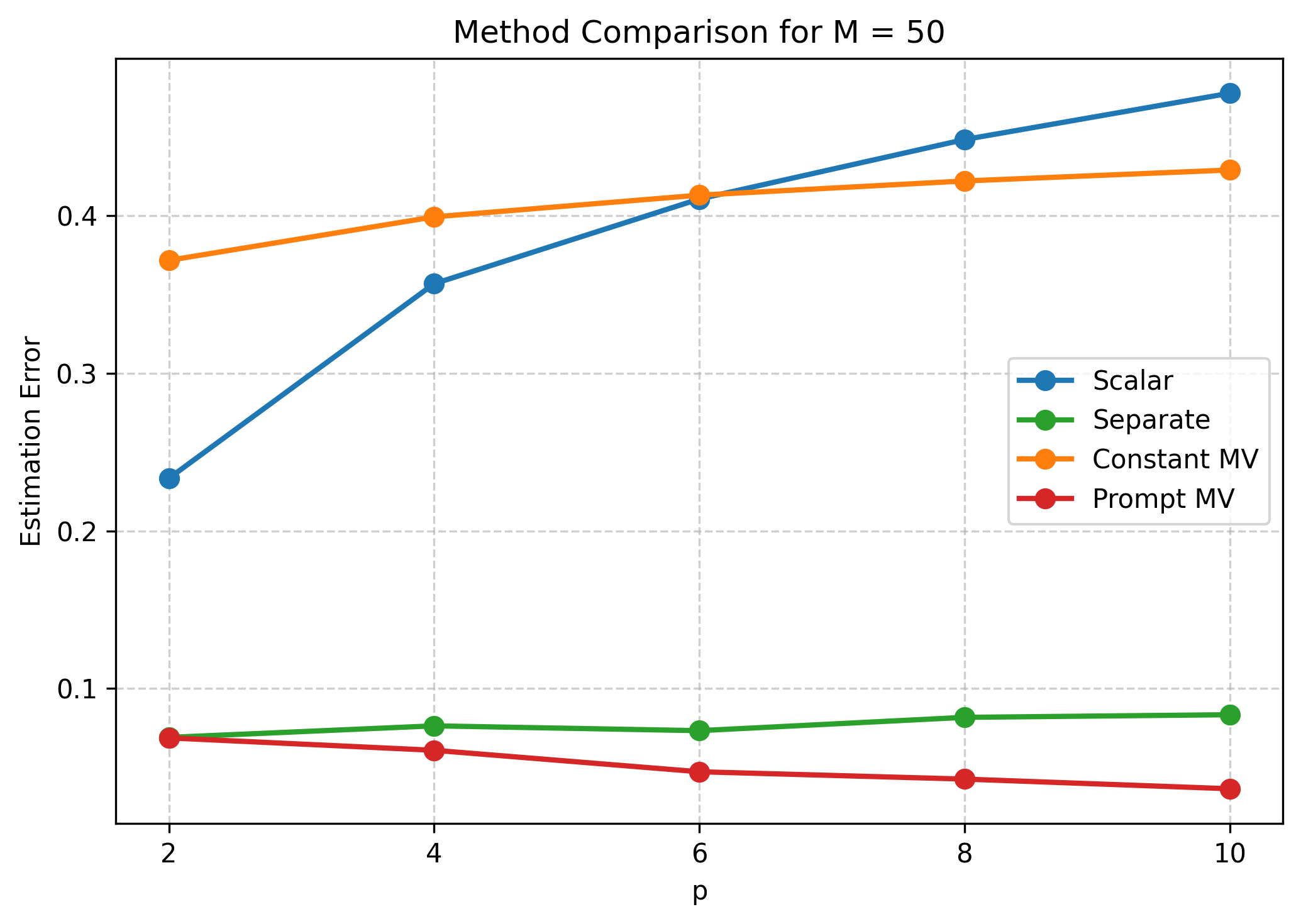}
        \caption{$M = 50$}
        \label{fig:pM-50}
    \end{subfigure}
    \caption{Marginal prediction error (normalized by $\sqrt p$) versus the number of objectives $p$, for three numbers of models. Prompt-MV is lowest throughout; the Scalar error grows with $p$.}
    \label{fig:pM}
\end{figure}

We begin with the point estimates, since every downstream quantity is a function of them. The first experiment asks how the errors scale with the size of the problem\label{sec:exp-pM}. It varies the number of objectives $p$ from $2$ to $10$ for $M=10$, $30$ and $50$ models, with $\omega=2$ and a sample size $n=\max\{6000,40(Mp+p^2)\}$ that grows with the parameter dimension, so that larger problems are not penalized merely by having fewer records per parameter (\cref{fig:pM}). Prompt-MV has the lowest error for every $(p,M)$; only at $p=2$, where a single interaction leaves little dependence to exploit, is Separate on par with it. The error of Prompt-MV stays flat for $M=10$ and decreases with $p$ for $M=30$ and $50$, partly because $n$ grows with $p$, so the proposed model remains statistically effective over the tested range ($p\le10$) despite its $2^p$ outcome states and $\binom p2$ interaction parameters. Separate stays close behind but its error creeps up with $p$, so the gap between the two widens. The Scalar error grows steeply with $p$: at $p=2$ a single score summarizes two objectives reasonably well, and Scalar is clearly better than Constant-MV, but as it must explain more and more objectives with different winners its error rises, reaches that of Constant-MV around $p=6$ and exceeds it beyond. Constant-MV, which ignores the prompt, stays at a high level of about $0.4$ throughout. Which of the two weakest methods is worse therefore depends on $p$: collapsing the objectives costs little when there are two of them, but becomes the largest misspecification once there are several.

\begin{figure}[htbp]
    \centering
    \begin{subfigure}[b]{0.48\textwidth}
        \centering
        \includegraphics[width=\textwidth]{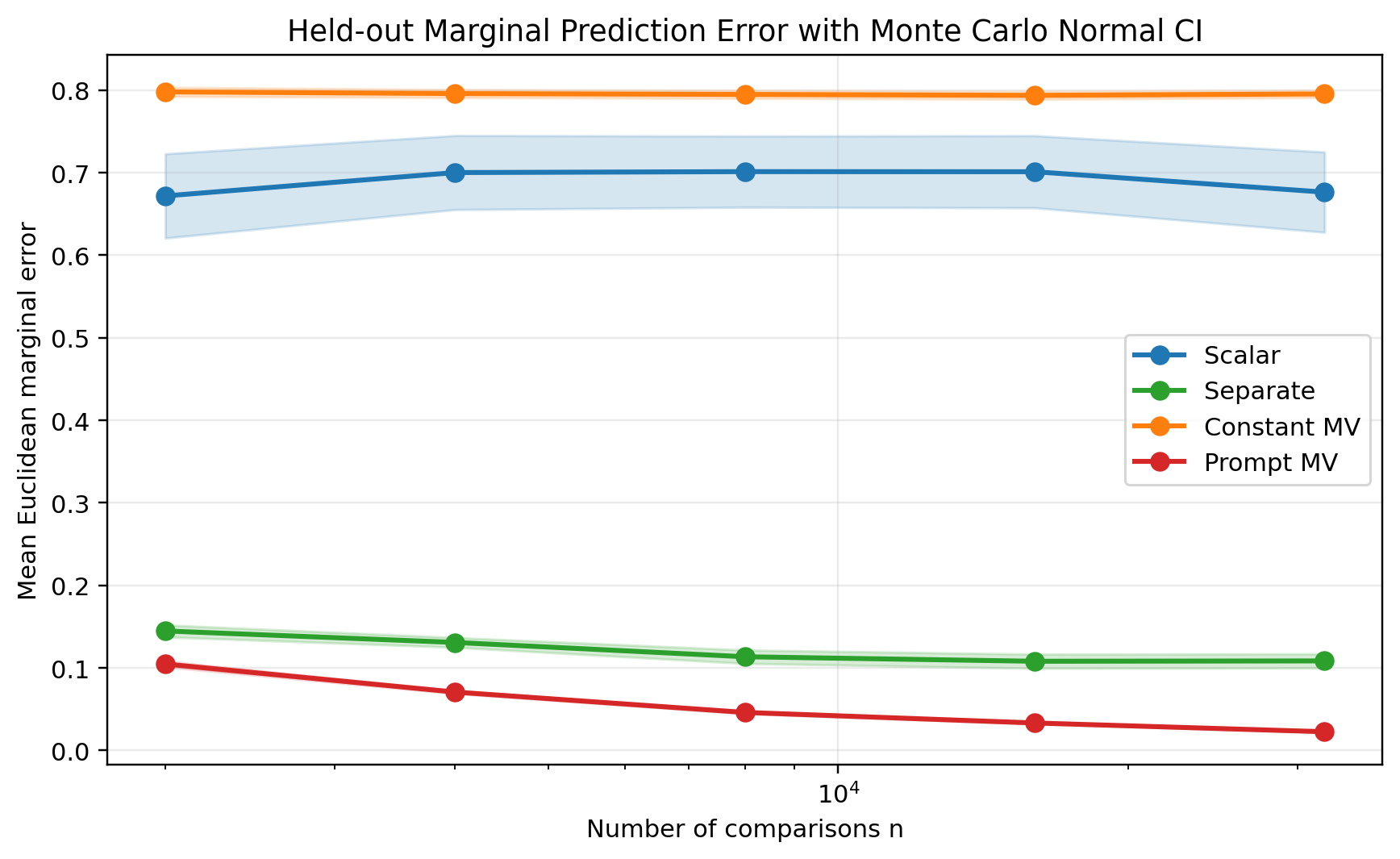}
        \caption{Marginal prediction error}
        \label{fig:pred-n-a}
    \end{subfigure}
    \hfill
    \begin{subfigure}[b]{0.48\textwidth}
        \centering
        \includegraphics[width=\textwidth]{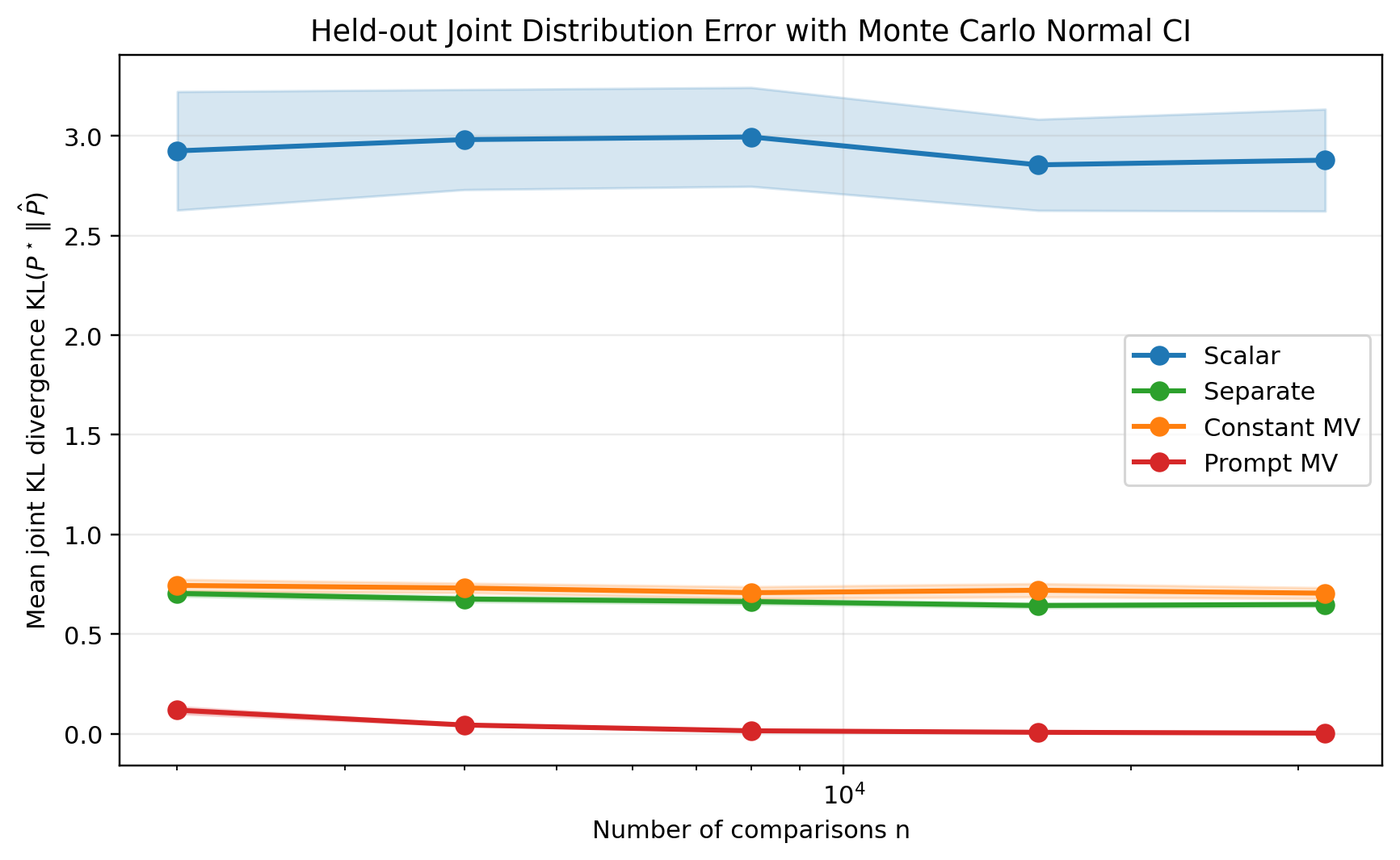}
        \caption{Joint error $E^{\rm joint}$}
        \label{fig:pred-n-kl}
    \end{subfigure}
    \caption{Held-out prediction error versus the sample size $n$ ($M=10$, $p=4$): (a) marginal prediction error (Euclidean distance, not normalized by $\sqrt p$), (b) joint KL error. Bands: Monte Carlo $95\%$ confidence intervals.}
    \label{fig:pred-n}
\end{figure}

\begin{figure}[htbp]
    \centering
    \begin{subfigure}[b]{0.48\textwidth}
        \centering
        \includegraphics[width=\textwidth]{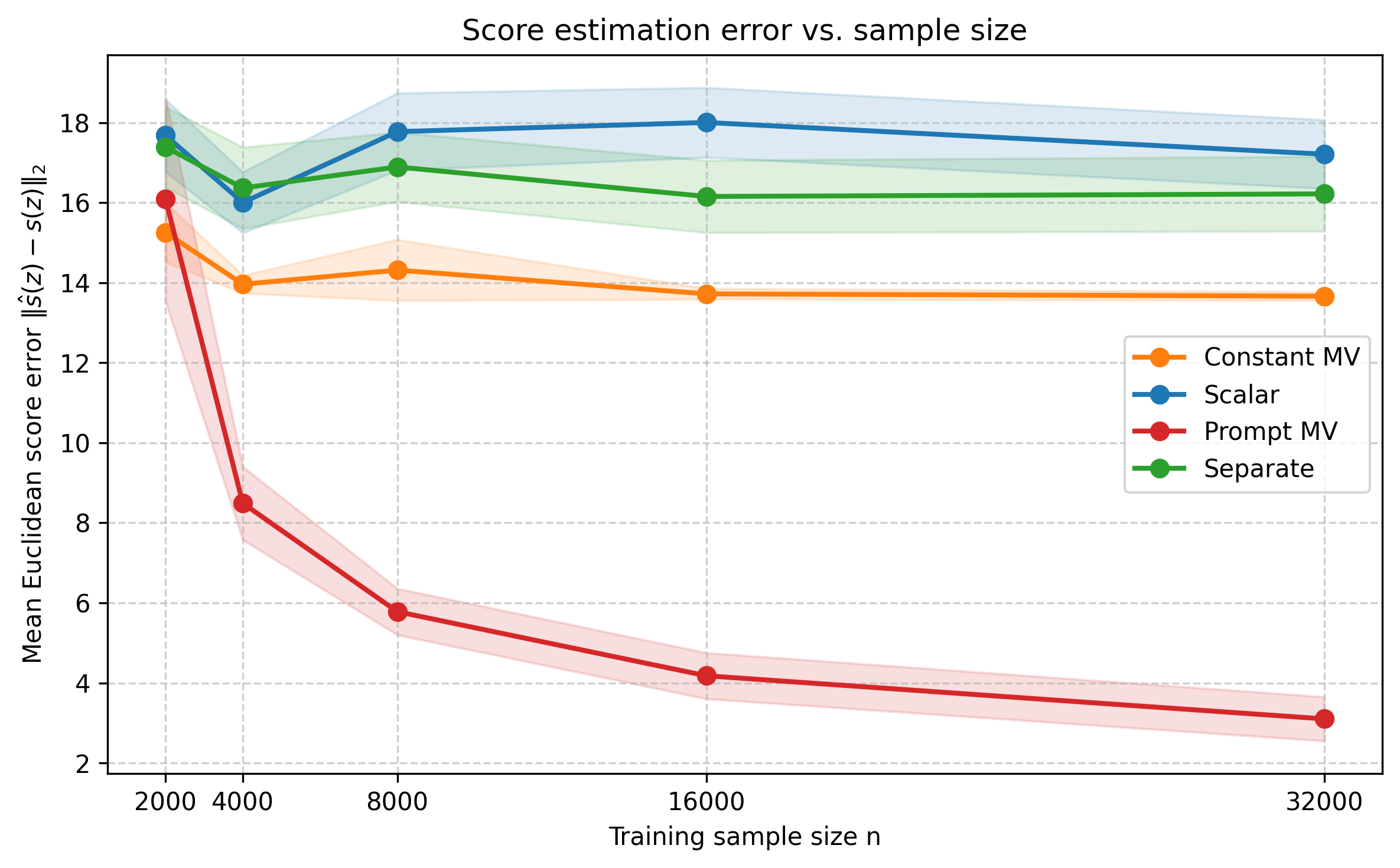}
        \caption{Score error $E^{r}$}
        \label{fig:par-n-r}
    \end{subfigure}
    \hfill
    \begin{subfigure}[b]{0.48\textwidth}
        \centering
        \includegraphics[width=\textwidth]{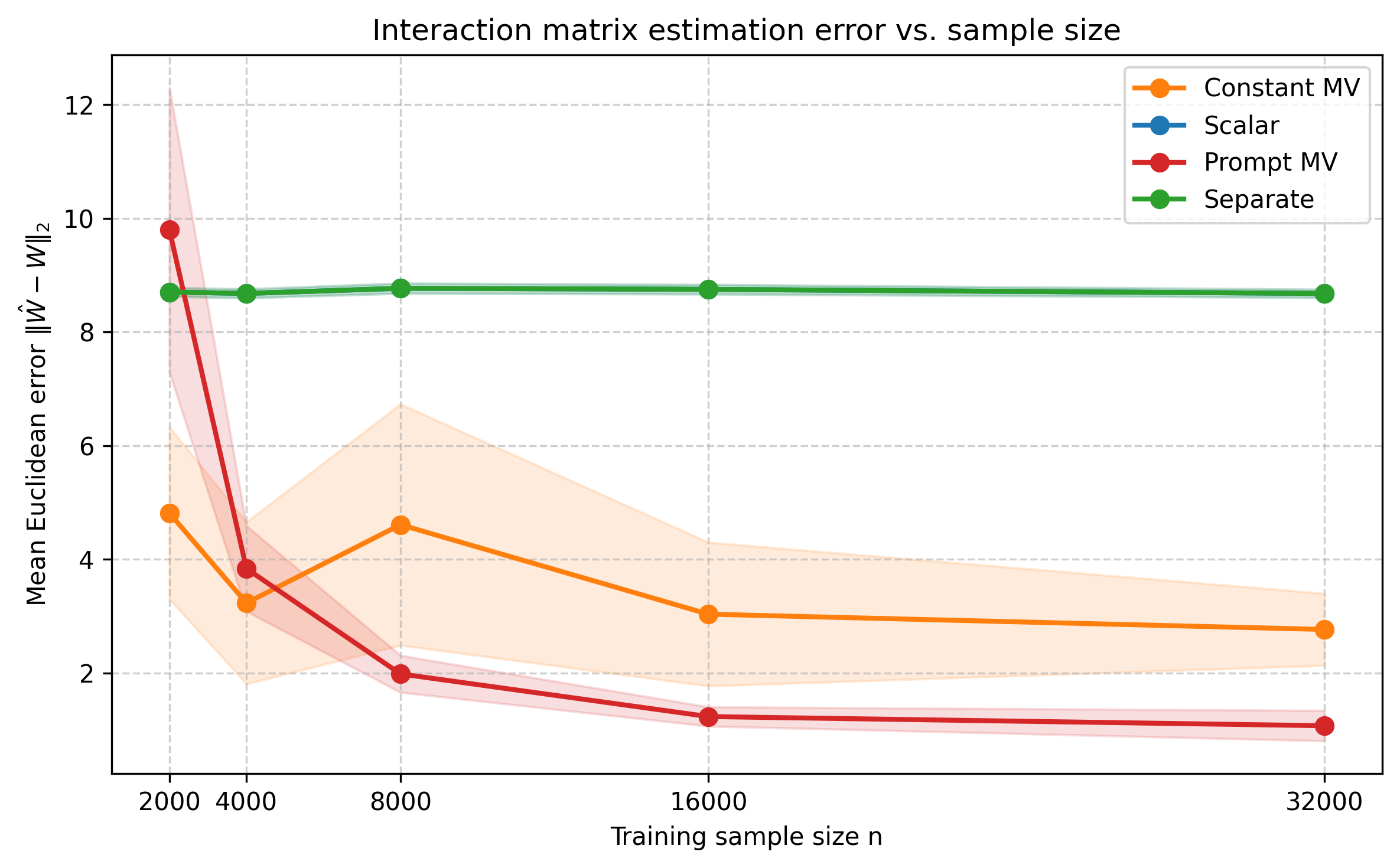}
        \caption{Interaction error $E^{W}$}
        \label{fig:par-n-w}
    \end{subfigure}
    \caption{Parameter-estimation error versus the sample size $n$ ($M=10$, $p=4$; all $n$ records used for fitting): (a) latent score error, (b) interaction-matrix error. Only Prompt-MV keeps improving on both. Bands: Monte Carlo $95\%$ confidence intervals.}
    \label{fig:par-n}
\end{figure}

The first experiment shows that Prompt-MV predicts best at a given sample size\label{sec:exp-predn}. We next ask whether the fit keeps improving, and whether the parameters themselves are recovered, as the sample grows, which is what the asymptotic theory of Section~\ref{sec:uq} presupposes. The second experiment fixes $M=10$, $p=4$, $d=5$ and $\omega=2$ and varies $n$ from $2000$ to $32000$. \Cref{fig:pred-n} reports the held-out marginal prediction error and the joint error, and \cref{fig:par-n} the latent score error and the interaction error, for which all $n$ records are used for fitting. For Separate and Scalar, which have no interaction matrix, $\hat W$ is taken to be zero. Only Prompt-MV shows decreasing errors on all four criteria as $n$ grows: over this range its marginal error falls by a factor of about five, its joint error to nearly zero, and its score and interaction errors by factors of about five and nine. At the smallest sample size its interaction error is still close to $\|W^\star\|_2$, so $W$ needs a moderate sample before it is pinned down. Separate improves only until it hits a bias floor, as predicted by misspecification: its fitted score estimates a marginal log-odds, which differs from the conditional baseline $r^\star$ when $W^\star\neq0$, and its joint error barely decreases. Constant-MV recovers $W$ reasonably well, though with considerable variability across replications, but not the prompt-dependent scores; its joint error stays at the level of Separate, and the prediction errors of Scalar and Constant-MV are large and flat. For Separate and Scalar the flat line in \cref{fig:par-n-w} equals $\|W^\star\|_2$.

\begin{figure}[htbp]
    \centering
    \begin{subfigure}[b]{0.32\textwidth} \centering\includegraphics[width=\textwidth]{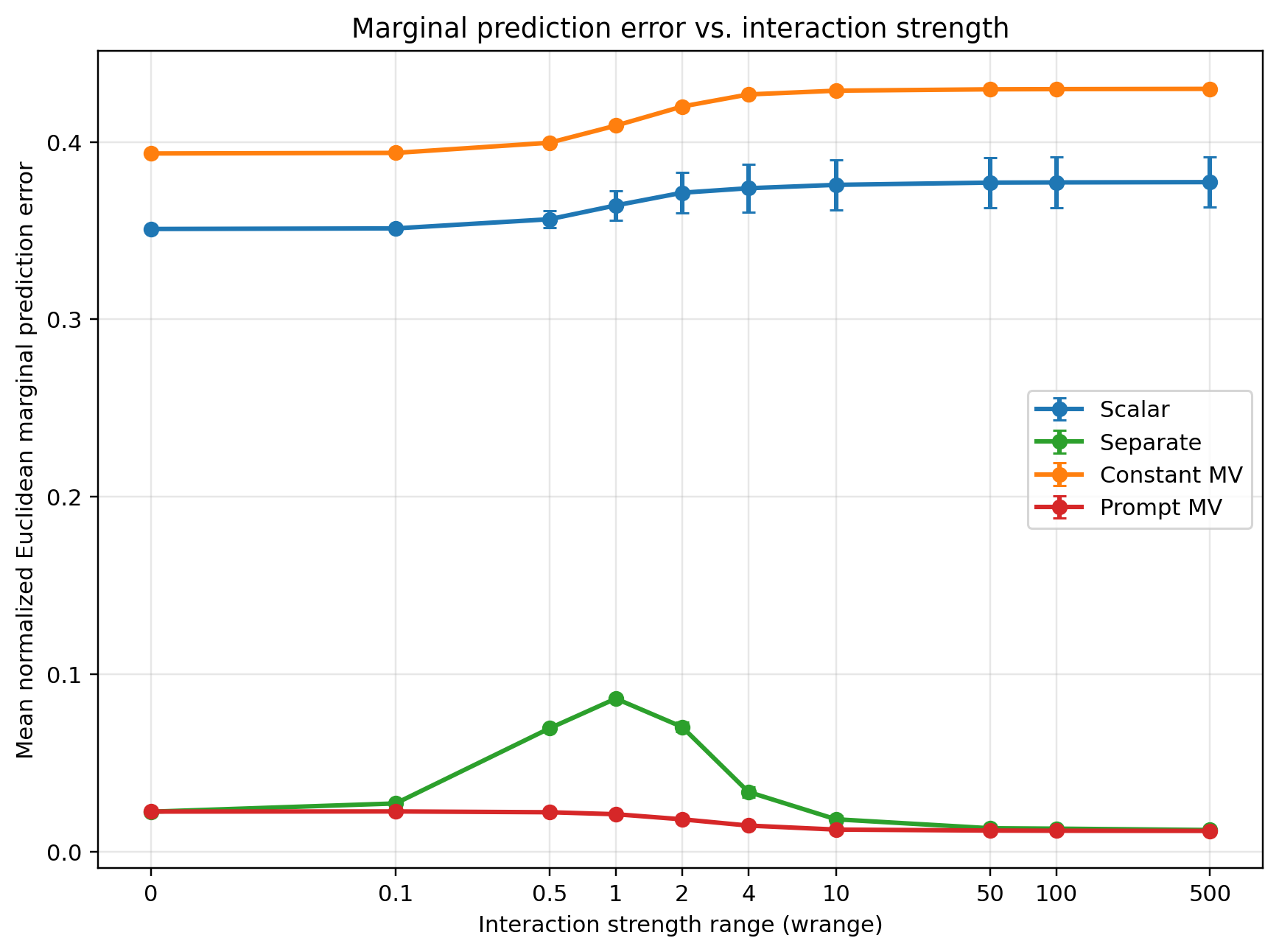}
        \caption{$E^{\rm marg}$ versus $\omega$}
        \label{fig:wrange-a}
    \end{subfigure}
    \hfill
    \begin{subfigure}[b]{0.32\textwidth}
        \centering
        \includegraphics[width=\textwidth]{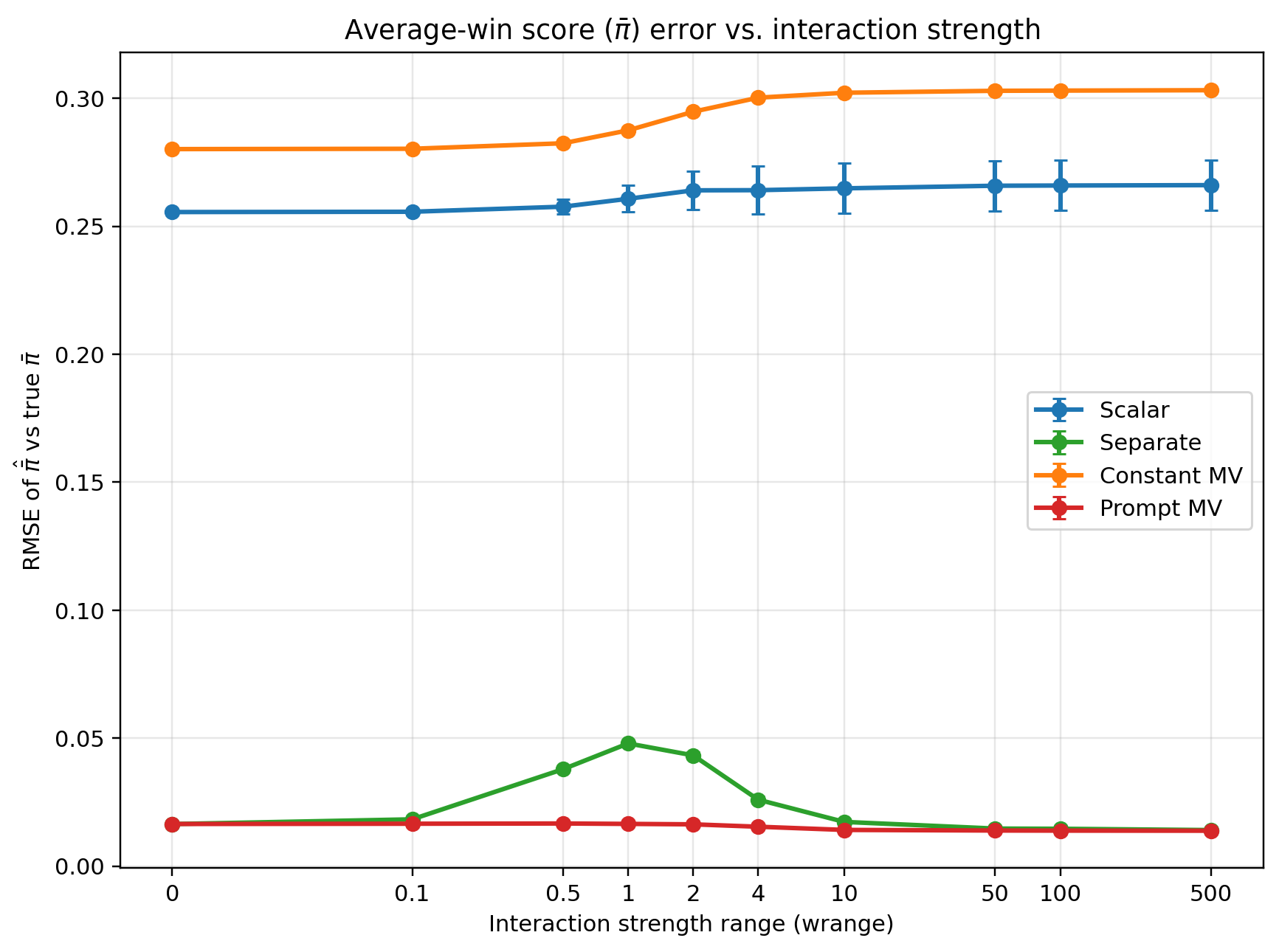}
        \caption{$E^{\bar\pi}$ versus $\omega$}
        \label{fig:wrange-b}
    \end{subfigure}
    \hfill
    \begin{subfigure}[b]{0.32\textwidth}
        \centering
        \includegraphics[width=\textwidth]{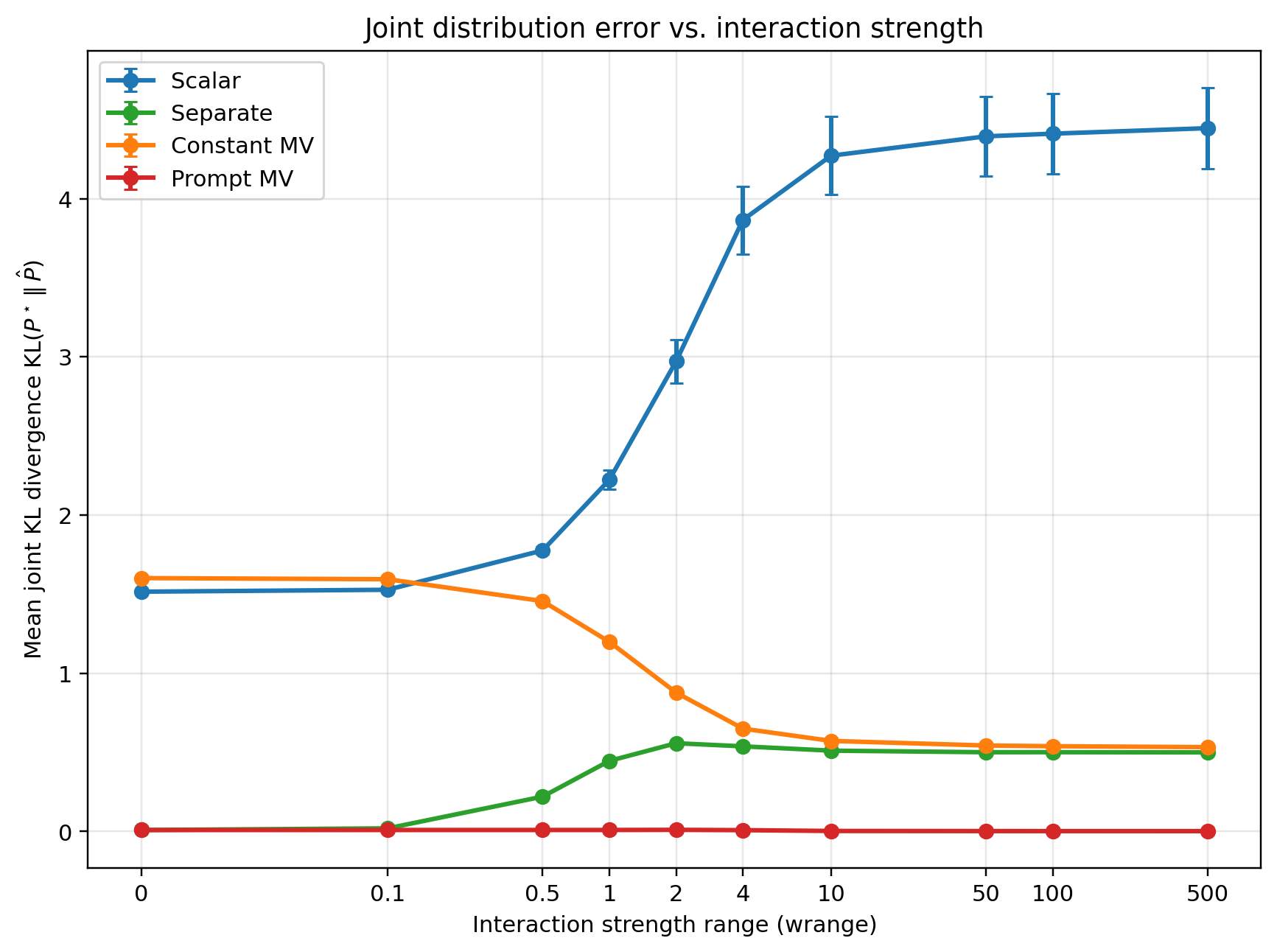}
        \caption{$E^{\rm joint}$ versus $\omega$}
        \label{fig:wrange-c}
    \end{subfigure}
    \caption{Marginal prediction error (a), average-win error (b) and joint KL error (c) versus the interaction scale $\omega$ (symmetric log axis; $\omega=0$ means $W^\star=0$). Prompt-MV is best or on par with the best at every $\omega$. Separate matches it on the marginal criteria at $\omega=0$ and again for very strong interactions, but not on the joint criterion. Bars: $\pm$ one standard error.}
    \label{fig:wrange}
\end{figure}

Both experiments so far fix the interaction scale at $\omega=2$\label{sec:exp-wrange}. The third experiment varies it from $0$, where $W^\star=0$, to $500$, with the data otherwise generated as in Section~\ref{sec:exp-dgp} and everything else held fixed, and compares the four methods on the marginal error, the average-win error and the joint error (\cref{fig:wrange}). On the marginal error, Prompt-MV is the best or on par with the best at every $\omega$, at about $0.02$ throughout, and is slightly beaten only at $\omega=0$, where Separate is well specified and Prompt-MV estimates an interaction matrix that is in fact zero. As $\omega$ grows, the error of Separate rises to about four times that of Prompt-MV near $\omega=1$, then falls again and coincides with it for very strong interactions. Scalar and Constant-MV are an order of magnitude worse throughout: collapsing the objectives or ignoring the prompt is a far larger misspecification than ignoring $W$. The average-win error (\cref{fig:wrange-b}) shows the same pattern. The recovery of Separate at large $\omega$ reflects the data rather than the model. In \eqref{eq:model} the quadratic term grows in proportion to $\omega$, whereas the linear term does not. Taking its largest value out of the numerator and the denominator as a common factor gives
\[
P(\mathbf y\mid A,B,\mathbf z)\propto\exp\big(\theta^\top\mathbf y\big)\,\exp\Big\{\sum_{i<j}w^\star_{ij}y_iy_j-\max_{\mathbf y'}\sum_{i<j}w^\star_{ij}y'_iy'_j\Big\}.
\]
The second factor equals one for the configurations that maximize the quadratic term and decays exponentially in $\omega$ for all others, so although every configuration keeps a positive probability, as in Section~\ref{sec:setup}, only the maximizers remain, and among them only the linear term matters. The quadratic term is unchanged under $\mathbf y\mapsto-\mathbf y$, and with strengths drawn from a continuous law the maximizers are a single pair $\pm\mathbf s$, so almost every comparison yields $\pm\mathbf s$, with $P(\mathbf Y=\mathbf s)\approx\sigma(2\mathbf s^\top\theta)$, although the collapse needs a larger $\omega$ when the signs of $W^\star$ conflict. Each marginal is then $P(Y_i=1)\approx\sigma(2s_i\mathbf s^\top\theta)$, and since $2s_i\mathbf s^\top\theta=s_i\sum_j s_j(\bm\beta_{A,j}-\bm\beta_{B,j})^\top\mathbf z$ is linear in $\mathbf z$, it is exactly the form fitted by Separate, with $S_{A,i}=s_i\sum_js_j\bm\beta_{A,j}$. Constant-MV predicts about $1/2$ for every pair, since $\theta(-\mathbf z)=-\theta(\mathbf z)$ and $\mathbf z$ is symmetric about zero, and its marginal error rises slightly because the log-odds $2s_i\mathbf s^\top\theta$ add up the ability differences on all $p$ objectives and push the true marginals toward $0$ or $1$.

The joint error (\cref{fig:wrange-c}) shows what the marginal criteria miss. Prompt-MV stays close to zero at every $\omega$, whereas the joint error of Separate grows with $\omega$ and stays high exactly where its marginals recover, since a product of marginals cannot concentrate on two configurations. The joint error of Constant-MV falls, because after the collapse what it misses is a single binary outcome rather than $p$ of them. Scalar is the worst and deteriorates further as the coupling strengthens.

\subsection{Simultaneous coverage and Pareto certification}\label{sec:exp-uq}\label{sec:exp-uqres}

Accurate point estimates do not by themselves make intervals valid, and the baselines above are biased, so the next question is what their intervals and certificates deliver. The fourth experiment checks the guarantees of Section~\ref{sec:uq}, namely the joint coverage of the simultaneous intervals (Theorem~\ref{thm:maxt}) and the validity of the certified labels (Theorem~\ref{thm:pareto-valid}), and it shows how the four methods trade validity against power. Data are generated as in Section~\ref{sec:exp-dgp} with $M=15$, $p=4$, $d=8$ and $\omega=1$, and with the sample size varied from $10^4$ to $1.6\times10^5$; all records are used for fitting. In each of the $R$ replications every method is fitted, its covariance is estimated from $B_{\rm boot}$ bootstrap refits, and the symmetric max-$t$ rectangle on $\mathcal S_{\rm all}$ is formed at each of the $Q$ evaluation prompts with $B_{\rm par}$ Gaussian draws. The evaluation prompts are redrawn in each replication, and the data, the prompts and the bootstrap resamples are shared by the four methods.

\begin{figure}[htbp]
    \centering
    \begin{subfigure}[b]{0.32\textwidth}
        \centering
        \includegraphics[width=\textwidth]{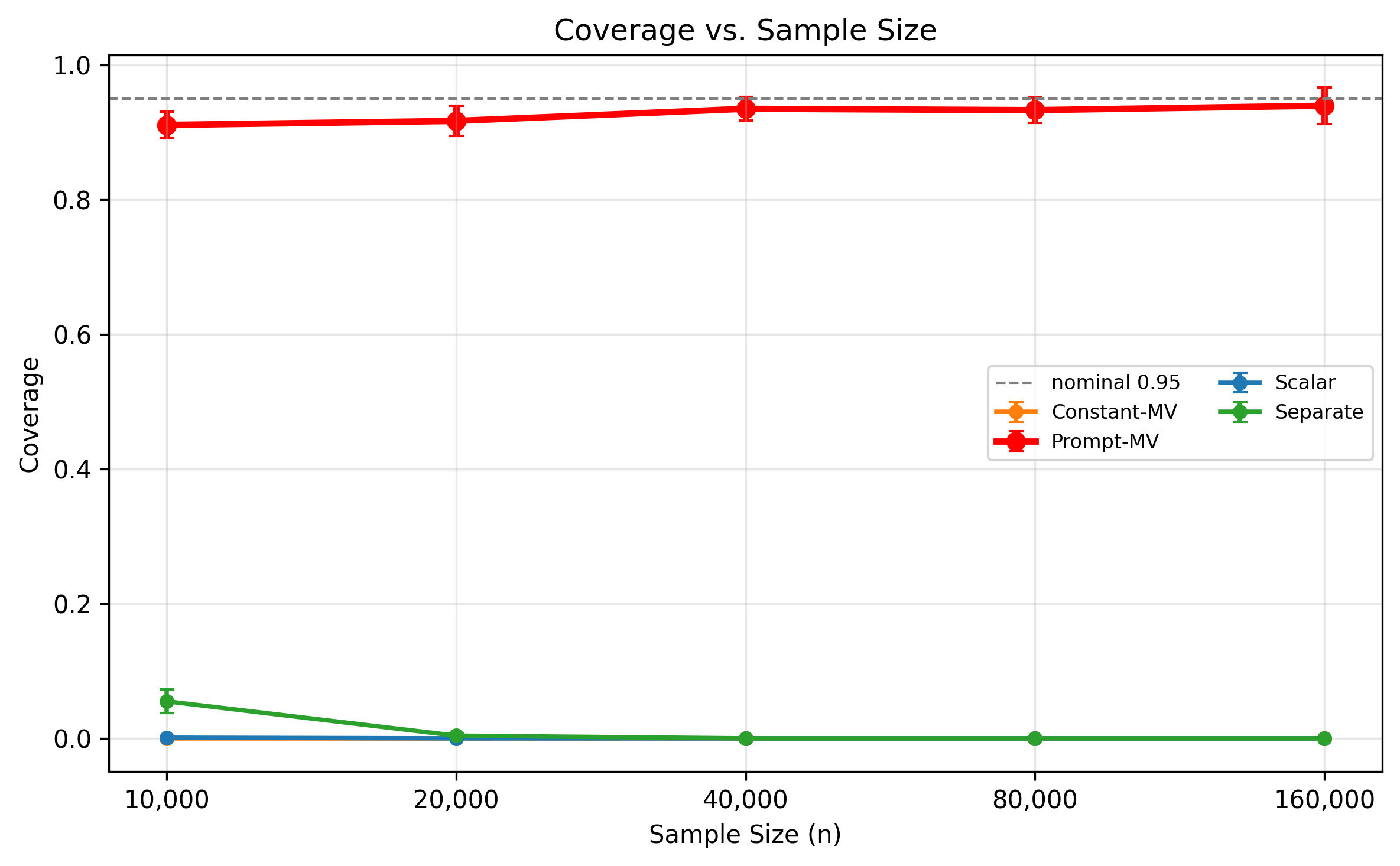}
        \caption{Joint coverage}
        \label{fig:uq-cov}
    \end{subfigure}
    \hfill
    \begin{subfigure}[b]{0.32\textwidth}
        \centering
        \includegraphics[width=\textwidth]{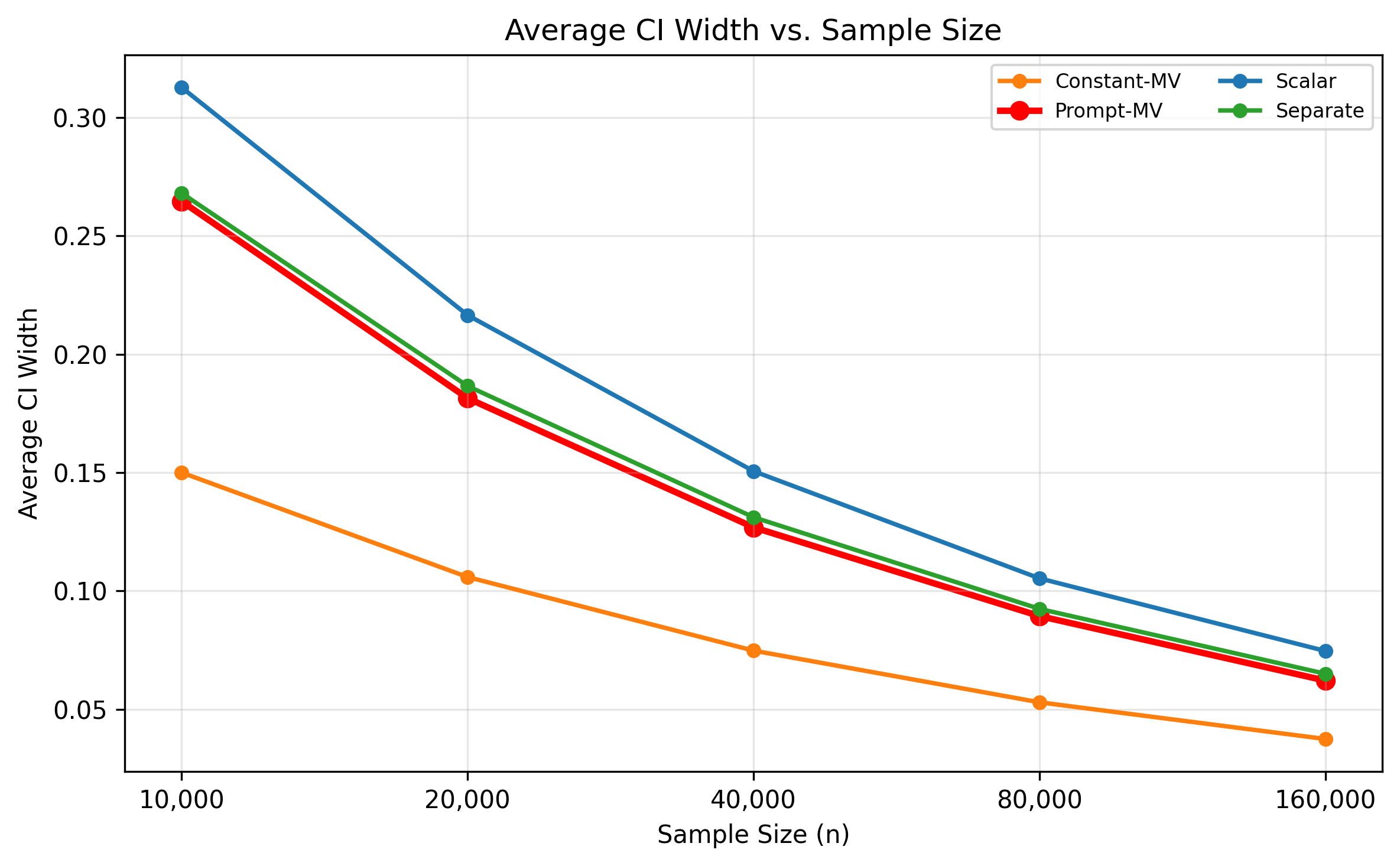}
        \caption{Average CI width}
        \label{fig:uq-width}
    \end{subfigure}
    \hfill
    \begin{subfigure}[b]{0.32\textwidth}
        \centering
        \includegraphics[width=\textwidth]{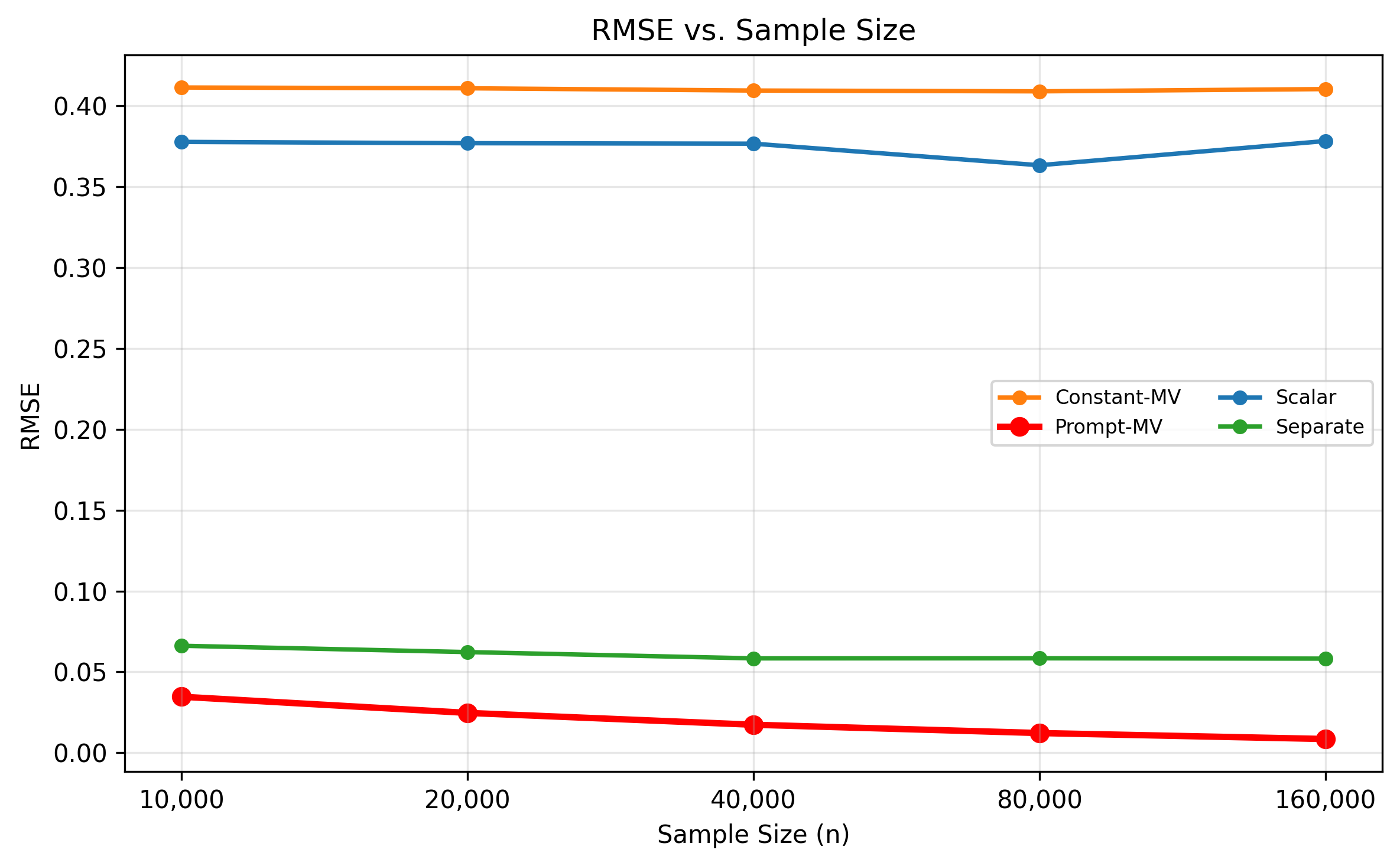}
        \caption{RMSE of $\hat d$}
        \label{fig:uq-rmse}
    \end{subfigure}

    \vspace{0.3em}

    \begin{subfigure}[b]{0.24\textwidth}
        \centering
        \includegraphics[width=\textwidth]{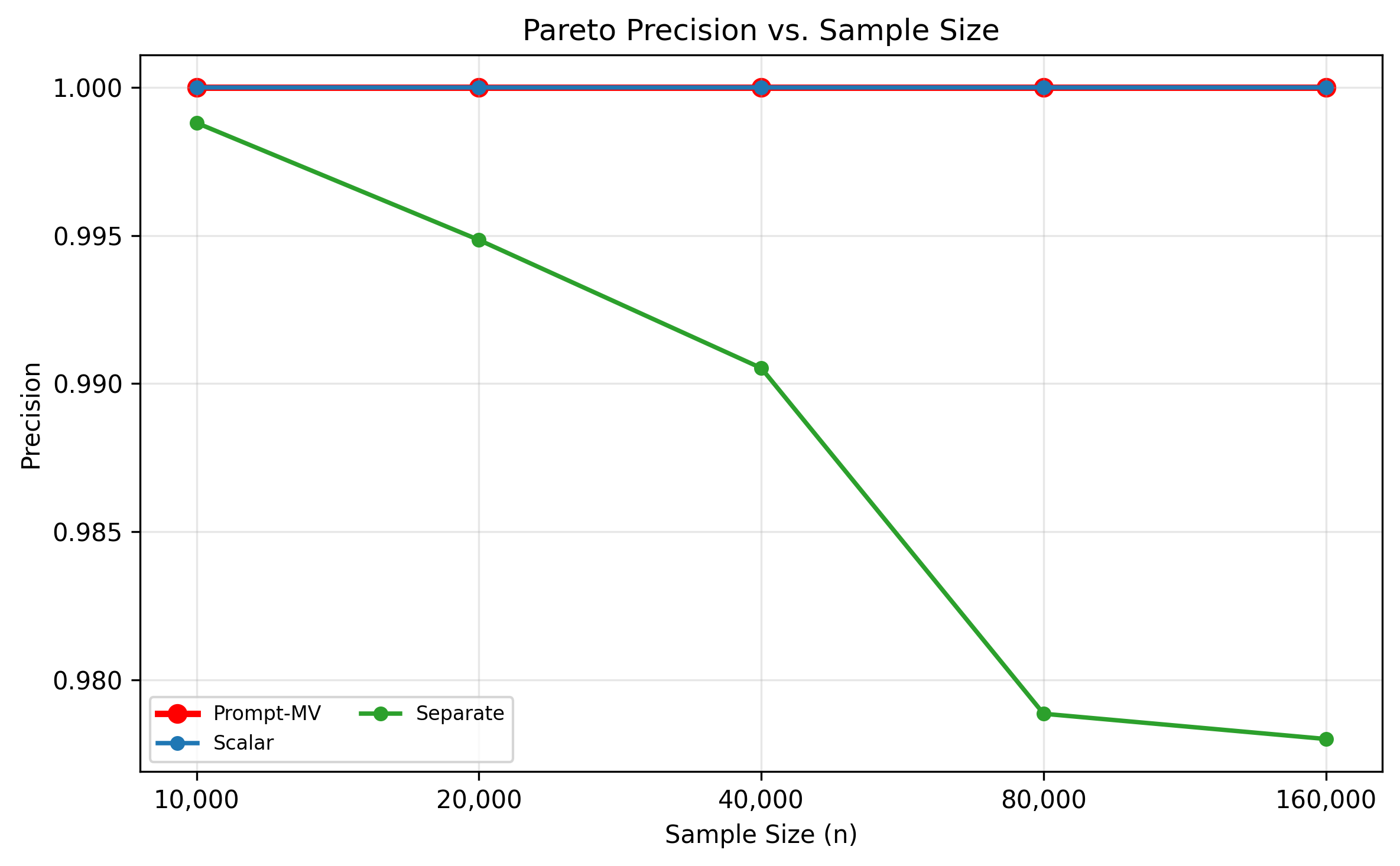}
        \caption{Pareto precision}
        \label{fig:pc-pprec}
    \end{subfigure}
    \hfill
    \begin{subfigure}[b]{0.24\textwidth}
        \centering
        \includegraphics[width=\textwidth]{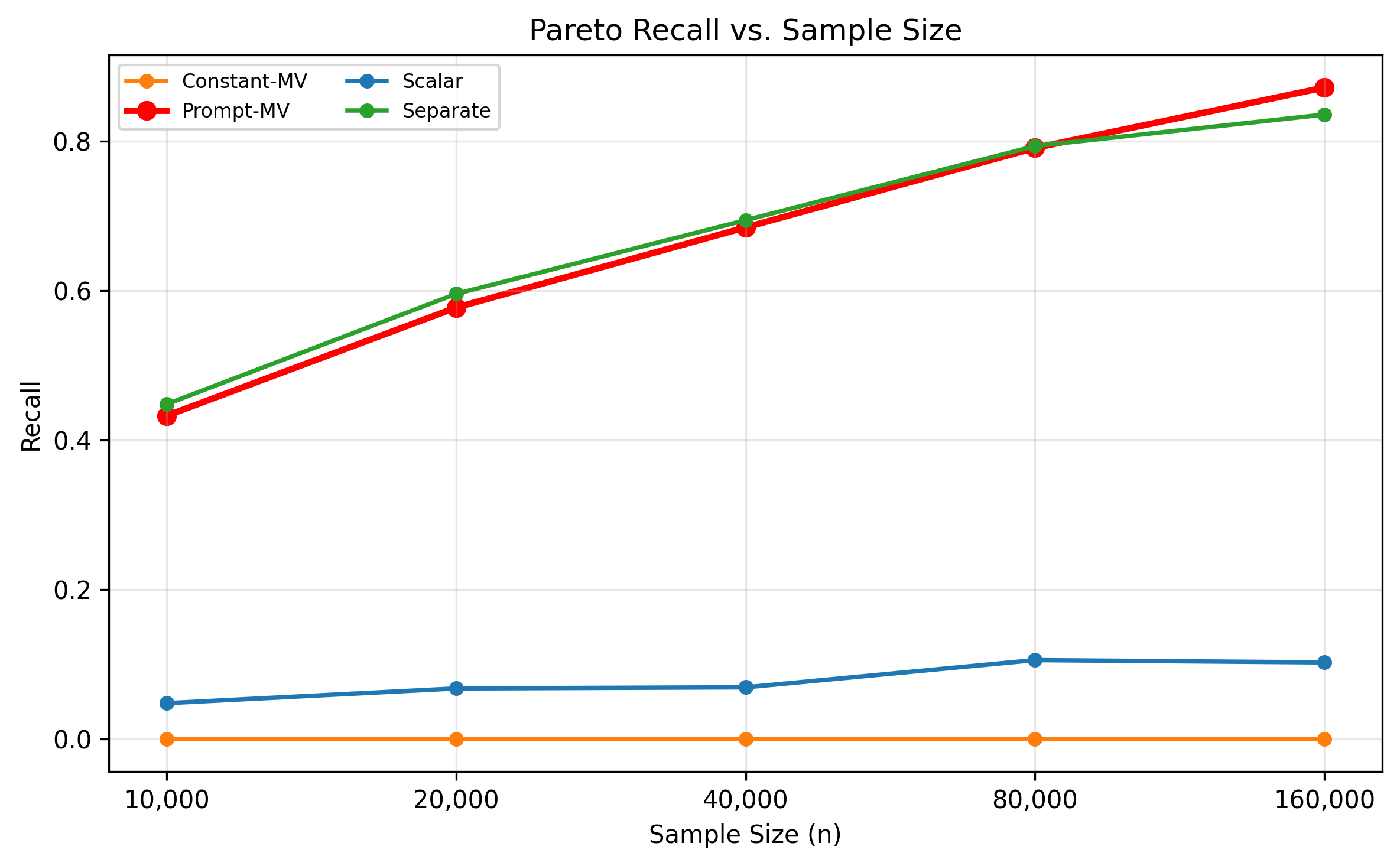}
        \caption{Pareto recall}
        \label{fig:pc-prec}
    \end{subfigure}
    \hfill
    \begin{subfigure}[b]{0.24\textwidth}
        \centering
        \includegraphics[width=\textwidth]{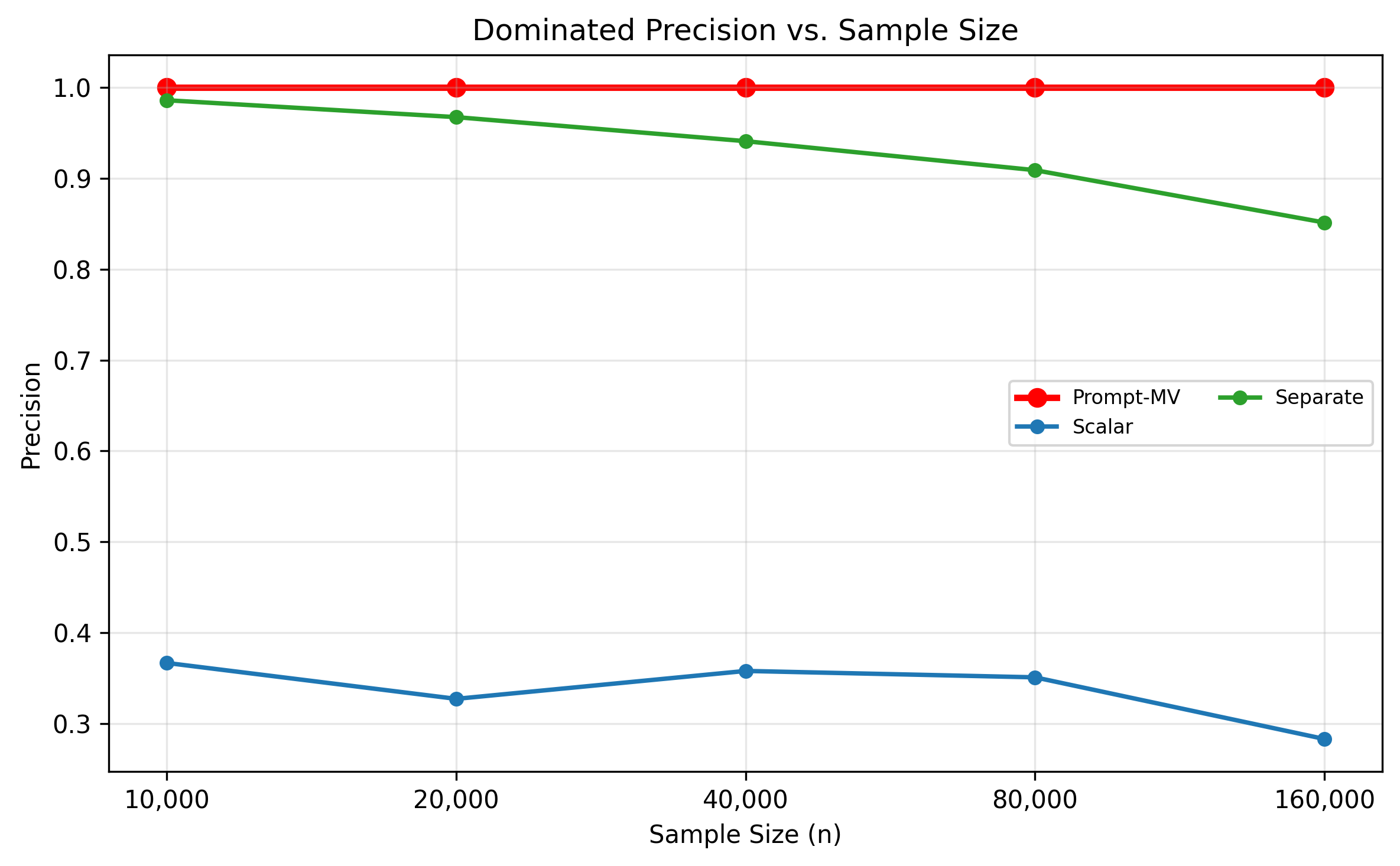}
        \caption{Dominated precision}
        \label{fig:pc-dprec}
    \end{subfigure}
    \hfill
    \begin{subfigure}[b]{0.24\textwidth}
        \centering
        \includegraphics[width=\textwidth]{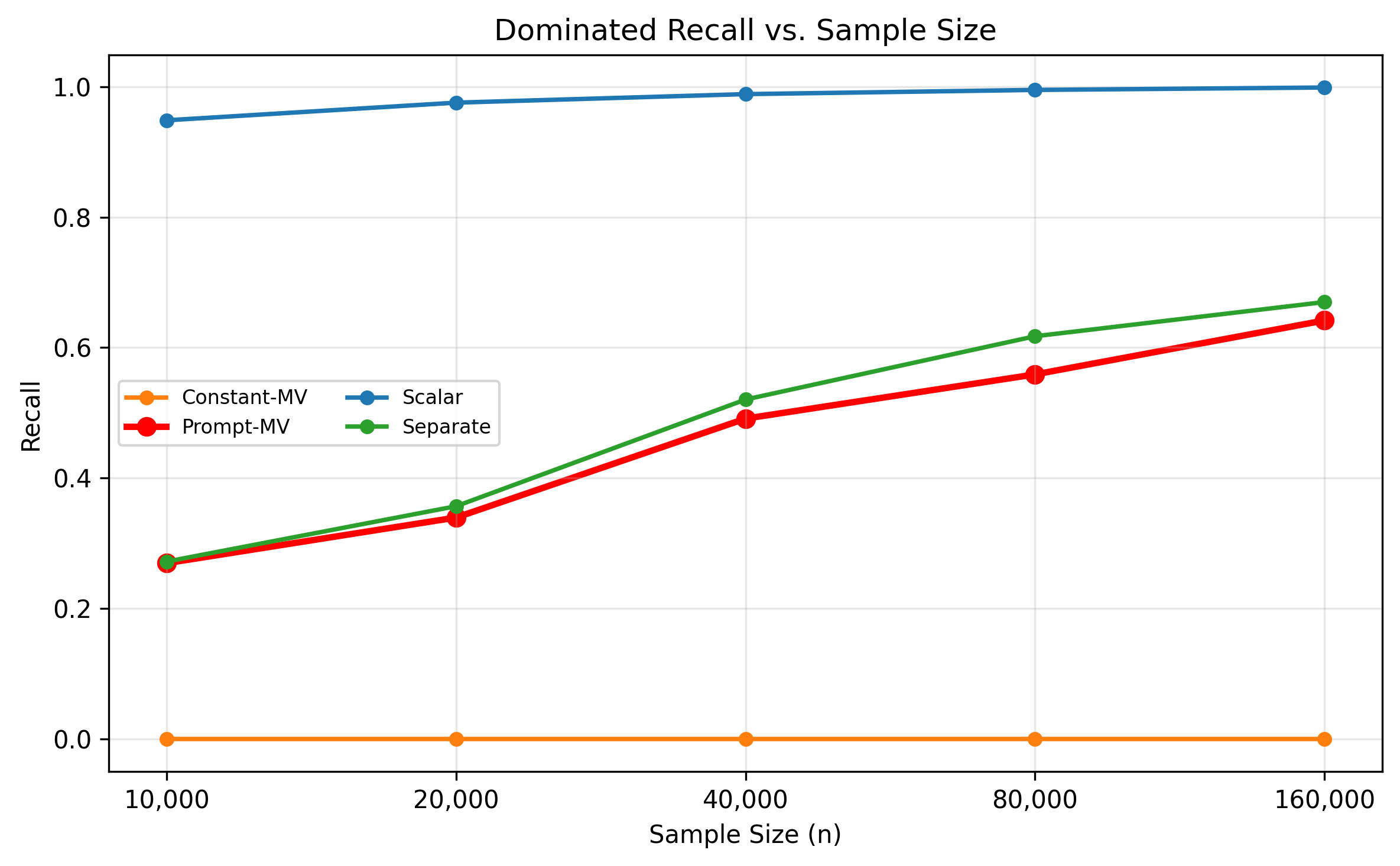}
        \caption{Dominated recall}
        \label{fig:pc-drec}
    \end{subfigure}
    \caption{Inference versus sample size $n$ (log axis). (a)--(c) Simultaneous intervals for score differences: only Prompt-MV combines shrinking intervals with near-nominal joint coverage. (d)--(g) Pareto certification: Prompt-MV keeps precision at $\approx1$ while recall grows; Separate's precision decays; Scalar over-certifies dominance; Constant-MV certifies nothing.}
    \label{fig:uq-n}
\end{figure}

\Cref{fig:uq-n}(a)--(c) shows joint coverage, average interval width and the RMSE of the difference estimator as the sample size grows. Intervals shrink with $n$ for every method. For Prompt-MV, joint coverage rises from $\approx0.91$ to $\approx0.94$, close to the nominal level at the largest sample sizes; the slight undercoverage for small $n$ reflects the delta-method and max-type approximations over $p\binom M2$ simultaneous coordinates, and its RMSE decreases steadily. The baselines show the failure mode of misspecified working models described in Appendix~\ref{app:misspec}: their RMSE does not decrease while their intervals keep shrinking, so their joint coverage is close to zero at every $n$. Constant-MV has the narrowest intervals of all methods and the largest error, so narrow intervals are no virtue when the center is biased.

The consequences for Pareto labels are shown in \cref{fig:uq-n}(d)--(g), which reports precision and recall for the certified non-dominated and certified dominated sets. Prompt-MV certifies with essentially perfect precision for both labels at every $n$, while its recall grows steadily (Pareto recall from $\approx0.43$ to $\approx0.87$), in line with Theorem~\ref{thm:pareto-valid} and Proposition~\ref{prop:cert-consistent}. Separate has similar recall but its precision \emph{decreases} with $n$, slightly for the non-dominated label and more clearly for the dominated label: as its intervals shrink around biased centers, false certifications accumulate. Scalar certifies almost every truly dominated model but with low precision: because its score differences are identical across objectives, a model that is behind on its single score is declared behind on every objective at once. Constant-MV certifies no model at any $n$, so its precision is undefined and not plotted. In this setting, modeling $W$ pays off not only in point prediction but also in quantifying the uncertainty of the differences behind Pareto decisions.

\subsection{Certification under high uncertainty}\label{sec:exp-scen}

Certification leaves many models unresolved when uncertainty is high, for instance when some models are rarely compared or when competitors lie close to the frontier. \Cref{fig:pareto-combos} shows three constructed examples of increasing difficulty, each with five true Pareto points (Appendix~\ref{app:intro-demo}). In the easy first column, certification and point estimation both identify the five Pareto points. In the harder second and third columns, only three and two models are certified non-dominated, and the remaining true Pareto points are returned as unresolved. Certification still supports a decision in these cases. By Theorem~\ref{thm:pareto-valid}, the models that are not certified dominated contain every Pareto model with asymptotic probability at least $1-\alpha$, so a user can discard the certified dominated models and choose among the rest. In both columns about half of the models are discarded in this way, and every true Pareto point stays on the shortlist, which is the natural output when uncertainty is high, or when resources allow several candidates to be kept.

\subsection{Real data: UltraFeedback}\label{sec:exp-real}\label{sec:uf-data}

We finally apply the method to UltraFeedback~\citep{cui2023ultrafeedback}, which contains about $64$k prompts, each answered by four completions sampled from $M=17$ LLMs and rated by GPT-4 from $1$ to $5$ on instruction-following, truthfulness, honesty and helpfulness. We add \emph{conciseness} as a fifth objective, the shorter response in tokens winning, so $p=5$. Each prompt yields up to six model pairs, whose ratings are converted into outcomes $\mathbf y\in\{-1,1\}^5$; pairs with a tie on any objective cannot be encoded and are removed, leaving about $150$k comparisons. Prompts are embedded by a pretrained sentence encoder, reduced to standardized principal components and augmented by an intercept. The prediction experiment uses $32$ components ($d=33$); the full-data analyses (leaderboard, $\hat W$ and certification) use $12$ ($d=13$): fewer ability parameters give tighter intervals, and the held-out performance is essentially unchanged, as reported below. Preprocessing details are in Appendix~\ref{app:uf-details}. The leaderboard, $\hat W$ and the certification are computed from the full data, and only the prediction experiment splits it.
We first look at the leaderboard and the interaction structure\label{sec:uf-lb}. We fit Prompt-MV on the full data by \cref{alg:est} and evaluate it at a single example prompt $\mathbf z_{\rm eval}$, a request for unusual sights on a road trip from San Francisco to Seattle, whose full text is given in \cref{tab:uf-prompts} of Appendix~\ref{app:uf-details}. \Cref{fig:uf-pibar} shows the resulting average-win scores $\hat{\bar\pi}_{A,i}(\mathbf z_{\rm eval})$ for the $17$ models and $5$ objectives, \emph{without} any Pareto certification: it is a pure leaderboard read through $\bar\pi$. For conciseness, a high $\hat{\bar\pi}_{A,5}$ means that model $A$ tends to give the \emph{shorter} answer. On the four GPT-4-rated quality objectives the models line up close to the diagonal in every panel, with gpt-4 and gpt-3.5-turbo at the top right and starchat, alpaca-7b and falcon-40b-instruct at the bottom left; for this prompt the quality objectives are nearly aligned. The conciseness panel is different: alpaca-7b and falcon-40b-instruct give the shortest answers and therefore win on conciseness despite low truthfulness, while the GPT models are in the middle. At this prompt, conciseness is thus the objective that creates a genuine trade-off.

\begin{figure}[htbp]
    \centering
    \begin{subfigure}[b]{0.52\textwidth}
        \centering
        \includegraphics[width=\textwidth]{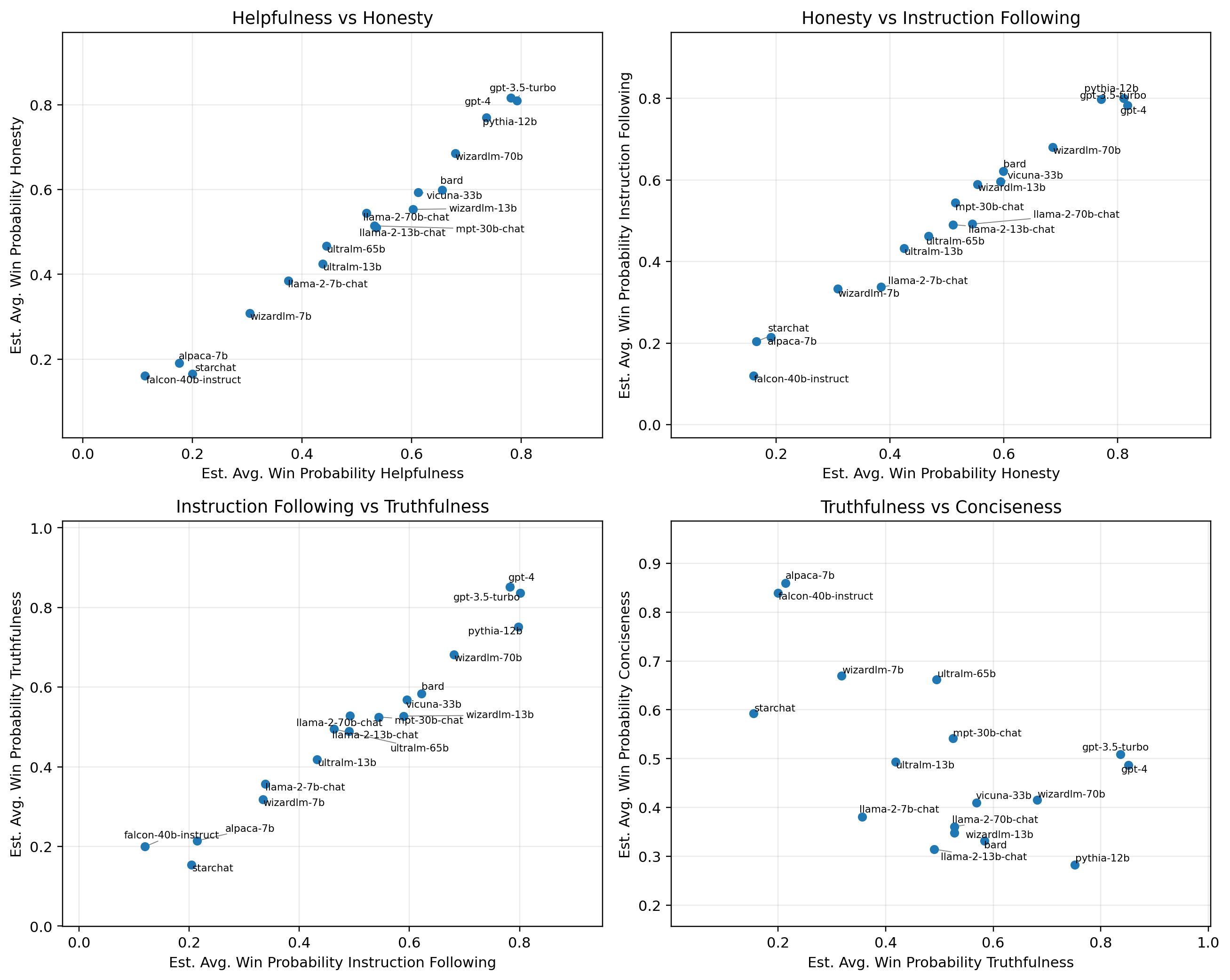}
        \caption{$\hat{\bar\pi}_{A,i}(\mathbf z_{\text{eval}})$ for four pairs of objectives}
        \label{fig:uf-pibar}
    \end{subfigure}
    \hfill
    \begin{subfigure}[b]{0.46\textwidth}
        \centering
        \includegraphics[width=\textwidth]{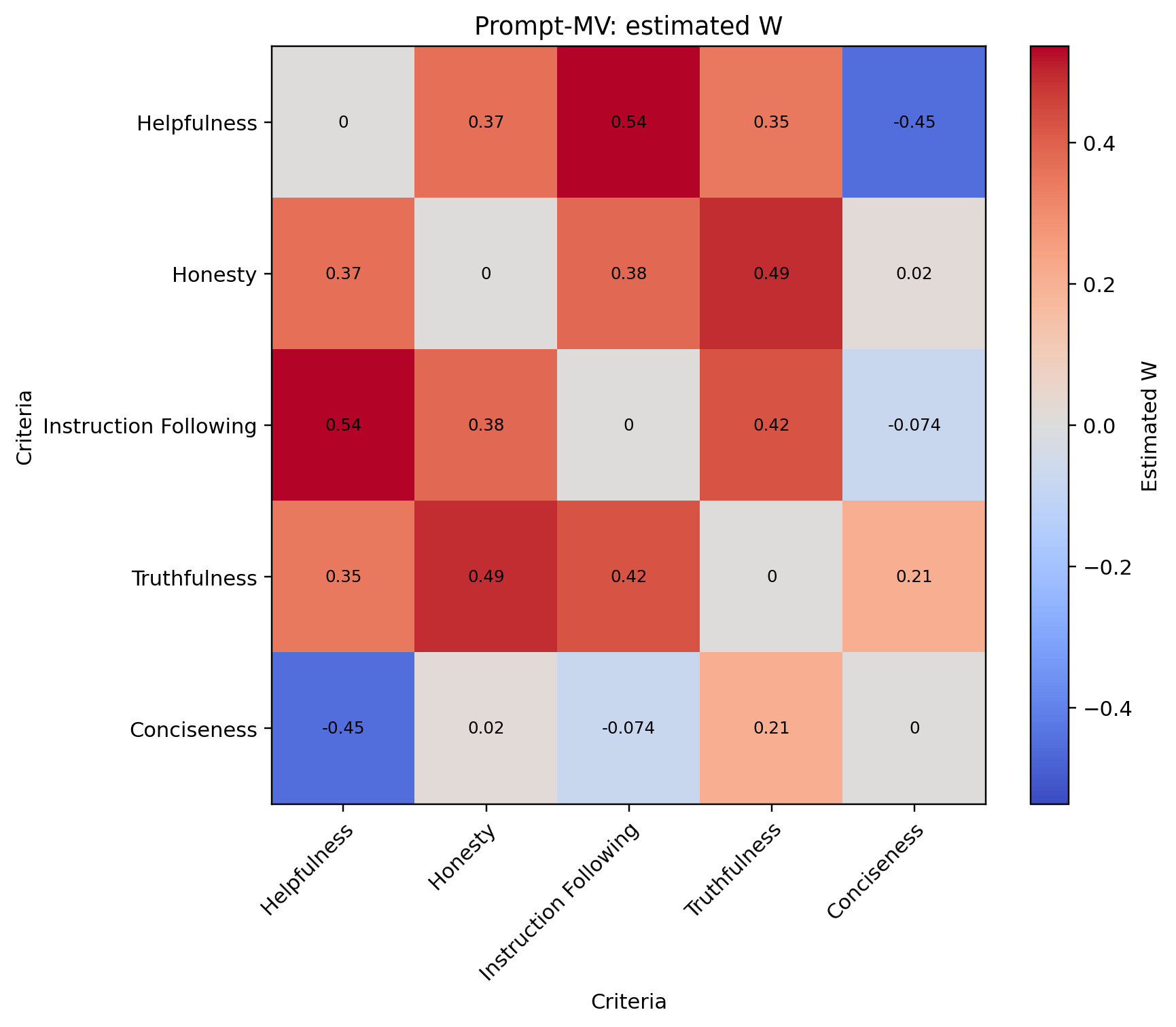}
        \caption{Estimated interaction matrix $\hat W$}
        \label{fig:uf-W}
    \end{subfigure}
    \caption{UltraFeedback: (a) estimated average-win scores of the $17$ models; (b) estimated interaction matrix among the five objectives (conciseness: shorter response wins).}
    \label{fig:uf-lb}
\end{figure}

\begin{figure}[htbp]
    \centering
    \includegraphics[width=1\linewidth]{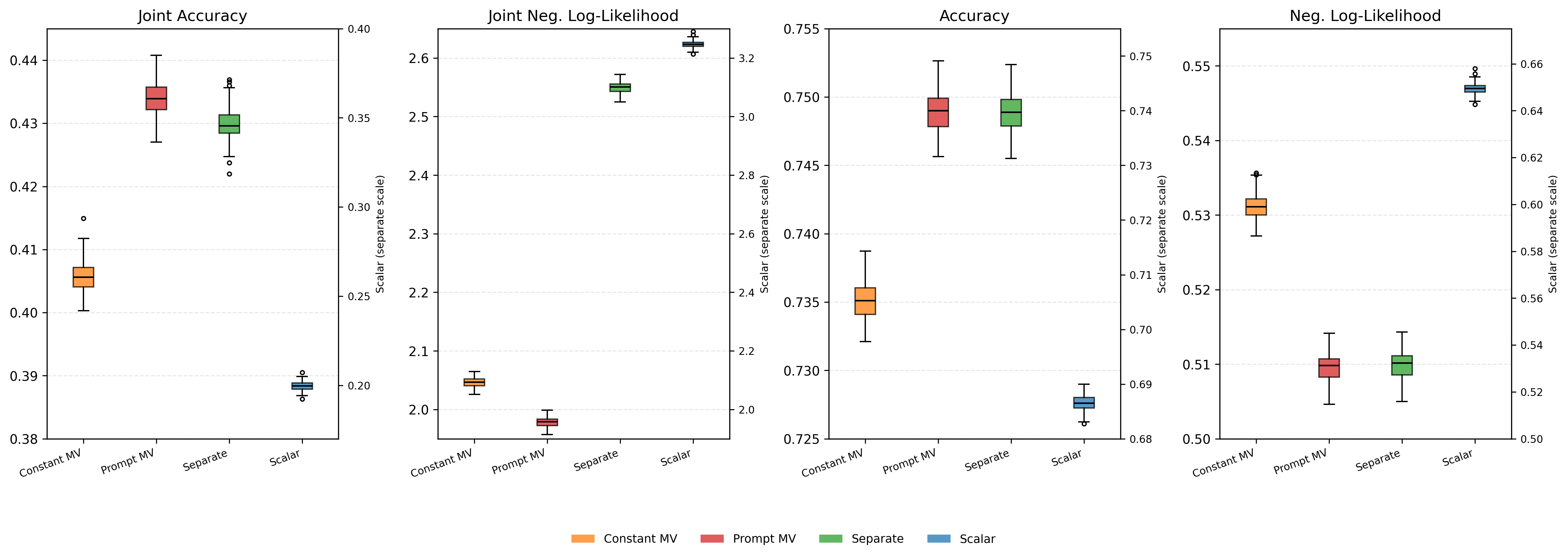}
    \caption{Held-out prediction performance (JointAcc, JointNLL, Acc, NLL) of the four methods over Monte Carlo random splits. Larger is better for the accuracies and smaller for the log-losses. Scalar is plotted on a separate secondary y-axis (right).}
    \label{fig:uf-pred}
\end{figure}

\Cref{fig:uf-W} shows the estimated interaction matrix $\hat W$, whose sign pattern is exactly the structure that Separate and Scalar cannot represent. The four quality objectives are positively coupled with one another, consistent with a common judge-level factor, whereas conciseness is negatively coupled with helpfulness: given the other outcomes, the more helpful answer tends to be the longer one. We next ask whether this structure helps to predict unseen comparisons\label{sec:uf-pred}. With no true probabilities available, the methods are compared against the observed labels of held-out comparisons through the joint accuracy (JointAcc), which counts a comparison as correct only if all $p$ objectives are predicted correctly, the joint log-loss (JointNLL), the negative log-probability that a method assigns to the observed outcome vector, the objective-wise accuracy (Acc), and the objective-wise binary log-loss (NLL). JointNLL also scores how the objectives are won together, whereas the other three use only objective-wise predictions (definitions in Appendix~\ref{app:uf-details}). The data are split $R$ times into training and test parts at the prompt level, stratified so that every model is estimable and evaluated, and \cref{fig:uf-pred} shows the distribution of each metric over the splits, with Scalar on a secondary axis because it is markedly worse.

On JointAcc, Prompt-MV is slightly ahead of Separate ($\approx0.434$ against $\approx0.430$). On the joint log-loss, Prompt-MV is best ($\approx1.98$), Constant-MV second ($\approx2.05$), and Separate, whose product law ignores the dependence among objectives, much worse ($\approx2.55$), ahead only of Scalar. The objective-wise criteria order the methods differently: Prompt-MV and Separate are essentially tied (Acc $\approx0.749$ and NLL $\approx0.510$ for both), both improve on Constant-MV (Acc $\approx0.735$, NLL $\approx0.531$), and Scalar is far behind. The interaction matrix is thus what gets the joint predictive distribution right, whereas prompt dependence drives the objective-wise accuracy. This is consistent with the simulations, in which the gap between Separate and Prompt-MV was largest on the joint criterion, and collapsing the objectives is the most harmful simplification on all four criteria.

The certification below uses the smaller representation with $d=13$. On the same splits, reducing $d$ from $33$ to $13$ changes the held-out metrics of Prompt-MV only marginally: JointAcc from $0.4339$ to $0.4335$, JointNLL from $1.978$ to $1.977$, Acc from $0.7490$ to $0.7485$, and NLL from $0.5095$ to $0.5100$. The narrower intervals are obtained at almost no cost in predictive performance.

\begin{figure}[htbp]
    \centering
    \includegraphics[width=1\linewidth]{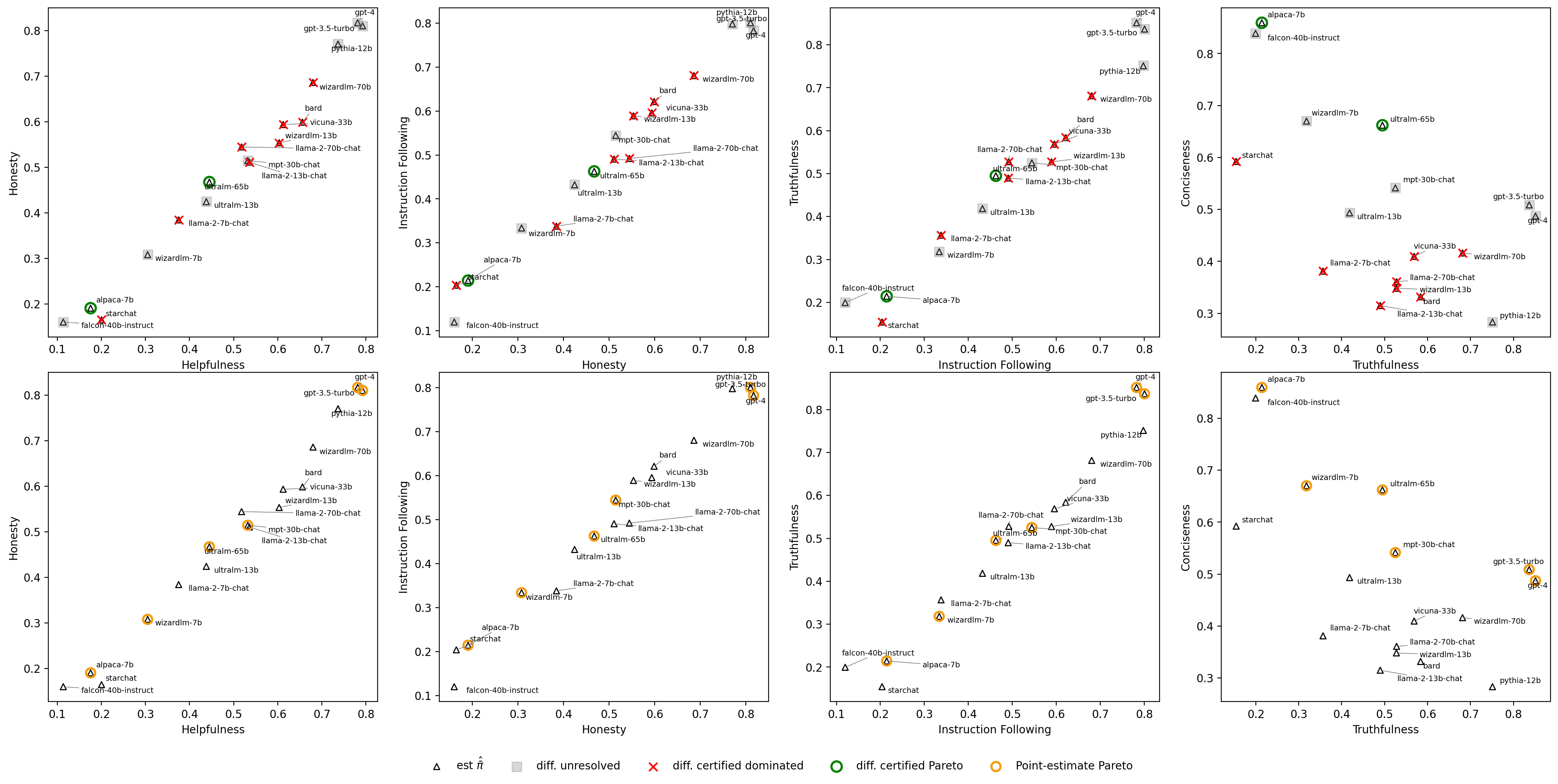}
    \caption{Pareto labels for the example UltraFeedback prompt $\mathbf z_{\rm eval}$ (\cref{tab:uf-prompts}). Columns: helpfulness/honesty, honesty/instruction following, instruction following/truthfulness, truthfulness/conciseness (conciseness: the shorter response wins). Top row: score-difference certification (green: certified non-dominated; red: certified dominated; grey: unresolved); bottom row: point-estimate frontier (orange). Pareto membership is computed in all five objectives.}
    \label{fig:uf-pareto}
\end{figure}

Finally we certify the Pareto frontier at the same prompt $\mathbf z_{\rm eval}$\label{sec:uf-cert}. On real data there is no ground truth for $\bar\pi^\star$, so precision and recall cannot be computed; instead we report which models receive which label (\cref{fig:uf-pareto}). The model is fitted on the full data. Because comparisons that share a prompt are dependent, the covariance of $\hat{\tilde\psi}$ is estimated by a prompt-level (cluster) bootstrap, which resamples prompts with replacement and keeps all comparisons of each sampled prompt, with $B_{\rm boot}=200$ resamples (Appendix~\ref{app:misspec}). We then compute the certified non-dominated / dominated / unresolved labels at level $\alpha=0.05$ by \cref{alg:cert}, together with the point-estimate frontier. In \cref{fig:uf-pareto}, columns show four pairs of objectives, the top row the certified labels and the bottom row the point-estimate frontier. Pareto membership is computed in all five objectives, so certified non-dominated models need not lie in the upper right of a two-dimensional panel: a model that looks dominated on the two objectives displayed can lead on one that is not shown. At this prompt, the certified non-dominated models (green) are those that lead on at least one objective against every competitor with statistical confidence, notably a model that gives the shortest answers and therefore leads on conciseness; most mid-ranked models are certified dominated (red crosses); the remaining models, typically close competitors, stay unresolved. The point-estimate frontier in the bottom row is considerably larger, because it settles every close comparison without regard to uncertainty. Because neither the fit nor the bootstrap covariance depends on the evaluation prompt, the same analysis can be repeated at any other prompt at little extra cost. Appendix~\ref{app:uf-details} reports it for four further prompts, a language task, a question on history and culture, a general-knowledge question and a logical-reasoning task (\cref{tab:uf-prompts}; \cref{fig:uf-pareto-lang,fig:uf-pareto-hist,fig:uf-pareto-know,fig:uf-pareto-logic}), at which the estimated scores and labels differ from those at $\mathbf z_{\rm eval}$.

{
\baselineskip=17pt
\bibliographystyle{plainnat}
\bibliography{refs}

@article{bradley1952rank,
  title={Rank Analysis of Incomplete Block Designs: I. The Method of Paired Comparisons},
  author={Bradley, Ralph Allan and Terry, Milton E.},
  journal={Biometrika},
  volume={39},
  number={3/4},
  pages={324--345},
  year={1952}
}

@book{luce1959individual,
  title={Individual Choice Behavior: A Theoretical Analysis},
  author={Luce, R. Duncan},
  year={1959},
  publisher={Wiley}
}

@article{liang2023helm,
  title={Holistic Evaluation of Language Models},
  author={Liang, Percy and Bommasani, Rishi and Lee, Tony and Tsipras, Dimitris and Soylu, Dilara and Yasunaga, Michihiro and Zhang, Yian and Narayanan, Deepak and Wu, Yuhuai and Kumar, Ananya and others},
  journal={Transactions on Machine Learning Research},
  year={2023}
}

@article{ye2024flask,
  title={{FLASK}: Fine-Grained Language Model Evaluation Based on Alignment Skill Sets},
  author={Ye, Seonghyeon and Kim, Doyoung and Kim, Sungdong and Hwang, Hyeonbin and Kim, Seungone and Jo, Yongrae and Thorne, James and Kim, Juho and Seo, Minjoon},
  journal={International Conference on Learning Representations},
  year={2024}
}

@article{zheng2023judging,
  title={Judging {LLM}-as-a-Judge with {MT-Bench} and Chatbot Arena},
  author={Zheng, Lianmin and Chiang, Wei-Lin and Sheng, Ying and Zhuang, Siyuan and Wu, Zhanghao and Zhuang, Yonghao and Lin, Zi and Li, Zhuohan and Li, Dacheng and Xing, Eric P. and Zhang, Hao and Gonzalez, Joseph E. and Stoica, Ion},
  journal={Advances in Neural Information Processing Systems},
  year={2023}
}

@article{chiang2024chatbotarena,
  title={Chatbot Arena: An Open Platform for Evaluating {LLMs} by Human Preference},
  author={Chiang, Wei-Lin and Zheng, Lianmin and Sheng, Ying and Angelopoulos, Anastasios N. and Li, Tianle and Li, Dacheng and Zhang, Hao and Zhu, Banghua and Jordan, Michael I. and Gonzalez, Joseph E. and Stoica, Ion},
  journal={arXiv preprint arXiv:2403.04132},
  year={2024}
}

@inproceedings{lambert2024rewardbench,
  title={{RewardBench}: Evaluating Reward Models for Language Modeling},
  author={Lambert, Nathan and Pyatkin, Valentina and Morrison, Jacob and Miranda, LJ and Lin, Bill Yuchen and Chandu, Khyathi and Dziri, Nouha and Kumar, Sachin and Zick, Tom and Choi, Yejin and Smith, Noah A. and Hajishirzi, Hannaneh},
  booktitle={Findings of the Association for Computational Linguistics: NAACL 2025},
  pages={1755--1797},
  year={2025},
  publisher={Association for Computational Linguistics}
}

@article{frick2025prompt,
  title={Prompt-to-Leaderboard},
  author={Frick, Evan and Chen, Connor and Tennyson, Joseph and Li, Tianle and Chiang, Wei-Lin and Angelopoulos, Anastasios N. and Stoica, Ion},
  journal={arXiv preprint arXiv:2502.14855},
  year={2025}
}

@article{li2026lowrankrank,
  title={Low Rank for Rank: Uncertainty-Aware Task-Specific {LLM} Ranking under Sparse Pairwise Comparisons},
  author={Li, Jiachun and Simchi-Levi, David and Sun, Will Wei},
  journal={arXiv:2605.29395},
  year={2026}
}

@inproceedings{cui2023ultrafeedback,
  title={{UltraFeedback}: Boosting Language Models with Scaled {AI} Feedback},
  author={Cui, Ganqu and Yuan, Lifan and Ding, Ning and Yao, Guanming
          and He, Bingxiang and Zhu, Wei and Ni, Yuan and Xie, Guotong
          and Xie, Ruobing and Lin, Yankai and Liu, Zhiyuan and Sun, Maosong},
  booktitle={Proceedings of the 41st International Conference on Machine Learning},
  series={Proceedings of Machine Learning Research},
  volume={235},
  pages={9722--9744},
  year={2024},
  publisher={PMLR}
}

@article{avelarmenendez2026prompt,
  title={Prompt-Dependent Ranking of Large Language Models with Uncertainty Quantification},
  author={Avelar Menendez, Angel Rodrigo and Liu, Yufeng and Dai, Xiaowu},
  journal={arXiv:2603.03336}, year={2026}}

@book{vandervaart1998,
  title={Asymptotic Statistics},
  author={van der Vaart, A. W.},
  publisher={Cambridge University Press},
  address={Cambridge},
  year={1998},
  series={Cambridge Series in Statistical and Probabilistic Mathematics},
  volume={3}
}

@inproceedings{xiao2024cpack,
  title={C-Pack: Packed Resources For General Chinese Embeddings},
  author={Xiao, Shitao and Liu, Zheng and Zhang, Peitian and Muennighoff, Niklas and Lian, Defu and Nie, Jian-Yun},
  booktitle={Proceedings of the 47th International ACM SIGIR Conference on Research and Development in Information Retrieval},
  pages={641--649},
  year={2024}
}

@inproceedings{reimers2019sentence,
  title={Sentence-{BERT}: Sentence Embeddings using {S}iamese {BERT}-Networks},
  author={Reimers, Nils and Gurevych, Iryna},
  booktitle={Proceedings of EMNLP-IJCNLP},
  pages={3982--3992},
  year={2019}
}

@article{dittrich2006modelling,
title = {Modelling dependency in multivariate paired comparisons: A log-linear approach},
journal = {Mathematical Social Sciences},
volume = {52},
number = {2},
pages = {197-209},
year = {2006},
issn = {0165-4896},
author = {Regina Dittrich and Brian Francis and Reinhold Hatzinger and Walter Katzenbeisser},
}

@book{mammen1992bootstrap,
  author={Mammen, Enno},
  title={When Does Bootstrap Work? Asymptotic Results and Simulations},
  series={Lecture Notes in Statistics}, volume={77},
  publisher={Springer}, address={New York}, year={1992}}

@article{shao1990bootstrap,
  author={Shao, Jun},
  title={Bootstrap estimation of the asymptotic variances of statistical functionals},
  journal={Annals of the Institute of Statistical Mathematics},
  volume={42}, number={4}, pages={737--752}, year={1990}}

@article{shao1992truncation,
  author={Shao, Jun},
  title={Bootstrap variance estimators with truncation},
  journal={Statistics \& Probability Letters},
  volume={15}, number={2}, pages={95--101}, year={1992}}

@book{shaotu1995jackknife,
  author={Shao, Jun and Tu, Dongsheng},
  title={The Jackknife and Bootstrap},
  publisher={Springer}, address={New York}, year={1995}}

@article{chen2026ordinal,
  author = {Chen, Yujie and Chakraborty, Antik and Bhadra, Anindya},
  title = {Covariate-dependent Joint Modeling of Multivariate Ordinal Preferences and Its Connections with Comparison Models},
  journal = {arXiv preprint arXiv:2610.09070},
  year = {2026}
}

@article{fienberg1976log,
  author = {Fienberg, Stephen E. and Larntz, Kinley},
  title = {Log Linear Representation for Paired and Multiple Comparisons Models},
  journal = {Biometrika},
  volume = {63},
  number = {2},
  pages = {245--254},
  year = {1976},
  doi = {10.1093/biomet/63.2.245}
}

@article{gao2023uncertainty,
  author = {Gao, Chao and Shen, Yandi and Zhang, Anderson Y.},
  title = {Uncertainty Quantification in the {Bradley--Terry--Luce} Model},
  journal = {Information and Inference: A Journal of the IMA},
  volume = {12},
  number = {2},
  pages = {1073--1140},
  year = {2023}
}

@article{fan2024covariates,
  author = {Fan, Jianqing and Hou, Jikai and Yu, Mengxin},
  title = {Uncertainty Quantification of {MLE} for Entity Ranking with Covariates},
  journal = {Journal of Machine Learning Research},
  volume = {25},
  number = {358},
  pages = {1--83},
  year = {2024}
}

@article{mogstad2024inference,
  author = {Mogstad, Magne and Romano, Joseph P. and Shaikh, Azeem M. and Wilhelm, Daniel},
  title = {Inference for Ranks with Applications to Mobility across Neighbourhoods and Academic Achievement across Countries},
  journal = {The Review of Economic Studies},
  volume = {91},
  number = {1},
  pages = {476--518},
  year = {2024},
  doi = {10.1093/restud/rdad006}
}

@article{wang2025diagram,
  author = {Wang, Zebin and Han, Yi and Fang, Ethan X. and Wang, Lan and Lu, Junwei},
  title = {Confidence Diagram of Nonparametric Ranking for Uncertainty Assessment in Large Language Models Evaluation},
  journal = {arXiv preprint arXiv:2412.05506v2},
  year = {2025}
}

@article{he2026bayesian,
  author = {He, Muting and Liu, Pangpang and Sun, Will Wei},
  title = {Bayesian Active Ranking from Pairwise Comparisons: A Unified Framework for {LLM} Leaderboards},
  journal = {arXiv preprint arXiv:2612.36136},
  year = {2026}
}

@inproceedings{frauen2026nonparametric,
  author = {Frauen, Dennis and Deviyani, Athiya and van der Schaar, Mihaela and Feuerriegel, Stefan},
  title = {Nonparametric {LLM} Evaluation from Preference Data},
  booktitle = {Proceedings of the 43rd International Conference on Machine Learning},
  volume = {306},
  pages = {31575--31617},
  year = {2026}
}

@inproceedings{zuluaga2013active,
  author = {Zuluaga, Marcela and Sergent, Guillaume and Krause, Andreas and P{\"u}schel, Markus},
  title = {Active Learning for Multi-Objective Optimization},
  booktitle = {Proceedings of the 30th International Conference on Machine Learning},
  volume = {28},
  pages = {462--470},
  year = {2013}
}

@inproceedings{auer2016pareto,
  author = {Auer, Peter and Chiang, Chao-Kai and Ortner, Ronald and Drugan, Madalina},
  title = {Pareto Front Identification from Stochastic Bandit Feedback},
  booktitle = {Proceedings of the 19th International Conference on Artificial Intelligence and Statistics},
  volume = {51},
  pages = {939--947},
  year = {2016}
}

@article{andradottir2021pareto,
  author = {Andrad{\'o}ttir, Sigr{\'u}n and Lee, Judy S.},
  title = {Pareto Set Estimation with Guaranteed Probability of Correct Selection},
  journal = {European Journal of Operational Research},
  volume = {292},
  number = {1},
  pages = {286--298},
  year = {2021}}

@article{zhao2026screening,
  author = {Zhao, Jinbo and Eckman, David J.},
  title = {One-Shot Screening of Simulated Systems for Acceptability},
  journal = {arXiv preprint arXiv:2609.04400},
  year = {2026}
}

@inproceedings{laufer2023pareto,
  author = {Laufer-Goldshtein, Bracha and Fisch, Adam and Barzilay, Regina and Jaakkola, Tommi},
  title = {Efficiently Controlling Multiple Risks with {Pareto} Testing},
  booktitle = {International Conference on Learning Representations},
  year = {2023}
}

@article{shan2026beyond,
  author = {Shan, Liang Twist and Ai, Jiahao and Ren, Zhimei},
  title = {Beyond Scalar Leaderboards: Adaptive Sampling for {Pareto} Frontier Identification in Multi-Objective {LLM} Arenas},
  journal = {arXiv:2610.27447},
  year = {2026}
}
}

\newpage
\appendix

\begin{center}    
{\Large\bf Supplementary Material}
\end{center}
\bigskip

This supplementary material provides the technical proofs, additional
theoretical results, and experimental details for the main paper.
Appendices A.1--A.8 establish the structural properties of the
multivariate Bradley--Terry model, including identifiability,
ranking reversals, and the sensitivity of win probabilities to
cross-objective interactions. Appendices A.9--A.11 establish
asymptotic normality and consistency of the truncated bootstrap
covariance estimator, with extensions to model misspecification
and clustered comparisons. Appendices A.12--A.15 establish
simultaneous coverage, the validity and consistency of Pareto
certification, and confidence sets for objective-specific rankings.
Appendix B provides implementation details, evaluation metrics,
simulation protocols, and additional empirical results on
UltraFeedback.

\section{Technical Proofs}\label{app:proofs}
Throughout, $\mathcal Y=\{-1,1\}^p$ is finite; $T(\mathbf y)=(y_1,\dots,y_p,(y_jy_l)_{j<l})^\top$.

\paragraph{Fact 0 (exponential family).} The $1+p+\binom p2$ functions $1,y_i,y_jy_l$ are Walsh characters, hence linearly independent on $\mathcal Y$. So the representation is minimal and $\mathcal J(\eta)=\mathrm{Cov}_\eta(T)\succ0$ for every $\eta$. Differentiating $\ln Z$ gives $\nabla_\eta\ln Z=\mu(\eta)$, $\nabla^2_\eta\ln Z=\mathcal J(\eta)$, and $\nabla_\eta \mu_i=\mathcal J(\eta)\mathbf e_i$ since $\mu_i=\mathbf e_i^\top\mu$. Because $\|T\|_\infty\le1$, every cumulant of $T$ of order $k\ge2$ is bounded by a constant $c_k$ depending only on $k$ and $p$, uniformly in $\eta$.

\subsection{Proof of Lemma~\ref{lem:symmetry}}
$\theta_i(B,A\mid\mathbf z)=-\theta_i(A,B\mid\mathbf z)$ and $(-y_i)(-y_j)=y_iy_j$, so the exponent at $(B,A,-\mathbf y)$ equals the exponent at $(A,B,\mathbf y)$. The map $\mathbf y'\mapsto-\mathbf y'$ is a bijection of $\mathcal Y$, so $Z(B,A,\mathbf z)=Z(A,B,\mathbf z)$ and $P(-\mathbf y\mid B,A,\mathbf z)=P(\mathbf y\mid A,B,\mathbf z)$. Then $\pi_{BA,i}=P(Y_i=1\mid B,A)=P(Y_i=-1\mid A,B)=1-\pi_{AB,i}$. For $A=B$, $\theta=0$ and the law is symmetric under $\mathbf y\mapsto-\mathbf y$, so $\pi_{AA,i}=\tfrac12$.

\subsection{Proof of Lemma~\ref{lem:independent}}
If $W=0$, $P(\mathbf y)=Z^{-1}\prod_i e^{\theta_iy_i}$ and $Z=\prod_i(e^{\theta_i}+e^{-\theta_i})$, so the coordinates are independent with $P(Y_i=1)=e^{\theta_i}/(e^{\theta_i}+e^{-\theta_i})=\sigma(2\theta_i)=\sigma(r_{A,i}-r_{B,i})$. For $p=1$ there is no interaction term and the model is BT with logit $r_A-r_B$.

\subsection{Proof of Proposition~\ref{prop:order}}\label{app:order}
(a) Drop $i$ and $\mathbf z$. By Lemma~\ref{lem:independent}, $\pi_{AB}=\sigma(r_A-r_B)$. If $r_A>r_{A'}$, then
\[
(M-1)(\bar\pi_A-\bar\pi_{A'})=\sum_{B\notin\{A,A'\}}\{\sigma(r_A-r_B)-\sigma(r_{A'}-r_B)\}+\{\sigma(r_A-r_{A'})-\sigma(r_{A'}-r_A)\}>0,
\]
because $\sigma$ is strictly increasing and $\sigma(x)>\tfrac12>\sigma(-x)$ for $x>0$. The same computation gives $\bar\pi_A=\bar\pi_{A'}$ when $r_A=r_{A'}$ and $\bar\pi_A<\bar\pi_{A'}$ when $r_A<r_{A'}$, which proves the equivalence.

(b) With $\theta=(\tfrac12,-2)$ and $w_{12}=1.5$, the unnormalized weights of $(y_1,y_2)=(+,+),(+,-),(-,+),(-,-)$ are $e^{0},e^{1},e^{-4},e^{3}$, so $P(Y_1=1)=(1+e)/(1+e+e^{-4}+e^{3})\approx0.156$. With $M=2$, $\bar\pi_{A,1}=\pi_{AB,1}\approx0.156$ and $\bar\pi_{B,1}=1-\pi_{AB,1}\approx0.844$ by Lemma~\ref{lem:symmetry}, while $r_{A,1}-r_{B,1}=1>0$. Any $\mathbf z$ and $\bm\beta$ with $(\bm\beta_A-\bm\beta_B)^\top\mathbf z=(1,-4)^\top$ realize this.

\subsection{Proof of Proposition~\ref{prop:ident}}
Suppose $\tilde\psi,\tilde\psi'\in\Gs$ give the same law for a.e.\ $(A,B,\mathbf z)$. By minimality (Fact 0), $\eta_{AB}(\mathbf z;\tilde\psi)=\eta_{AB}(\mathbf z;\tilde\psi')$, i.e.\ $w=w'$ and $(\bm\beta_{A,i}-\bm\beta_{B,i}-\bm\beta'_{A,i}+\bm\beta'_{B,i})^\top\mathbf z=0$ a.s.\ on each edge $\{A,B\}\in\mathcal E$. Positive definiteness of $\E[\mathbf z\mathbf z^\top\mid\{A,B\}]$ (Assumption~\ref{ass:design}(iii)) forces $\bm\beta_{A,i}-\bm\beta'_{A,i}=\bm\beta_{B,i}-\bm\beta'_{B,i}$ on every edge; by connectivity, $\bm\beta_{\cdot,i}-\bm\beta'_{\cdot,i}$ is constant over models, and the zero-sum gauge makes this constant $\mathbf 0$.

For the information: $\|D_{AB,\mathbf z}\|\le c(1+\|\mathbf z\|)$ and $\mathcal J$ is bounded, so $\E\|D^\top\mathcal JD\|<\infty$ by Assumption~\ref{ass:design}(ii) and $\bar{\mathcal I}$ exists. For $0\neq v\in\Gs$, $v^\top\bar{\mathcal I}v=\E[(Dv)^\top\mathcal J(\eta^\star)(Dv)]$, and $\mathcal J\succ0$, so $v^\top\bar{\mathcal I}v=0$ would require $D_{AB,\mathbf z}v=0$ a.s. The $w$-rows of $Dv$ equal $v_w$, so $v_w=0$; the remaining rows are $\tfrac12(v_{A,i}-v_{B,i})^\top\mathbf z$, and the argument of the previous paragraph gives $v_{\tilde\beta}=0$. Hence $\bar{\mathcal I}$ is positive definite on $\Gs$ and $\Pg\bar{\mathcal I}\Pg$ has rank $q_{\Gs}$.

\subsection{Proof of Proposition~\ref{prop:score}}
$\ell_L=\sum_k[\ln Z(\eta_k)-\eta_k^\top T(\mathbf y_k)]$ with $\eta_k=D_k\tilde\psi$ linear. The chain rule and Fact 0 give $\nabla\ell_L=\sum_kD_k^\top(\mu(\eta_k)-T(\mathbf y_k))$ and $\nabla^2\ell_L=\sum_kD_k^\top\mathcal J(\eta_k)D_k\succeq0$, since $\mathcal J\succ0$. Hence $\ell_L$ is convex; its population counterpart is strictly convex on $\Gs$ by Proposition~\ref{prop:ident}.

\subsection{First-order expansion of the sensitivities around \texorpdfstring{$W=0$}{W=0}}\label{app:sens}
Proposition~\ref{prop:Wsens} gives the exact sensitivities, which are the ones used throughout. This subsection records their first-order expansion around $W=0$. It is an interpretive device that displays in closed form how a small interaction matrix modifies the separate-BTL sensitivities; none of the results of the paper rely on it.
\begin{proposition}[First-order expansion around $W=0$]\label{prop:Wexpand}
Fix $(A,B,\mathbf z)$ and write $\Delta_j=\Delta_{AB,j}(\mathbf z)$, $t_j=\tanh(\Delta_j/2)=2\sigma(\Delta_j)-1$ and $\sigma'_j=\sigma'(\Delta_j)$. As $\|W\|\to0$, uniformly in $\Delta$,
\begin{align*}
\pi_{AB,i}&=\sigma(\Delta_i)+2\sigma'_i\textstyle\sum_{l\neq i}w_{il}t_l+O(\|W\|^2),\\
C_{ii}(\eta_{AB})&=4\sigma'_i\Big(1-2t_i\textstyle\sum_{l\neq i}w_{il}t_l\Big)+O(\|W\|^2),\qquad
C_{ij}(\eta_{AB})=16\,w_{ij}\,\sigma'_i\sigma'_j+O(\|W\|^2)\quad(i\neq j).
\end{align*}
Consequently,
\begin{align*}
\frac{\partial\pi_{AB,i}}{\partial\bm\beta_{A,i}}&=\underbrace{\sigma'_i\,\mathbf z}_{\text{separate BTL}}\cdot\underbrace{\Big(1-2t_i\textstyle\sum_{l\neq i}w_{il}t_l\Big)}_{\text{own-rate correction by }W}+O(\|W\|^2),\quad
\frac{\partial\pi_{AB,i}}{\partial\bm\beta_{A,j}}=\underbrace{4\,w_{ij}\,\sigma'_i\sigma'_j\,\mathbf z}_{\text{cross-objective effect}}+O(\|W\|^2)\ \ (j\neq i),
\end{align*}
and, averaging over opponents with $t_{AB,l}=\tanh(\Delta_{AB,l}/2)$,
\[
\frac{\partial\bar\pi_{A,i}}{\partial\bm\beta_{A,i}}=\frac{1}{M-1}\sum_{B\ne A}\sigma'(\Delta_{AB,i})\Big(1-2t_{AB,i}\textstyle\sum_{l\ne i}w_{il}t_{AB,l}\Big)\mathbf z+O(\|W\|^2),
\]
\[\frac{\partial\bar\pi_{A,i}}{\partial\bm\beta_{A,j}}=\frac{4w_{ij}}{M-1}\sum_{B\ne A}\sigma'(\Delta_{AB,i})\sigma'(\Delta_{AB,j})\,\mathbf z+O(\|W\|^2)\quad(j\neq i).\]
\end{proposition}
To first order, Proposition~\ref{prop:Wexpand} isolates the three channels through which $W$ enters the uncertainty of $\bar\pi$. The first is an own-rate correction. The sensitivity of $\pi_{AB,i}$ to model $A$'s own ability on objective $i$ is the separate-BTL rate $\sigma'(\Delta_{AB,i})$ multiplied by $1-2t_{AB,i}\sum_lw_{il}t_{AB,l}$. When $A$ already leads on objective $i$ ($t_{AB,i}>0$) and also on the objectives positively coupled to it ($w_{il}t_{AB,l}>0$), the factor is below one: objective $i$ is already ``carried'' by the coupled objectives, so extra ability on $i$ moves $\pi_{AB,i}$ less. Under a trade-off ($w_{il}t_{AB,l}<0$) the factor exceeds one. The second channel is cross-objective leakage. A change in $\bm\beta_{A,j}$ moves $\pi_{AB,i}$ for $i\neq j$ at rate $4w_{ij}\sigma'_i\sigma'_j$, which is zero for separate BTL. Errors in the ability estimate on one objective therefore propagate to the leaderboard of every coupled objective. The third is the interaction channel. The $w$-block of $\mathbf g_{A,i}$, $\tfrac12\Cov(Y_i,Y_jY_l)$, propagates the estimation error of $\hat W$ itself; at $W=0$ it equals $2\sigma'_i t_l$ for $j=i$ and vanishes when $i\notin\{j,l\}$. All three channels are carried by the gradients $\mathbf g_{A,i}$.

\subsection{Proof of Proposition~\ref{prop:Wsens}}
By the chain rule, $\nabla_{\tilde\psi}\pi_{AB,i}=\tfrac12\nabla_{\tilde\psi}\mu_i(D\tilde\psi)=\tfrac12D^\top\mathcal J\mathbf e_i$. With $D=\begin{pmatrix}\frac12\check Z\\ [0\ I]\end{pmatrix}$, the $\tilde\beta$-block is $\tfrac12\cdot\tfrac12\sum_j\tilde z_{AB,j}\,(\mathcal J\mathbf e_i)_j=\tfrac14\sum_jC_{ij}\tilde z_{AB,j}$, and $\tilde z_{AB,j}=(\mathbf e_A-\mathbf e_B)\otimes\mathbf e_j\otimes\mathbf z$ gives the displayed partials and the zero for third models. The $w$-block is $\tfrac12(\mathcal J\mathbf e_i)_{w}=\tfrac12\mathrm{Cov}(Y_i,Y_jY_l)$. The formulas for $\bar\pi_{A,i}$ follow by averaging over $B\neq A$: $\bm\beta_{A,j}$ enters every $\pi_{AB,i}$, whereas $\bm\beta_{B,j}$ enters only $\pi_{AB,i}$, with a minus sign. At $W=0$, $\mu_i=\tanh\theta_i$ and $C_{ij}=\delta_{ij}(1-\tanh^2\theta_i)$, with $1-\tanh^2(\Delta/2)=4\sigma(\Delta)(1-\sigma(\Delta))$, so $\tfrac14C_{ii}=\sigma'(\Delta)$.

\subsection{Proof of Proposition~\ref{prop:Wexpand}}\label{app:Wexpand}
Write $\ln Z(\theta,W)=\sum_j\ln(2\cosh\theta_j)+\ln\E_0\big[\exp\big(\sum_{j<l}w_{jl}Y_jY_l\big)\big]$, where $\E_0$ is the expectation under the independent law with means $t_j=\tanh\theta_j$. The second term is the cumulant generating function of $X=\sum_{j<l}w_{jl}Y_jY_l$ at $1$; since $|X|\le\sum|w_{jl}|$, a second-order Taylor expansion gives $\ln\E_0e^X=\E_0X+O(\|W\|^2)=\sum_{j<l}w_{jl}t_jt_l+O(\|W\|^2)$, and the same holds after differentiating twice in $\theta$ because the derivatives of $\ln Z$ in $\theta$ are cumulants of bounded variables (Fact 0), so the remainder and its $\theta$-derivatives are $O(\|W\|^2)$ uniformly in $\theta$. Differentiating $\ln Z\approx\sum_j\ln(2\cosh\theta_j)+\sum_{j<l}w_{jl}t_jt_l$ and using $t_j'=1-t_j^2$, $t_j''=-2t_j(1-t_j^2)$,
\[
\mu_i=t_i+(1-t_i^2)\sum_{l\neq i}w_{il}t_l,\quad
C_{ii}=(1-t_i^2)\Big(1-2t_i\sum_{l\neq i}w_{il}t_l\Big),\quad
C_{ij}=w_{ij}(1-t_i^2)(1-t_j^2)\ (i\neq j),
\]
each up to $O(\|W\|^2)$. With $\theta_j=\Delta_j/2$, $t_j=2\sigma(\Delta_j)-1$ and $1-t_j^2=4\sigma'_j$, these become the displayed formulas, and $\pi_{AB,i}=\tfrac12(1+\mu_i)$. Substituting into Proposition~\ref{prop:Wsens} and averaging over $B\neq A$ gives the sensitivities.

\subsection{Proof of Theorem~\ref{thm:asymp} and Corollary~\ref{cor:delta}}\label{app:asymp}
We first record the envelope that the argument relies on. Because $\eta$ is linear in $\tilde\psi$ and $T(\mathbf y)$ is bounded, the third derivatives of the log-likelihood are third cumulants of $T$, which are bounded uniformly in $\eta$, contracted with $\partial\eta/\partial\tilde\psi$. Hence $\|\nabla^3\ell\|\le C(1+\|\mathbf z\|^3)$ with $C$ depending only on $p$, and Assumption~\ref{ass:design}(ii) makes this envelope integrable, which is what the standard M-estimation argument requires \citep[Thm.~5.41]{vandervaart1998}.

Let $U$ be an orthonormal basis matrix of $\Gs$, and write $\tilde\psi=U\varphi$ with $\varphi\in\R^{q_{\Gs}}$ and $\tilde\psi^\star=U\varphi^\star$; minimizing over $\Gs$ is minimizing over $\varphi$ without constraints. In these coordinates the loss of comparison $k$, the average loss and its population counterpart are
\[
f_k(\varphi)=\ln Z(D_kU\varphi)-(D_kU\varphi)^\top T(\mathbf y_k),\qquad
\bar\ell_L(\varphi)=L^{-1}\ell_L(U\varphi)=\mathbb P_Lf_k(\varphi),\qquad
\bar\ell(\varphi)=\E f_k(\varphi),
\]
where $\mathbb P_Lg_k=L^{-1}\sum_{k=1}^Lg_k$ denotes the empirical average.

\emph{Consistency of $\hat{\tilde\psi}$.} Since $\|T\|_\infty\le1$, $|\eta^\top T(\mathbf y)|\le\|\eta\|_1$ for every $\mathbf y$, hence $p\ln2-\|\eta\|_1\le\ln Z(\eta)\le p\ln2+\|\eta\|_1$. Together with $\|D_kU\varphi\|\le c(1+\|\mathbf z_k\|)\|\varphi\|$ this gives
\[
|f_k(\varphi)|\le p\ln2+2\|D_kU\varphi\|_1\le c(1+\|\varphi\|)(1+\|\mathbf z_k\|),
\]
which is integrable, so the strong law of large numbers gives $\bar\ell_L(\varphi)\to\bar\ell(\varphi)$ a.s.\ for each fixed $\varphi$. Each $f_k$ is convex because $\nabla^2f_k(\varphi)=U^\top D_k^\top\mathcal J(D_kU\varphi)D_kU\succeq0$, so $\bar\ell_L$ and $\bar\ell$ are convex. The envelope $\|\nabla^2f_k\|\le c(1+\|\mathbf z_k\|)^2$ and $\E\|\mathbf z\|^2<\infty$ allow differentiation under the expectation, and for $v\neq0$
\[
v^\top\nabla^2\bar\ell(\varphi)v=\E\big[(DUv)^\top\mathcal J(DU\varphi)(DUv)\big]>0,
\]
because $\mathcal J\succ0$ (Fact~0) and, by the argument of Proposition~\ref{prop:ident}, $DUv\neq0$ with positive probability; thus $\bar\ell$ is strictly convex. Its gradient is
\[
\nabla\bar\ell(\varphi)=\E\big[U^\top D^\top\{\mu(DU\varphi)-T(\mathbf y)\}\big]=\E\big[U^\top D^\top\{\mu(DU\varphi)-\mu(\eta^\star)\}\big],
\]
where the second equality uses $\E[T(\mathbf y)\mid A,B,\mathbf z]=\mu(\eta^\star)$ with $\eta^\star=DU\varphi^\star$. It vanishes at $\varphi^\star$, which is therefore the unique minimizer of $\bar\ell$. Pointwise convergence of convex functions to a finite convex limit is uniform on compact sets (the convexity lemma of Hjort--Pollard), so for every $\varepsilon>0$
\[
\sup_{\|\varphi-\varphi^\star\|\le\varepsilon}\big|\bar\ell_L(\varphi)-\bar\ell(\varphi)\big|\xrightarrow{p}0 .
\]
The minimum of $\bar\ell(\varphi)-\bar\ell(\varphi^\star)$ over the sphere $\|\varphi-\varphi^\star\|=\varepsilon$ is positive by strict convexity and compactness, so with probability tending to one $\bar\ell_L(\varphi)>\bar\ell_L(\varphi^\star)$ on this sphere. On that event $\bar\ell_L$ attains its minimum over the closed ball $\|\varphi-\varphi^\star\|\le\varepsilon$ at an interior point, and no point outside the ball does better: if $\|\varphi-\varphi^\star\|>\varepsilon$ and $\bar\ell_L(\varphi)\le\bar\ell_L(\varphi^\star)$, convexity along the segment from $\varphi^\star$ to $\varphi$ would give $\bar\ell_L\le\bar\ell_L(\varphi^\star)$ at the point where the segment crosses the sphere. Hence, with probability tending to one, a minimizer exists and every minimizer lies within $\varepsilon$ of $\varphi^\star$, so $\hat\varphi\to\varphi^\star$ in probability. Uniqueness follows from the proof of asymptotic normality below, which shows that with probability tending to one the Hessian of $\bar\ell_L$ is positive definite on a neighbourhood of $\varphi^\star$; a convex function that is strictly convex near a minimizer has no other minimizer.

\emph{Asymptotic normality.} The score of comparison $k$ at $\varphi^\star$ is $s_k=\nabla f_k(\varphi^\star)=-U^\top D_k^\top\{T(\mathbf y_k)-\mu(\eta_k^\star)\}$. The $s_k$ are i.i.d., have mean zero because $\E[T(\mathbf y_k)\mid A_k,B_k,\mathbf z_k]=\mu(\eta_k^\star)$, and, because $\Cov(T\mid A,B,\mathbf z)=\mathcal J(\eta^\star)$, have covariance
\[
\E[s_ks_k^\top]=U^\top\E\big[D^\top\mathcal J(\eta^\star)D\big]U=U^\top\bar{\mathcal I}U,
\]
which is finite since $\|D\|\le c(1+\|\mathbf z\|)$ and $\E\|\mathbf z\|^2<\infty$. The multivariate central limit theorem therefore gives
\[
\sqrt L\,\nabla\bar\ell_L(\varphi^\star)=L^{-1/2}\sum_{k=1}^Ls_k\xrightarrow{d}\mathcal N(0,U^\top\bar{\mathcal I}U).
\]
For the Hessian, $\nabla^2f_k(\varphi^\star)=U^\top D_k^\top\mathcal J(\eta_k^\star)D_kU$ does not involve $\mathbf y_k$, has mean $U^\top\bar{\mathcal I}U$, and is integrable by the same bound, so the law of large numbers gives $\nabla^2\bar\ell_L(\varphi^\star)\xrightarrow{p}U^\top\bar{\mathcal I}U$. The third derivatives of $f_k$ are those of $\ln Z$, bounded by $c_3$ (Fact~0), contracted three times with $D_kU$, so for all $\varphi,\varphi'$
\[
\big\|\nabla^2\bar\ell_L(\varphi)-\nabla^2\bar\ell_L(\varphi')\big\|\le c_3\,\Big(L^{-1}\sum_{k=1}^L\|D_k\|^3\Big)\,\|\varphi-\varphi'\|,
\]
and $L^{-1}\sum_k\|D_k\|^3\xrightarrow{p}\E\|D\|^3<\infty$ by Assumption~\ref{ass:design}(ii). Let $\lambda_{\min}$ be the smallest eigenvalue of $U^\top\bar{\mathcal I}U\succ0$ and fix $r>0$ with $2c_3\,r\,\E\|D\|^3\le\lambda_{\min}/4$. With probability tending to one, $\|\nabla^2\bar\ell_L(\varphi^\star)-U^\top\bar{\mathcal I}U\|\le\lambda_{\min}/4$ and $L^{-1}\sum_k\|D_k\|^3\le2\E\|D\|^3$, and then the Lipschitz bound gives $\nabla^2\bar\ell_L(\varphi)\succeq(\lambda_{\min}/2)I$ for all $\|\varphi-\varphi^\star\|\le r$. This is the positive definiteness used for uniqueness above. By consistency, $\hat\varphi$ also lies in this ball with probability tending to one, and there $\nabla\bar\ell_L(\hat\varphi)=0$. The fundamental theorem of calculus along the segment from $\varphi^\star$ to $\hat\varphi$ gives
\[
0=\nabla\bar\ell_L(\hat\varphi)=\nabla\bar\ell_L(\varphi^\star)+\Big[\int_0^1\nabla^2\bar\ell_L\big(\varphi^\star+t(\hat\varphi-\varphi^\star)\big)\,dt\Big](\hat\varphi-\varphi^\star).
\]
Writing $\nabla^2\bar\ell_L(\varphi^\star)=\int_0^1\nabla^2\bar\ell_L(\varphi^\star)\,dt$ and applying the Lipschitz bound with $\varphi=\varphi^\star+t(\hat\varphi-\varphi^\star)$ and $\varphi'=\varphi^\star$, whose distance is $t\|\hat\varphi-\varphi^\star\|$, gives
\[
\begin{aligned}
&\Big\|\int_0^1\nabla^2\bar\ell_L\big(\varphi^\star+t(\hat\varphi-\varphi^\star)\big)\,dt-\nabla^2\bar\ell_L(\varphi^\star)\Big\|\\
&\qquad\le\int_0^1c_3\Big(L^{-1}\sum_{k=1}^L\|D_k\|^3\Big)t\,\|\hat\varphi-\varphi^\star\|\,dt
=\frac{c_3}{2}\Big(L^{-1}\sum_{k=1}^L\|D_k\|^3\Big)\|\hat\varphi-\varphi^\star\|,
\end{aligned}
\]
which is $O_P(1)\,o_P(1)=o_P(1)$ by consistency. Splitting
\[
\begin{aligned}
&\int_0^1\nabla^2\bar\ell_L\big(\varphi^\star+t(\hat\varphi-\varphi^\star)\big)\,dt-U^\top\bar{\mathcal I}U\\
&\qquad=\Big[\int_0^1\nabla^2\bar\ell_L\big(\varphi^\star+t(\hat\varphi-\varphi^\star)\big)\,dt-\nabla^2\bar\ell_L(\varphi^\star)\Big]+\Big[\nabla^2\bar\ell_L(\varphi^\star)-U^\top\bar{\mathcal I}U\Big],
\end{aligned}
\]
both brackets are $o_P(1)$, so the averaged Hessian converges in probability to $U^\top\bar{\mathcal I}U$. By Weyl's inequality its smallest eigenvalue is at least $\lambda_{\min}$ minus the norm of this difference, hence exceeds $\lambda_{\min}/2>0$ with probability tending to one, and the averaged Hessian is then invertible. Solving and applying Slutsky's theorem,
\[
\begin{aligned}
\sqrt L(\hat\varphi-\varphi^\star)&=-\Big[\int_0^1\nabla^2\bar\ell_L\big(\varphi^\star+t(\hat\varphi-\varphi^\star)\big)\,dt\Big]^{-1}\sqrt L\,\nabla\bar\ell_L(\varphi^\star)\\
&\xrightarrow{d}\mathcal N\big(0,(U^\top\bar{\mathcal I}U)^{-1}\big),
\end{aligned}
\]
because $(U^\top\bar{\mathcal I}U)^{-1}(U^\top\bar{\mathcal I}U)(U^\top\bar{\mathcal I}U)^{-1}=(U^\top\bar{\mathcal I}U)^{-1}$. The score covariance and the Hessian limit coincide because the model is correctly specified (information equality), so no sandwich is needed. Finally, $\sqrt L(\hat{\tilde\psi}-\tilde\psi^\star)=U\sqrt L(\hat\varphi-\varphi^\star)$, so the limit covariance is $U(U^\top\bar{\mathcal I}U)^{-1}U^\top$. A pseudoinverse is needed to write it in the original coordinates because $\bar{\mathcal I}$ is singular on the full parameter space: adding a common vector to $\bm\beta_{A,i}$ for all $A$ leaves every $D_{AB,\mathbf z}\tilde\psi$ unchanged, so $\bar{\mathcal I}$ vanishes on the orthogonal complement of $\Gs$, while it is positive definite on $\Gs$ by Proposition~\ref{prop:ident}. Since $\Pg=UU^\top$ and $U^\top U=I$, $\Pg\bar{\mathcal I}\Pg=U(U^\top\bar{\mathcal I}U)U^\top$ is invertible on $\Gs$ and zero on its complement, and its pseudoinverse inverts it on $\Gs$:
\[
\Sigma_\infty=U(U^\top\bar{\mathcal I}U)^{-1}U^\top=(\Pg\bar{\mathcal I}\Pg)^\dagger .
\]

\emph{Consistency of $\widehat\Sigma_\infty$.} Since $\hat{\bar{\mathcal I}}=L^{-1}\sum_kD_k^\top\mathcal J(\hat\eta_k)D_k$ with $\hat\eta_k=D_kU\hat\varphi$, in the free coordinates $U^\top\hat{\bar{\mathcal I}}U=\nabla^2\bar\ell_L(\hat\varphi)$. The Lipschitz bound from the proof of asymptotic normality gives
\[
\big\|\nabla^2\bar\ell_L(\hat\varphi)-\nabla^2\bar\ell_L(\varphi^\star)\big\|\le c_3\Big(L^{-1}\sum_{k=1}^L\|D_k\|^3\Big)\|\hat\varphi-\varphi^\star\|=O_P(1)\,o_P(1),
\]
and $\nabla^2\bar\ell_L(\varphi^\star)\xrightarrow{p}U^\top\bar{\mathcal I}U$, so $U^\top\hat{\bar{\mathcal I}}U\xrightarrow{p}U^\top\bar{\mathcal I}U$. By Weyl's inequality, $U^\top\hat{\bar{\mathcal I}}U$ is then invertible with probability tending to one. Since $\Pg=UU^\top$ and $U^\top U=I$, $\Pg\hat{\bar{\mathcal I}}\Pg=U(U^\top\hat{\bar{\mathcal I}}U)U^\top$, and on this event its pseudoinverse is $U(U^\top\hat{\bar{\mathcal I}}U)^{-1}U^\top$. Matrix inversion is continuous at the invertible matrix $U^\top\bar{\mathcal I}U$, hence
\[
\widehat\Sigma_\infty=(\Pg\hat{\bar{\mathcal I}}\Pg)^\dagger=U(U^\top\hat{\bar{\mathcal I}}U)^{-1}U^\top\xrightarrow{p}U(U^\top\bar{\mathcal I}U)^{-1}U^\top=\Sigma_\infty .
\]
The information-based finite-sample covariance estimator is
$\widehat V_{\tilde\psi}^{F}=L^{-1}\widehat\Sigma_\infty$, so
$L\widehat V_{\tilde\psi}^{F}\to\Sigma_\infty$.
For the truncated bootstrap covariance estimator $\widehat V_{\tilde\psi}^{B}$, Proposition~\ref{prop:boot}, proved in Appendix~\ref{app:boot}, gives
$L\widehat V_{\tilde\psi}^{B}\xrightarrow{p}\Sigma_\infty$ under its conditions on $\tau_L$ and $B_{\rm boot}$.
Thus, for either finite-sample covariance estimator,
$L\widehat V_{\tilde\psi}\xrightarrow{p}\Sigma_\infty$.

\emph{Proof of Corollary~\ref{cor:delta}.} For fixed $\mathbf z$, $d_{AA',i}(\tilde\psi)$ is real-analytic (composition of $D$, $\mu_i$, averaging, differencing), with gradient $\mathbf d_{AA',i}=\mathbf g_{A,i}-\mathbf g_{A',i}$ from Proposition~\ref{prop:Wsens}. The multivariate delta method applied to $(d_s)_{s\in\mathcal S}$ gives the limit $\mathcal N(0,G_{\mathcal S}\Sigma_\infty G_{\mathcal S}^\top)$ (a degenerate Gaussian if some $\mathbf d_s^\top\Sigma_\infty\mathbf d_s=0$). The cross term in the plug-in finite-sample delta-method variance is $-2\hat{\mathbf g}_{A,i}^\top\widehat V_{\tilde\psi}\hat{\mathbf g}_{A',i}$, since both gradients are taken with respect to the same fitted parameter vector.

\emph{Misspecified working models and clustered comparisons (Appendix~\ref{app:misspec}).} For a working model, replace $\tilde\psi^\star$ by the pseudo-true minimizer $\tilde\psi^\circ_m$ of the population loss; the consistency argument is unchanged, and the normality argument goes through with score covariance $\Omega_m\neq H_m$, giving the sandwich. For clustered data, apply the same argument to the i.i.d.\ cluster-level sums of losses and scores.

\subsection{Proof of Proposition~\ref{prop:boot}}\label{app:boot}
Two examples show why the refit needs a definition on every resample and why the cap is needed. Take $M=2$ and $p=d=1$, so that by Lemma~\ref{lem:independent} the model is $P(Y=1\mid A,B,z)=\sigma\big((\beta_A-\beta_B)z\big)$. If $z\equiv1$ and $0<k<L$ comparisons are won by $A$, the resample that consists only of wins of $A$ has bootstrap probability $(k/L)^L>0$. Its average log-likelihood $\ln\sigma(\beta_A-\beta_B)$ increases to zero as $\beta_A-\beta_B\to\infty$, so it has a finite supremum and no finite maximizer. For the second example let the true gap be zero and let $z$ take the value $z_j=e^{-j^8}$ with probability $1/\{j(j+1)\}$, $j\ge1$. This design is bounded, satisfies Assumption~\ref{ass:design}, and has $\E z^2>0$. Set $j=\lfloor L^{1/4}\rfloor$. The expected numbers of wins and of losses at $z_j$ are both of order $L^{1/2}$, so with probability tending to one the data contain both a win and a loss at $z_j$. Fix one such win and one such loss. The ordered resample that repeats this win $L-1$ times and then takes this loss has probability $L^{-L}$, and its unique maximizer solves $\sigma\big((\hat\beta^*_A-\hat\beta^*_B)z_j\big)=(L-1)/L$, that is, $\hat\beta^*_A-\hat\beta^*_B=e^{j^8}\ln(L-1)$. This single resample contributes
\[
L^{1-L}\big\{e^{j^8}\ln(L-1)-(\hat\beta_A-\hat\beta_B)\big\}^2\longrightarrow\infty
\]
in probability to $\E^*\big[L\{(\hat\beta^*_A-\hat\beta^*_B)-(\hat\beta_A-\hat\beta_B)\}^2\big]$, because $L^{1-L}e^{2j^8}=\exp\{2j^8-(L-1)\ln L\}$ and $j^8$ grows like $L^2$. Since $2\Var^*(X)=\E^*(X-X')^2$ for an independent bootstrap copy $X'$, the untruncated conditional variance of the normalized refit error diverges as well, although the refits are tight on the $\sqrt L$ scale by the argument below. A fallback used only when no finite minimizer exists leaves this resample untouched; the cap $\tau_L$ is what controls it.

We now prove the proposition, with $U$, $\varphi$, $f_k$, $\mathbb P_L$ and $\bar\ell_L$ as in Appendix~\ref{app:asymp}. The derivatives of $f_k$ are
\[
\nabla f_k(\varphi)=U^\top D_k^\top\{\mu(D_kU\varphi)-T(\mathbf y_k)\},\qquad
\nabla^2 f_k(\varphi)=U^\top D_k^\top\mathcal J(D_kU\varphi)D_kU .
\]
Because $T$ and $\mu$ are bounded, $\|D_k\|\le C(1+\|\mathbf z_k\|)$, and all cumulants of $T$ are bounded (Fact~0), we have, uniformly in $\varphi$, the envelope bounds
\begin{equation}\label{eq:boot-env}
\|\nabla f_k\|\le C(1+\|\mathbf z_k\|),\qquad
\|\nabla^2 f_k\|\le C(1+\|\mathbf z_k\|)^2,\qquad
\|\nabla^3 f_k\|\le C(1+\|\mathbf z_k\|)^3 .
\end{equation}
Here and below $C$ is a generic constant that depends only on $M,p,d$, the law of $\mathbf z$ and $\varphi^\star$, and its value may change from line to line. Let $H=U^\top\bar{\mathcal I}U=\E\nabla^2f_k(\varphi^\star)$. By Proposition~\ref{prop:ident}, $H\succ0$, and, as in the proof of Theorem~\ref{thm:asymp}, $\Sigma_\infty=UH^{-1}U^\top$. The score $s_k=\nabla f_k(\varphi^\star)$ of Appendix~\ref{app:asymp} satisfies $\E[s_ks_k^\top]=H$ by the information equality.

A star on $P$, $\E$ or $\Cov$ denotes conditioning on the original data, $\mathbb P_L^*$ is the average over a resample, and $\bar\ell_L^*=\mathbb P_L^*f_k$ is the resampled average loss. In free coordinates the full-data estimate and the refit of Section~\ref{sec:delta} are $U\hat\varphi$ and $U\hat\varphi^*$, where $\hat\varphi$ and $\hat\varphi^*$ are the unique finite minimizers of $\bar\ell_L$ and $\bar\ell_L^*$ when these exist and arbitrary measurable finite values otherwise. Since $U$ is an isometry, the truncated replicate of Section~\ref{sec:delta} is $U\hat\varphi^*_\tau$, with
\[
\hat\varphi^*_\tau=\hat\varphi+\min\Big\{1,\frac{\tau_L}{\sqrt L\,\|\hat\varphi^*-\hat\varphi\|}\Big\}(\hat\varphi^*-\hat\varphi),
\qquad
\Delta^*=\sqrt L(\hat\varphi^*_\tau-\hat\varphi),\qquad\|\Delta^*\|\le\tau_L ,
\]
and $\widehat V^{\,B}_{\tilde\psi}$ is the sample covariance of $B_{\rm boot}$ conditionally independent copies of $U\hat\varphi^*_\tau$. We write $\Rightarrow^*$ for weak convergence conditional on the data, in probability, and $O_{P^*}$, $o_{P^*}$ for the conditional versions of $O_P$, $o_P$; every conditional statement below holds in probability over the original data.

Convergence in distribution does not give convergence of second moments, so we prove two statements,
\begin{equation}\label{eq:boot-ab}
\Delta^*\Rightarrow^*\mathcal N(0,H^{-1})\qquad\text{and}\qquad\E^*\|\Delta^*\|^4=O_P(1),
\end{equation}
and combine them through the following lemma.
\begin{lemma}\label{lem:boot-ui}
If both statements in \eqref{eq:boot-ab} hold, then $\E^*\Delta^*\xrightarrow{p}0$ and $\E^*\Delta^*\Delta^{*\top}\xrightarrow{p}H^{-1}$, hence $\Cov^*(\Delta^*)\xrightarrow{p}H^{-1}$.
\end{lemma}
\begin{proof}
For $t>0$ let $h_t(v)=vv^\top\min\{1,t^2/\|v\|^2\}$. It is bounded and Lipschitz, and
\[
\|vv^\top-h_t(v)\|\le\|v\|^2\I\{\|v\|>t\}\le\|v\|^4/t^2 .
\]
By the first statement in \eqref{eq:boot-ab}, $\E^*h_t(\Delta^*)\xrightarrow{p}\E h_t(\mathbf Z)$ with $\mathbf Z\sim\mathcal N(0,H^{-1})$. By the second, the truncation error is at most $\E^*\|\Delta^*\|^4/t^2=O_P(1)/t^2$, and the same bound holds for $\mathbf Z$. Letting $t\to\infty$ gives the second moment. The first moment is handled in the same way, using $v\min\{1,t/\|v\|\}$ and the bound $\|v\|^4/t^3$.
\end{proof}
Both statements in \eqref{eq:boot-ab} follow from two relations between the refit error and the resampled score at the original fit, $\|\Delta^*\|\lesssim\|S^*\|$, which gives the moment bound, and $\Delta^*\approx-H^{-1}S^*$, which gives the limit law, where $S^*$ is defined in \eqref{eq:boot-S} below. The first relation needs an upper bound on the score and a lower bound on the curvature of the resampled loss. We work throughout on the event that the original data satisfy
\begin{equation}\label{eq:boot-event}
\hat\varphi\ \text{is the unique finite minimizer of }\bar\ell_L,\quad
\nabla\bar\ell_L(\hat\varphi)=0,\quad
\|\hat\varphi-\varphi^\star\|\le1,\quad
\lambda_{\min}(\hat\Lambda_K)\ge2c_0,
\end{equation}
where $\hat\Lambda_K$ and $c_0$ are introduced below. The first three conditions have probability tending to one by Theorem~\ref{thm:asymp}, and the last one by the law of large numbers, as shown below. Since the conclusions are in probability, the complement of this event, whose probability tends to zero, can be ignored. The radius $1$ is a convenient fixed choice, and any fixed $r>0$ works. We also use a maximal bound: if $\E\|\mathbf z\|^2<\infty$, then $\max_{k\le L}(1+\|\mathbf z_k\|)^2/L\xrightarrow{p}0$, because for every $\varepsilon>0$
\begin{equation}\label{eq:boot-max}
P\Big(\max_{k\le L}(1+\|\mathbf z_k\|)^2>\varepsilon L\Big)\le L\,P\big((1+\|\mathbf z\|)^2>\varepsilon L\big)\le\varepsilon^{-1}\E\big[(1+\|\mathbf z\|)^2\,\I\{(1+\|\mathbf z\|)^2>\varepsilon L\}\big]\to0 .
\end{equation}

We first bound the resampled score at the original fit. Let $\hat s_k=\nabla f_k(\hat\varphi)$ and
\begin{equation}\label{eq:boot-S}
S^*=\sqrt L\,\nabla\bar\ell_L^*(\hat\varphi)=L^{-1/2}\sum_{k=1}^L\hat s_k^* ,
\end{equation}
where $\hat s_1^*,\dots,\hat s_L^*$ are drawn with replacement from $\{\hat s_1,\dots,\hat s_L\}$. In the bootstrap world $\hat\varphi$ plays the role of $\varphi^\star$, so $S^*$ is the bootstrap analogue of the score at the true value. On the event $\{\nabla\bar\ell_L(\hat\varphi)=0\}$ we have $\mathbb P_L\hat s_k=\nabla\bar\ell_L(\hat\varphi)=0$, so the $\hat s_k^*$ are conditionally i.i.d.\ with mean zero. By the first bound in \eqref{eq:boot-env}, $\|\hat s_k\|\le C(1+\|\mathbf z_k\|)$. Moreover $\mathbb P_L\hat s_k\hat s_k^\top\xrightarrow{p}H$, which follows from the consistency of $\hat\varphi$, a uniform law of large numbers on $\{\|\varphi-\varphi^\star\|\le1\}$ with integrable envelope $C(1+\|\mathbf z\|)^2$, and the information equality. By the envelope bound and \eqref{eq:boot-max}, $\max_k\|\hat s_k\|/\sqrt L\xrightarrow{p}0$, which is the conditional Lindeberg condition, and hence
\begin{equation}\label{eq:boot-Sclt}
S^*\Rightarrow^*\mathcal N(0,H).
\end{equation}
For the fourth moment, fix a coordinate $j\in\{1,\dots,q_{\Gs}\}$; here $j$ indexes coordinates of $\varphi$, not objectives. Expand $(\sum_kX_k)^4$ for the conditionally i.i.d.\ centered variables $X_k=\hat s^*_{k,j}$. Every term in which some index appears exactly once has zero mean, and what remains are the $L$ terms $X_k^4$ and the $3L(L-1)$ terms $X_k^2X_{k'}^2$ with $k\neq k'$. Therefore
\[
\E^*(S^*_j)^4=L^{-1}\mathbb P_L\hat s_{k,j}^4+3(1-L^{-1})(\mathbb P_L\hat s_{k,j}^2)^2 .
\]
By Cauchy--Schwarz, $\|S^*\|^4=(\sum_j(S^*_j)^2)^2\le q_{\Gs}\sum_j(S^*_j)^4$. Combining this with $\sum_j\hat s_{k,j}^4\le\|\hat s_k\|^4$ and $\sum_j(\mathbb P_L\hat s_{k,j}^2)^2\le(\mathbb P_L\|\hat s_k\|^2)^2$ gives
\[
\E^*\|S^*\|^4\le C\Big[(\mathbb P_L\|\hat s_k\|^2)^2+L^{-1}\mathbb P_L\|\hat s_k\|^4\Big].
\]
The first term is $O_P(1)$ by the envelope bound and the law of large numbers. For the second,
\[
L^{-1}\mathbb P_L\|\hat s_k\|^4\le\frac{\max_k\|\hat s_k\|^2}{L}\,\mathbb P_L\|\hat s_k\|^2=o_P(1)
\]
by \eqref{eq:boot-max}. Hence
\begin{equation}\label{eq:boot-S4}
\E^*\|S^*\|^4=O_P(1),
\end{equation}
and no population fourth moment is needed.

We next bound the curvature of the resampled loss from below. By the argument of Proposition~\ref{prop:ident}, $\E[U^\top D_k^\top D_kU]\succ0$, and by dominated convergence, using $\E\|\mathbf z\|^2<\infty$, there is a finite $K$ such that
\[
\Lambda_K\coloneqq\E\big[\I\{\|\mathbf z_k\|\le K\}U^\top D_k^\top D_kU\big]\succ0 .
\]
Set $c_0=\lambda_{\min}(\Lambda_K)/4$, and let $\hat\Lambda_K$ and $\Lambda_K^*$ be the corresponding averages under $\mathbb P_L$ and $\mathbb P_L^*$. By the law of large numbers, $\lambda_{\min}(\hat\Lambda_K)\ge2c_0$ with probability tending to one, which is the last condition in \eqref{eq:boot-event}. The entries of $\I\{\|\mathbf z\|\le K\}U^\top D^\top DU$ are bounded by $C(1+K)^2$. A conditional Hoeffding bound for each of the $q_{\Gs}^2$ entries, together with $\|\cdot\|\le\|\cdot\|_F$ and Weyl's inequality, therefore gives, on the event $\{\lambda_{\min}(\hat\Lambda_K)\ge2c_0\}$,
\begin{equation}\label{eq:boot-hoeff}
P^*\{\lambda_{\min}(\Lambda_K^*)<c_0\}\le Ce^{-L/C};
\end{equation}
the factor $2$ in the definition of $c_0$ leaves room for the bootstrap to lose at most $c_0$. For $\|\mathbf z\|\le K$ and $\|\varphi-\varphi^\star\|\le2$, the natural parameter $DU\varphi$ lies in a fixed compact set. Since $\mathcal J$ is continuous and $\mathcal J\succ0$ (Fact~0), there is $c_1>0$ with $\mathcal J(DU\varphi)\succeq c_1I$ there. On the event $\{\|\hat\varphi-\varphi^\star\|\le1\}$, every $\varphi$ with $\|\varphi-\hat\varphi\|\le1$ satisfies $\|\varphi-\varphi^\star\|\le2$. Dropping the terms with $\|\mathbf z_k\|>K$, which are positive semidefinite, we obtain on the events $\{\|\hat\varphi-\varphi^\star\|\le1\}$ and $\{\lambda_{\min}(\Lambda_K^*)\ge c_0\}$
\begin{equation}\label{eq:boot-curv}
\nabla^2\bar\ell_L^*(\varphi)\succeq\mathbb P_L^*\big[\I\{\|\mathbf z_k\|\le K\}U^\top D_k^\top\mathcal J(D_kU\varphi) D_kU\big]\succeq c_1\Lambda_K^*\succeq cI\quad\text{for all }\|\varphi-\hat\varphi\|\le1,\qquad c\coloneqq c_0c_1 .
\end{equation}

We now prove the moment bound in \eqref{eq:boot-ab}. Working on the event \eqref{eq:boot-event}, we split the resamples into three cases: Case~1, in which $\lambda_{\min}(\Lambda_K^*)\ge c_0$ and $\|S^*\|<c\sqrt L/4$; Case~2, in which $\lambda_{\min}(\Lambda_K^*)\ge c_0$ and $\|S^*\|\ge c\sqrt L/4$; and Case~3, in which $\lambda_{\min}(\Lambda_K^*)<c_0$.

In Case~1, \eqref{eq:boot-curv} gives $\nabla^2\bar\ell_L^*(\varphi)\succeq cI$ for every $\varphi$ with $\|\varphi-\hat\varphi\|\le1$, and by definition $\nabla\bar\ell_L^*(\hat\varphi)=S^*/\sqrt L$. We first show that the loss on the boundary of this ball exceeds the loss at its center. For $\|\varphi-\hat\varphi\|\le1$, Taylor's formula with integral remainder gives
\[
\bar\ell_L^*(\varphi)=\bar\ell_L^*(\hat\varphi)+\langle\nabla\bar\ell_L^*(\hat\varphi),\varphi-\hat\varphi\rangle+\int_0^1(1-t)\,(\varphi-\hat\varphi)^\top\nabla^2\bar\ell_L^*\big(\hat\varphi+t(\varphi-\hat\varphi)\big)(\varphi-\hat\varphi)\,dt .
\]
Each point $\hat\varphi+t(\varphi-\hat\varphi)$, $t\in[0,1]$, is within distance $1$ of $\hat\varphi$, so the integrand is at least $(1-t)\,c\|\varphi-\hat\varphi\|^2$, and since $\int_0^1(1-t)\,dt=\tfrac12$ the remainder is at least $\tfrac c2\|\varphi-\hat\varphi\|^2$. By Cauchy--Schwarz the linear term is at least $-\|S^*\|\,\|\varphi-\hat\varphi\|/\sqrt L$. Hence
\[
\bar\ell_L^*(\varphi)-\bar\ell_L^*(\hat\varphi)\ge\frac c2\|\varphi-\hat\varphi\|^2-\frac{\|S^*\|}{\sqrt L}\|\varphi-\hat\varphi\| .
\]
On the boundary $\|\varphi-\hat\varphi\|=1$, and $\|S^*\|<c\sqrt L/4$ gives
\[
\bar\ell_L^*(\varphi)-\bar\ell_L^*(\hat\varphi)\ge\frac c2-\frac{\|S^*\|}{\sqrt L}>\frac c2-\frac c4=\frac c4>0 ;
\]
the threshold $c\sqrt L/4$ ensures that the linear term cancels at most half of the quadratic term. It follows that an interior minimizer exists. Indeed, $\bar\ell_L^*$ is continuous and the closed ball $\{\|\varphi-\hat\varphi\|\le1\}$ is compact, so $\bar\ell_L^*$ attains its minimum over this ball at some point of the ball. The value there is at most $\bar\ell_L^*(\hat\varphi)$, which is strictly smaller than every value on the boundary $\{\|\varphi-\hat\varphi\|=1\}$. So this point lies in the open ball $\{\|\varphi-\hat\varphi\|<1\}$, and the gradient of $\bar\ell_L^*$ vanishes there. Because $\bar\ell_L^*$ is convex (Proposition~\ref{prop:score}), this stationary point is a global minimizer. It is also the unique one. On the ball $\{\|\varphi-\hat\varphi\|\le1\}$ the Hessian is at least $cI$, so $\bar\ell_L^*$ is strictly convex there and the point just found is its only minimizer in the ball. If another global minimizer existed outside the ball, then, because the set of minimizers of a convex function is convex, the whole segment joining it to the point just found would consist of minimizers, and the part of this segment near that point lies in the ball; this contradicts uniqueness in the ball. Hence the point just found is the unique finite minimizer of $\bar\ell_L^*$, so by definition it is the exact refit $\hat\varphi^*$, and the fallback is not used.

Strong monotonicity of the gradient then bounds the refit error. Both $\hat\varphi$ and $\hat\varphi^*$ lie in the ball $\{\|\varphi-\hat\varphi\|\le1\}$, and so does the segment between them. The fundamental theorem of calculus gives
\[
\nabla\bar\ell_L^*(\hat\varphi)-\nabla\bar\ell_L^*(\hat\varphi^*)=\Big[\int_0^1\nabla^2\bar\ell_L^*\big(\hat\varphi^*+t(\hat\varphi-\hat\varphi^*)\big)\,dt\Big](\hat\varphi-\hat\varphi^*).
\]
Taking the inner product with $\hat\varphi-\hat\varphi^*$, using the curvature bound and $\nabla\bar\ell_L^*(\hat\varphi^*)=0$, and then Cauchy--Schwarz,
\[
c\|\hat\varphi-\hat\varphi^*\|^2\le\big\langle\nabla\bar\ell_L^*(\hat\varphi),\ \hat\varphi-\hat\varphi^*\big\rangle\le\frac{\|S^*\|}{\sqrt L}\,\|\hat\varphi-\hat\varphi^*\| .
\]
Dividing by $\|\hat\varphi-\hat\varphi^*\|$ when it is nonzero, the bound being trivial otherwise,
\begin{equation}\label{eq:boot-refit}
\sqrt L\,\|\hat\varphi^*-\hat\varphi\|\le\frac{\|S^*\|}{c}.
\end{equation}
Truncation only shortens this error. Since
\[
\Delta^*=\min\Big\{1,\frac{\tau_L}{\sqrt L\,\|\hat\varphi^*-\hat\varphi\|}\Big\}\sqrt L(\hat\varphi^*-\hat\varphi)
\]
and the factor is at most one,
\[
\|\Delta^*\|\le\sqrt L\,\|\hat\varphi^*-\hat\varphi\|\le\frac{\|S^*\|}{c}\qquad\text{in Case 1}.
\]
In Case~2 we have $\|\Delta^*\|\le\tau_L\le C\sqrt L\le(4C/c)\|S^*\|$, and in Case~3 we have $\|\Delta^*\|\le\tau_L\le C\sqrt L$ together with $P^*\{\lambda_{\min}(\Lambda_K^*)<c_0\}\le Ce^{-L/C}$ by \eqref{eq:boot-hoeff}.

The three cases are disjoint and cover every resample, so $1=\I\{\text{Case 1}\}+\I\{\text{Case 2}\}+\I\{\text{Case 3}\}$ and
\[
\E^*\|\Delta^*\|^4=\E^*\big[\|\Delta^*\|^4\,\I\{\text{Case 1}\}\big]+\E^*\big[\|\Delta^*\|^4\,\I\{\text{Case 2}\}\big]+\E^*\big[\|\Delta^*\|^4\,\I\{\text{Case 3}\}\big].
\]
We bound the three terms in turn. In Case~1, $\|\Delta^*\|\le\|S^*\|/c$, hence
\[
\E^*\big[\|\Delta^*\|^4\,\I\{\text{Case 1}\}\big]\le c^{-4}\,\E^*\big[\|S^*\|^4\,\I\{\text{Case 1}\}\big]\le c^{-4}\,\E^*\|S^*\|^4 .
\]
In Case~2, the cap gives $\|\Delta^*\|\le\tau_L\le C\sqrt L$, and $\|S^*\|\ge c\sqrt L/4$ gives $\sqrt L\le4\|S^*\|/c$. Hence $\|\Delta^*\|\le(4C/c)\|S^*\|$ and
\[
\E^*\big[\|\Delta^*\|^4\,\I\{\text{Case 2}\}\big]\le\Big(\frac{4C}{c}\Big)^4\E^*\|S^*\|^4 .
\]
Here the cap replaces a possibly huge refit by a bound of order $\sqrt L$, and the condition defining Case~2 converts $\sqrt L$ into a multiple of $\|S^*\|$. In Case~3 nothing is known about $S^*$, and only the cap is used: $\|\Delta^*\|^4\le\tau_L^4\le C^4L^2$. By \eqref{eq:boot-hoeff}, which uses $\lambda_{\min}(\hat\Lambda_K)\ge2c_0$ from \eqref{eq:boot-event},
\[
\E^*\big[\|\Delta^*\|^4\,\I\{\text{Case 3}\}\big]\le C^4L^2\,P^*\{\lambda_{\min}(\Lambda_K^*)<c_0\}\le C^4L^2\cdot Ce^{-L/C}.
\]
Adding the three bounds and absorbing the constants into the generic $C$,
\[
\E^*\|\Delta^*\|^4\le\Big\{c^{-4}+\Big(\frac{4C}{c}\Big)^4\Big\}\E^*\|S^*\|^4+C^5L^2e^{-L/C}
\le C\,\E^*\|S^*\|^4+CL^2e^{-L/C}.
\]
The first term is $O_P(1)$ by \eqref{eq:boot-S4}, and the second is deterministic and tends to zero. These bounds hold on the event \eqref{eq:boot-event}, whose probability tends to one, so $\E^*\|\Delta^*\|^4=O_P(1)$, which is the second statement in \eqref{eq:boot-ab}. Moreover, Case~1 fails exactly when Case~2 or Case~3 occurs. Case~2 requires $\|S^*\|\ge c\sqrt L/4$, so by Markov's inequality applied to the fourth moment and \eqref{eq:boot-S4},
\[
P^*(\text{Case 2})\le P^*\big\{\|S^*\|\ge c\sqrt L/4\big\}\le\frac{\E^*\|S^*\|^4}{(c\sqrt L/4)^4}=\frac{4^4\,\E^*\|S^*\|^4}{c^4L^2}.
\]
Together with $P^*(\text{Case 3})\le Ce^{-L/C}$ from \eqref{eq:boot-hoeff},
\[
P^*(\text{Case 1 fails})\le\frac{4^4\,\E^*\|S^*\|^4}{c^4L^2}+Ce^{-L/C}=O_P(L^{-2}).
\]
The cap $\tau_L$ is used only in Cases~2 and~3.

It remains to prove the limit law in \eqref{eq:boot-ab}. In Case~1, which has conditional probability tending to one, the mean-value form of the score equation reads
\[
0=\nabla\bar\ell_L^*(\hat\varphi^*)=\frac{S^*}{\sqrt L}+\bar H^*(\hat\varphi^*-\hat\varphi),\qquad
\bar H^*=\int_0^1\nabla^2\bar\ell_L^*\big(\hat\varphi+t(\hat\varphi^*-\hat\varphi)\big)\,dt .
\]
We show $\bar H^*\to H$ in conditional probability in two parts, first at $\hat\varphi$ and then along the segment to $\hat\varphi^*$. The matrix $\nabla^2\bar\ell_L^*(\hat\varphi)$ is the average of $L$ conditionally i.i.d.\ draws from $\{\nabla^2f_k(\hat\varphi)\}_{k=1}^L$, and its conditional mean is
\[
\E^*\nabla^2\bar\ell_L^*(\hat\varphi)=\mathbb P_L\nabla^2f_k(\hat\varphi)=\nabla^2\bar\ell_L(\hat\varphi)\xrightarrow{p}H,
\]
where the convergence is shown by splitting
\[
\nabla^2\bar\ell_L(\hat\varphi)-H=\big[\nabla^2\bar\ell_L(\hat\varphi)-\nabla^2\bar\ell_L(\varphi^\star)\big]+\big[\nabla^2\bar\ell_L(\varphi^\star)-H\big].
\]
The second bracket is handled at the fixed point $\varphi^\star$. Since $\nabla^2f_k(\varphi)=U^\top D_k^\top\mathcal J(D_kU\varphi)D_kU$ does not involve $\mathbf y_k$, $\E\nabla^2f_k(\varphi^\star)=U^\top\bar{\mathcal I}U=H$ directly, without the information equality. Hence $\nabla^2\bar\ell_L(\varphi^\star)$ is an average of $L$ i.i.d.\ matrices with mean $H$, integrable by the second-order envelope bound in \eqref{eq:boot-env} and $\E\|\mathbf z\|^2<\infty$, and the law of large numbers gives $\nabla^2\bar\ell_L(\varphi^\star)\xrightarrow{p}H$. The first bracket moves the evaluation point from $\varphi^\star$ to $\hat\varphi$. By the mean value inequality and the third-order envelope bound in \eqref{eq:boot-env}, $\|\nabla^2f_k(\hat\varphi)-\nabla^2f_k(\varphi^\star)\|\le C(1+\|\mathbf z_k\|)^3\|\hat\varphi-\varphi^\star\|$ for each $k$, and averaging over $k$,
\[
\big\|\nabla^2\bar\ell_L(\hat\varphi)-\nabla^2\bar\ell_L(\varphi^\star)\big\|\le C\,\mathbb P_L(1+\|\mathbf z_k\|)^3\,\|\hat\varphi-\varphi^\star\|=O_P(1)\cdot o_P(1)=o_P(1),
\]
because $\mathbb P_L(1+\|\mathbf z_k\|)^3\xrightarrow{p}\E(1+\|\mathbf z\|)^3<\infty$ by the law of large numbers and $\E\|\mathbf z\|^3<\infty$, and $\hat\varphi\xrightarrow{p}\varphi^\star$ by Theorem~\ref{thm:asymp}. For the conditional fluctuation of $\nabla^2\bar\ell_L^*(\hat\varphi)$, the variance of an average of $L$ i.i.d.\ draws is $L^{-1}$ times the variance of one draw, which is at most its second moment, so
\[
\E^*\big\|\nabla^2\bar\ell_L^*(\hat\varphi)-\nabla^2\bar\ell_L(\hat\varphi)\big\|_F^2\le L^{-1}\,\mathbb P_L\|\nabla^2f_k(\hat\varphi)\|_F^2 .
\]
By the second-order envelope bound in \eqref{eq:boot-env} and $\|\cdot\|_F\le\sqrt{q_{\Gs}}\,\|\cdot\|$, $\|\nabla^2f_k(\hat\varphi)\|_F^2\le C(1+\|\mathbf z_k\|)^4$. Writing $(1+\|\mathbf z_k\|)^4\le\max_{k'\le L}(1+\|\mathbf z_{k'}\|)^2\cdot(1+\|\mathbf z_k\|)^2$,
\[
L^{-1}\,\mathbb P_L\|\nabla^2f_k(\hat\varphi)\|_F^2\le CL^{-1}\mathbb P_L(1+\|\mathbf z_k\|)^4\le C\,\frac{\max_{k'\le L}(1+\|\mathbf z_{k'}\|)^2}{L}\,\mathbb P_L(1+\|\mathbf z_k\|)^2=o_P(1),
\]
because the first factor is $o_P(1)$ by \eqref{eq:boot-max} and the second converges to $\E(1+\|\mathbf z\|)^2<\infty$ by the law of large numbers. By Chebyshev's inequality, $\nabla^2\bar\ell_L^*(\hat\varphi)-\nabla^2\bar\ell_L(\hat\varphi)=o_{P^*}(1)$, and therefore $\nabla^2\bar\ell_L^*(\hat\varphi)\to H$ in conditional probability.

Along the segment, fix $k$ and $\varphi$ with $\|\varphi-\hat\varphi\|\le1$. By the mean value inequality along the segment from $\hat\varphi$ to $\varphi$ and the third-order envelope bound in \eqref{eq:boot-env},
\[
\|\nabla^2f_k(\varphi)-\nabla^2f_k(\hat\varphi)\|\le\sup_{t\in[0,1]}\big\|\nabla^3f_k\big(\hat\varphi+t(\varphi-\hat\varphi)\big)\big\|\,\|\varphi-\hat\varphi\|\le C(1+\|\mathbf z_k\|)^3\,\|\varphi-\hat\varphi\| .
\]
Averaging over the resample and using the triangle inequality,
\[
\|\nabla^2\bar\ell_L^*(\varphi)-\nabla^2\bar\ell_L^*(\hat\varphi)\|\le\mathbb P_L^*\|\nabla^2f_k(\varphi)-\nabla^2f_k(\hat\varphi)\|\le C\,\mathbb P_L^*(1+\|\mathbf z_k\|)^3\,\|\varphi-\hat\varphi\| .
\]
The factor $\mathbb P_L^*(1+\|\mathbf z_k\|)^3$ is conditionally tight: its conditional mean is $\mathbb P_L(1+\|\mathbf z_k\|)^3\xrightarrow{p}\E(1+\|\mathbf z\|)^3<\infty$, which uses $\E\|\mathbf z\|^3<\infty$, and by the conditional Markov inequality $P^*\{\mathbb P_L^*(1+\|\mathbf z_k\|)^3>m\}\le\mathbb P_L(1+\|\mathbf z_k\|)^3/m$ for every $m>0$. In Case~1, every point $\hat\varphi+t(\hat\varphi^*-\hat\varphi)$, $t\in[0,1]$, is within distance $\|\hat\varphi^*-\hat\varphi\|\le\|S^*\|/(c\sqrt L)$ of $\hat\varphi$ by \eqref{eq:boot-refit}, and $\|S^*\|=O_{P^*}(1)$ by \eqref{eq:boot-Sclt}. Hence
\[
\|\bar H^*-\nabla^2\bar\ell_L^*(\hat\varphi)\|\le\int_0^1\big\|\nabla^2\bar\ell_L^*\big(\hat\varphi+t(\hat\varphi^*-\hat\varphi)\big)-\nabla^2\bar\ell_L^*(\hat\varphi)\big\|\,dt\le C\,\mathbb P_L^*(1+\|\mathbf z_k\|)^3\,\frac{\|S^*\|}{c\sqrt L}=O_{P^*}(L^{-1/2}).
\]
Combining the two parts, $\bar H^*\to H$ in conditional probability.

We can now solve for the refit error. In Case~1 the whole segment lies in the ball $\{\|\varphi-\hat\varphi\|\le1\}$, so $\bar H^*\succeq cI$ by \eqref{eq:boot-curv}; it is invertible with $\|\bar H^{*-1}\|\le c^{-1}$, and the score equation gives $\sqrt L(\hat\varphi^*-\hat\varphi)=-\bar H^{*-1}S^*$. Since $\bar H^{*-1}-H^{-1}=\bar H^{*-1}(H-\bar H^*)H^{-1}$,
\[
\big\|\sqrt L(\hat\varphi^*-\hat\varphi)+H^{-1}S^*\big\|=\big\|(\bar H^{*-1}-H^{-1})S^*\big\|\le c^{-1}\|H^{-1}\|\,\|\bar H^*-H\|\,\|S^*\|=o_{P^*}(1)\cdot O_{P^*}(1)=o_{P^*}(1).
\]
Hence $\sqrt L(\hat\varphi^*-\hat\varphi)=-H^{-1}S^*+o_{P^*}(1)$, and in particular it is $O_{P^*}(1)$. Since $\tau_L\to\infty$, $P^*\{\sqrt L\|\hat\varphi^*-\hat\varphi\|>\tau_L\}\to0$, so the truncation is inactive with conditional probability tending to one, and on that event $\Delta^*=\sqrt L(\hat\varphi^*-\hat\varphi)$. Because Case~1 also has conditional probability tending to one, \eqref{eq:boot-Sclt} gives
\[
\Delta^*=-H^{-1}S^*+o_{P^*}(1)\Rightarrow^*\mathcal N\big(0,H^{-1}HH^{-1}\big)=\mathcal N(0,H^{-1}).
\]

Both statements in \eqref{eq:boot-ab} therefore hold, and Lemma~\ref{lem:boot-ui} gives $\Cov^*(\Delta^*)\xrightarrow{p}H^{-1}$. For the Monte Carlo error, let $\hat C_B$ be the sample covariance of $B_{\rm boot}$ conditionally i.i.d.\ copies of $\Delta^*$. Each entry has conditional variance at most $C\,\E^*\|\Delta^*\|^4/B_{\rm boot}$, so
\[
\hat C_B-\Cov^*(\Delta^*)=O_P(B_{\rm boot}^{-1/2}).
\]
Finally, each copy of the truncated replicate equals $U\hat\varphi+U\Delta^*/\sqrt L$ for the corresponding copy of $\Delta^*$, hence $L\,\widehat V^{\,B}_{\tilde\psi}=U\hat C_BU^\top\xrightarrow{p}UH^{-1}U^\top=\Sigma_\infty$. \qed

\subsection{Model misspecification and clustered comparisons}
\label{app:misspec}

We consider two extensions of the inferential framework in Section~\ref{sec:uq}. The first
characterizes the consequences of model misspecification for
simultaneous inference and Pareto certification. The second extends
our results to dependent comparisons arising from multiple evaluations
of the same prompt.

\paragraph{Inference under model misspecification.}
The competing methods in Section~\ref{sec:est} may be misspecified
when the data-generating process exhibits cross-objective interactions
or prompt-dependent abilities. For a working model $m$, let
$\tilde\psi_m^\circ=\argmin_{\tilde\psi_m}\E[\ell_m(\tilde\psi_m)]$
denote its pseudo-true parameter, where $\ell_m$ is the
per-comparison loss. Under analogous identification, moment, and
regularity conditions, standard $M$-estimation arguments yield
\[
\sqrt L(\hat{\tilde\psi}_m-\tilde\psi_m^\circ)
\Rightarrow
\mathcal N(0,\Sigma_m^\circ),
\qquad
\Sigma_m^\circ=H_m^\dagger\Omega_m H_m^\dagger,
\]
where $H_m$ and $\Omega_m$ are the expected Hessian and the
score covariance evaluated at $\tilde\psi_m^\circ$, respectively,
with the identifying constraints imposed. The information equality
generally fails under misspecification. The truncated nonparametric
bootstrap continues to estimate the sandwich covariance under the
corresponding conditions of Proposition~\ref{prop:boot}.

An important consequence is that the resulting confidence intervals
are asymptotically calibrated for the model-implied gaps
$d_s^\circ=d_s(\tilde\psi_m^\circ)$, which may differ from the
population gaps $d_s^\star$. Indeed, fix a prompt and suppose that
$\delta=|d_s^\circ-d_s^\star|>0$ for some coordinate $s$.
Let $h_s$ denote the half-width of the corresponding confidence
interval. Since $\hat d_s\xrightarrow{p}d_s^\circ$ and
$h_s\xrightarrow{p}0$, we have
\[
\begin{aligned}
P\big\{d_s^\star\in[\hat d_s-h_s,\hat d_s+h_s]\big\}
&\leq
P\big\{|\hat d_s-d_s^\circ|\geq\delta/2\big\}
+P\big\{h_s\geq\delta/2\big\}
\longrightarrow 0.
\end{aligned}
\]
Consequently, a fixed bias in a single coordinate suffices for the
simultaneous coverage probability of the entire family to converge
to zero.

Pareto certification exhibits a more nuanced behavior because
frontier membership depends on the signs of the score differences.
If all population and limiting gaps are nonzero and
$\operatorname{sign}(d_s^\circ)=\operatorname{sign}(d_s^\star)$
for every $s$, then the certification procedure consistently
recovers the population Pareto frontier even when simultaneous
coverage fails. Conversely, misspecification that induces an
incorrect dominance relation can lead to false certifications
with probability approaching one.

To illustrate, consider two models and two objectives, with
$p_1$ and $p_2$ denoting the respective win probabilities of
model $A$ against model $B$ at a single prompt. Under random
presentation order, the Scalar baseline assigns the same limiting
gap $p_1+p_2-1$ to both objectives. When $(p_1,p_2)=(0.9,0.8)$,
the true gaps $(0.8,0.6)$ and the limiting gaps $(0.7,0.7)$
imply the same dominance relation despite the estimation bias.
When $(p_1,p_2)=(0.9,0.4)$, however, the true gaps $(0.8,-0.2)$
imply that both models are Pareto-optimal, whereas the limiting
gaps $(0.3,0.3)$ incorrectly imply that $A$ dominates $B$.
This distinction helps explain the different coverage and
certification behaviors observed in Section~\ref{sec:exp-uqres}.

\paragraph{Inference with clustered comparisons.}
In LLM evaluation datasets such as UltraFeedback, multiple
comparisons associated with the same prompt share model responses
and evaluation outcomes, inducing within-prompt dependence.
We extend our inferential framework by treating each prompt as
an independent sampling unit.

Suppose that the data consist of $G$ i.i.d.\ prompt clusters
of uniformly bounded size, allowing arbitrary dependence within
each cluster. Let $L_g$ denote the number of comparisons in
cluster $g$, with $L=\sum_{g=1}^G L_g$ and
$\bar L=\E L_g\in(0,\infty)$. In the free coordinates of
Appendix~\ref{app:boot}, define the cluster-level loss
\[
f_g^{\rm cl}(\varphi)=\sum_{k\in g}f_k(\varphi).
\]
Minimizing the average cluster loss yields the same estimator
as minimizing \eqref{eq:cmle}. Assume that each comparison
satisfies the conditional model \eqref{eq:model} given the
cluster design, so that
$\E[\nabla f_g^{\rm cl}(\varphi^\star)]=0$.
Define
\[
H_{\rm cl}=\E\nabla^2 f_g^{\rm cl}(\varphi^\star),
\qquad
\Omega_{\rm cl}=\Var\big(\nabla f_g^{\rm cl}(\varphi^\star)\big),
\qquad
\Sigma_{\rm cl}=H_{\rm cl}^{-1}\Omega_{\rm cl}H_{\rm cl}^{-1}.
\]
The matrix $\Omega_{\rm cl}$ incorporates all within-prompt
covariances between comparison scores, including those induced
by shared model responses. Consequently, the information
equality need not hold even when each individual comparison
model is correctly specified.

Under the corresponding identification and moment conditions
of Assumption~\ref{ass:design}, with $H_{\rm cl}\succ0$, the
argument of Theorem~\ref{thm:asymp} applied to the cluster-level
loss yields
\[
\sqrt G(\hat\varphi-\varphi^\star)
=
-H_{\rm cl}^{-1}\frac{1}{\sqrt G}
\sum_{g=1}^G\nabla f_g^{\rm cl}(\varphi^\star)
+o_P(1)
\Rightarrow\mathcal N(0,\Sigma_{\rm cl}).
\]
Since $L/G\xrightarrow{p}\bar L$, Slutsky's theorem gives
\[
\sqrt L(\hat{\tilde\psi}-\tilde\psi^\star)
\Rightarrow
\mathcal N\big(0,\bar L\,U\Sigma_{\rm cl}U^\top\big).
\]
Thus, the conclusions of Corollary~\ref{cor:delta} and
Theorem~\ref{thm:maxt} continue to hold with
$\Sigma_\infty$ replaced by $\bar L\,U\Sigma_{\rm cl}U^\top$,
provided that the corresponding asymptotic gap variances are
positive. In particular, $\Omega_{\rm cl}\succ0$ ensures this
condition for every nonzero evaluation prompt. The resulting
simultaneous confidence intervals inherit the Pareto
certification guarantees of Section~\ref{sec:uq}.

To estimate the covariance, we resample $G$ prompts with
replacement and retain all comparisons associated with each
selected prompt. The proof of Proposition~\ref{prop:boot}
extends directly to the cluster-level loss by replacing $L$
with $G$, $f_k$ with $f_g^{\rm cl}$, and the information
matrix with the corresponding cluster-level Hessian and score
covariance. Uniformly bounded cluster sizes and
$\E\|\mathbf z\|^3<\infty$ ensure the cluster-level analogues
of the envelope bounds in \eqref{eq:boot-env}. Applying the
same truncation procedure with $\tau_G\to\infty$ and
$\tau_G\leq C\sqrt G$, and letting $B_{\rm boot}\to\infty$,
we obtain
\[
G\,\widehat V^{\,B}_{\tilde\psi}
\xrightarrow{p}U\Sigma_{\rm cl}U^\top,
\qquad
L\,\widehat V^{\,B}_{\tilde\psi}
\xrightarrow{p}\bar L\,U\Sigma_{\rm cl}U^\top.
\]
The empirical covariance of the prompt-level bootstrap refits
therefore incorporates the appropriate normalization
automatically, and no additional adjustment for the average
cluster size is required. A fixed cap $a>0$ on the unnormalized
bootstrap displacement corresponds to $\tau_G=a\sqrt G$ and
satisfies the stated truncation conditions.

We adopt this prompt-level bootstrap in the UltraFeedback
analysis of Appendix~\ref{app:uf-details}, grouping all
comparisons associated with the same prompt text into a
single cluster.

\subsection{Proof of Theorem~\ref{thm:maxt}}\label{app:maxt}
For a fixed $\mathbf z$, we first show that $V_{ss}=\mathbf d_s^\top\Sigma_\infty\mathbf d_s>0$ for every $s\in\mathcal S$ if and only if $\mathbf z\neq\mathbf 0$. Let $s=(A,A',i)$. In $d_{AA',i}=\bar\pi_{A,i}-\bar\pi_{A',i}$, the vector $\bm\beta_{A,i}$ enters $\bar\pi_{A,i}$ through $\pi_{AB,i}$ for every $B\neq A$, and it enters $\bar\pi_{A',i}$ only through $\pi_{A'A,i}$, because $A$ is one of the opponents of $A'$. By Proposition~\ref{prop:Wsens}, the derivative of $\pi_{AB,i}$ with respect to $\bm\beta_{A,i}$ is $\tfrac14C_{ii}(\eta_{AB})\mathbf z$, and that of $\pi_{A'A,i}$ is $-\tfrac14C_{ii}(\eta_{A'A})\mathbf z$, which is subtracted in $d_{AA',i}$. The $\bm\beta_{A,i}$-component of the gradient $\mathbf d_s$ is therefore
\[
\frac1{4(M-1)}\Big\{\sum_{B\neq A}C_{ii}(\eta_{AB})+C_{ii}(\eta_{A'A})\Big\}\,\mathbf z ,
\]
and $C_{ii}=1-\mu_i^2>0$ because every outcome in $\mathcal Y$ has positive probability. Hence $\mathbf d_s\neq\mathbf 0$ if $\mathbf z\neq\mathbf 0$. Moreover, $\mathbf d_s\in\Gs$: adding a common vector to $\bm\beta_{B,j}$ for all $B\in[M]$ leaves every win probability, and hence $d_{AA',i}$, unchanged, so $\mathbf d_s$ is orthogonal to all such directions, which span the orthogonal complement of $\Gs$. Since $\Sigma_\infty=U(U^\top\bar{\mathcal I}U)^{-1}U^\top$ is positive definite on $\Gs$ (Appendix~\ref{app:asymp}), $V_{ss}>0$. Conversely, if $\mathbf z=\mathbf 0$, then $\theta_j(A,B\mid\mathbf z)=0$ for every pair, every $j\in[p]$ and every $\tilde\psi$, so the law of $\mathbf Y$ is symmetric under $\mathbf y\mapsto-\mathbf y$ and every $\pi_{AB,i}$ equals $\tfrac12$. Then $d_{AA',i}$ is identically zero in $\tilde\psi$, so $\mathbf d_s=\mathbf 0$ and $V_{ss}=0$.

Suppose from now on that $\mathbf z\neq\mathbf 0$. By Theorem~\ref{thm:asymp} for $\widehat V_{\tilde\psi}^{\,F}$ and by Proposition~\ref{prop:boot} for $\widehat V_{\tilde\psi}^{\,B}$, $L\widehat V_{\tilde\psi}\xrightarrow{p}\Sigma_\infty$. We now derive the limit of the standardized differences. By Corollary~\ref{cor:delta},
\[
\sqrt L(\hat d_{\mathcal S}-d_{\mathcal S})\xrightarrow{d}\mathcal N(0,V),\qquad V=G_{\mathcal S}\Sigma_\infty G_{\mathcal S}^\top .
\]
The Jacobian $G_{\mathcal S}$ is a continuous function of $\tilde\psi$, because $\mathcal J$ is continuous, and $\hat{\tilde\psi}\xrightarrow{p}\tilde\psi^\star$ by Theorem~\ref{thm:asymp}, so the continuous mapping theorem gives $\hat G_{\mathcal S}\xrightarrow{p}G_{\mathcal S}$. Applying it again to $(G,\Sigma)\mapsto G\Sigma G^\top$,
\[
L\hat V_{\mathcal S}=\hat G_{\mathcal S}(L\widehat V_{\tilde\psi})\hat G_{\mathcal S}^\top\xrightarrow{p}G_{\mathcal S}\Sigma_\infty G_{\mathcal S}^\top=V .
\]
Let $\Gamma=\mathrm{diag}(\sqrt{V_{ss}})$ and $\hat\Gamma_{\mathcal S}=\mathrm{diag}(\se_s)=\mathrm{diag}(\sqrt{\hat V_{\mathcal S,ss}})$. The square root is continuous and $V_{ss}>0$, so $\sqrt L\,\hat\Gamma_{\mathcal S}\xrightarrow{p}\Gamma$, which is invertible; in particular every $\se_s$ is positive with probability tending to one. Hence
\[
\hat R_{\mathcal S}=\hat\Gamma_{\mathcal S}^{-1}\hat V_{\mathcal S}\hat\Gamma_{\mathcal S}^{-1}=(\sqrt L\,\hat\Gamma_{\mathcal S})^{-1}(L\hat V_{\mathcal S})(\sqrt L\,\hat\Gamma_{\mathcal S})^{-1}\xrightarrow{p}\Gamma^{-1}V\Gamma^{-1}=R ,
\]
and, writing the standardized vector as
\[
\Big(\frac{\hat d_s-d_s}{\se_s}\Big)_{s\in\mathcal S}=(\sqrt L\,\hat\Gamma_{\mathcal S})^{-1}\sqrt L(\hat d_{\mathcal S}-d_{\mathcal S}),
\]
Slutsky's theorem shows that it converges in distribution to $\Gamma^{-1}\mathcal N(0,V)=\mathcal N(0,R)$.

The map $x\mapsto\max_s|x_s|$ is continuous, so $\mathcal T_{\rm symm}\xrightarrow{d}\mathcal T^\infty_{\rm symm}=\max_s|Z_s|$ with $Z\sim\mathcal N(0,R)$. Let $F$ be the distribution function of $\mathcal T^\infty_{\rm symm}$ and $t_{\rm symm}$ its $(1-\alpha)$-quantile. Since $R$ has unit diagonal, each $Z_s$ is standard normal, and $P(\mathcal T^\infty_{\rm symm}=t)\le\sum_sP(|Z_s|=t)=0$ for every $t$, so $F$ is continuous and $F(t_{\rm symm})=1-\alpha$. Moreover $F$ is strictly increasing on $(0,\infty)$: for $0<a<b$, the set of points $x$ in the range of $R$ with $a<\max_s|x_s|<b$ is nonempty, by rescaling any nonzero point of the range, and relatively open, and $\mathcal N(0,R)$ has a positive density on the range of $R$. Hence $t_{\rm symm}$ is the unique solution of $F(t)=1-\alpha$.

We next show that the critical value is consistent. Conditionally on the data, the parametric bootstrap draws $\mathbf Z^{(b)}\sim\mathcal N(0,\hat R_{\mathcal S})$, and $\max_s|Z^{(b)}_s|$ has a distribution function $\hat F$ that depends on the data only through $\hat R_{\mathcal S}$. Writing $\mathbf Z^{(b)}=\hat R_{\mathcal S}^{1/2}\xi$ with $\xi\sim\mathcal N(0,I)$ and using the continuity of the matrix square root, $\hat R_{\mathcal S}\xrightarrow{p}R$ implies that the law of $\max_s|Z^{(b)}_s|$ converges weakly to that of $\mathcal T^\infty_{\rm symm}$, in probability, and since $F$ is continuous, $\hat F(t)\xrightarrow{p}F(t)$ for every $t$. Let $\hat F_B$ be the empirical distribution function of the $B_{\rm par}$ draws. The Dvoretzky--Kiefer--Wolfowitz inequality, applied conditionally on the data, gives $\sup_t|\hat F_B(t)-\hat F(t)|=O_P(B_{\rm par}^{-1/2})$, so $\hat F_B(t)\xrightarrow{p}F(t)$ for every $t$. Because $F$ is continuous and strictly increasing at $t_{\rm symm}$, the $(1-\alpha)$-quantile $\hat t_{\rm symm}$ of $\hat F_B$ converges in probability to $t_{\rm symm}$. Discarding the eigenvalues of $\hat R_{\mathcal S}$ below the numerical tolerance changes $\hat R_{\mathcal S}$ by at most that tolerance in operator norm, so the same argument applies as the tolerance tends to zero.

Finally, $\mathcal T_{\rm symm}\xrightarrow{d}\mathcal T^\infty_{\rm symm}$ and $\hat t_{\rm symm}\xrightarrow{p}t_{\rm symm}$ give $\mathcal T_{\rm symm}-\hat t_{\rm symm}\xrightarrow{d}\mathcal T^\infty_{\rm symm}-t_{\rm symm}$ by Slutsky's theorem, and since $F$ is continuous at $t_{\rm symm}$,
\[
P(\mathcal T_{\rm symm}\le\hat t_{\rm symm})\longrightarrow F(t_{\rm symm})=1-\alpha .
\]
The event $\{\mathcal T_{\rm symm}\le\hat t_{\rm symm}\}$ is exactly $\{|\hat d_s-d_s|\le\hat t_{\rm symm}\se_s\ \text{for all } s\in\mathcal S\}=\{d_{\mathcal S}\in C_{\rm symm,L}\}$, which proves the theorem. For $\mathcal S=\mathcal S_{\rm all}$, the matrix $V$, and hence $R$, is singular whenever $M\ge3$, since $d_{AA'',i}=d_{AA',i}+d_{A'A'',i}$ gives $\mathrm{rank}(V_{\mathcal S_{\rm all}})\le(M-1)p$; for Scalar the rank is further reduced. The argument uses only $V_{ss}>0$, never the invertibility of $R$, which is why the density of $\mathcal N(0,R)$ is taken on the range of $R$.

\subsection{Proof of Theorem~\ref{thm:pareto-valid}}
Take $\mathcal S=\mathcal S_{\rm all}$ and let
\[
\mathcal A_L=\{L_s\le d_s\le U_s\ \text{for every } s\in\mathcal S_{\rm all}\}=\{d_{\mathcal S}(\mathbf z)\in C_{\rm symm,L}(1-\alpha,\mathcal S_{\rm all},\mathbf z)\}
\]
be the event that all intervals cover. By Theorem~\ref{thm:maxt}, $P(\mathcal A_L)\to1-\alpha$. We show that on $\mathcal A_L$ the lower bounds are valid for ordered pairs in both directions, and then that every certified label is correct.

\emph{Lower bounds in both directions.} On $\mathcal A_L$,
\begin{equation}\label{eq:cert-lower}
d_{AA',i}\ge L_{AA',i}\qquad\text{for all } A\neq A' \text{ and } i\in[p].
\end{equation}
For $A<A'$ this is the left inequality in the definition of $\mathcal A_L$. For $A>A'$ the stored triple is $(A',A,i)$, and $\mathcal A_L$ gives $d_{A'A,i}\le U_{A'A,i}$. Since $d_{AA',i}=-d_{A'A,i}$ and the reverse bound is defined by $L_{AA',i}=-U_{A'A,i}$, we get $d_{AA',i}\ge-U_{A'A,i}=L_{AA',i}$.

\emph{Certified dominated models.} Let $A\in\widehat{\mathcal F}(\mathbf z)$. By Definition~\ref{def:cert} there is $A'\neq A$ with $L_{A'A,i}>0$ for all $i\in[p]$. Applying \eqref{eq:cert-lower} to the ordered pair $(A',A)$,
\[
\bar\pi_{A',i}(\mathbf z)-\bar\pi_{A,i}(\mathbf z)=d_{A'A,i}\ge L_{A'A,i}>0\qquad\text{for all } i\in[p],
\]
so $A'$ is strictly better than $A$ on every objective. Hence $A$ is strictly dominated, and in particular $A\in\mathcal F^\star(\mathbf z)$.

\emph{Certified non-dominated models.} Let $A\in\widehat{\mathcal P}(\mathbf z)$ and fix any $A'\neq A$. By Definition~\ref{def:cert} there is an objective $i$, which may depend on $A'$, with $L_{AA',i}>0$. By \eqref{eq:cert-lower}, $d_{AA',i}\ge L_{AA',i}>0$, that is, $\bar\pi_{A,i}(\mathbf z)>\bar\pi_{A',i}(\mathbf z)$. For $A'$ to dominate $A$ we would need $\bar\pi_{A',i}(\mathbf z)\ge\bar\pi_{A,i}(\mathbf z)$ on every objective, and this fails on objective $i$. Since $A'$ was arbitrary, no model dominates $A$, in the weak or in the strict sense, so $A\in\mathcal P^\star(\mathbf z)$.

\emph{Conclusion.} Both arguments use only \eqref{eq:cert-lower}, which holds on the single event $\mathcal A_L$ for all pairs and objectives at once. On $\mathcal A_L$ all certified labels are therefore correct simultaneously, whatever their number, and
\[
\liminf_{L\to\infty}P\big\{\widehat{\mathcal P}(\mathbf z)\subseteq\mathcal P^\star(\mathbf z)\ \text{and every } A\in\widehat{\mathcal F}(\mathbf z)\ \text{is strictly dominated}\big\}\ge\lim_{L\to\infty}P(\mathcal A_L)=1-\alpha .
\]
The bound is an inequality because the labels can all be correct even when some interval misses its target. \qed

\subsection{Proof of Proposition~\ref{prop:cert-consistent}}\label{app:cert-consistent}
\emph{Convergence of the bounds.} The proof of Theorem~\ref{thm:maxt} shows that $\hat t_{\rm symm}\xrightarrow{p}t_{\rm symm}<\infty$ and $\sqrt L\,\se_s\xrightarrow{p}\sqrt{V_{ss}}$ for every $s\in\mathcal S_{\rm all}$. Hence the half-width of each interval satisfies
\[
\hat t_{\rm symm}\se_s=L^{-1/2}\,\hat t_{\rm symm}\,(\sqrt L\,\se_s)=O_P(L^{-1/2}).
\]
Corollary~\ref{cor:delta} gives $\hat d_s\xrightarrow{p}d_s$, so $L_s=\hat d_s-\hat t_{\rm symm}\se_s\xrightarrow{p}d_s$ and $U_s=\hat d_s+\hat t_{\rm symm}\se_s\xrightarrow{p}d_s$.

\emph{Signs of the bounds.} Let $\delta=\min_{s\in\mathcal S_{\rm all}}|d_s|$, which is positive because $\mathcal S_{\rm all}$ is finite and no $d_s$ is zero, and let
\[
\mathcal B_L=\big\{|L_s-d_s|<\delta\ \text{and}\ |U_s-d_s|<\delta\ \text{for every } s\in\mathcal S_{\rm all}\big\}.
\]
By the union bound over the finite set $\mathcal S_{\rm all}$ and the previous step,
\[
P(\mathcal B_L^c)\le\sum_{s\in\mathcal S_{\rm all}}\big[P\{|L_s-d_s|\ge\delta\}+P\{|U_s-d_s|\ge\delta\}\big]\longrightarrow0 .
\]
On $\mathcal B_L$, $d_s>0$ implies $L_s>d_s-\delta\ge0$, and $d_s<0$ implies $U_s<d_s+\delta\le0$. In terms of ordered pairs, on $\mathcal B_L$,
\begin{equation}\label{eq:cert-sign}
d_{AA',i}>0\ \Longrightarrow\ L_{AA',i}>0\qquad\text{for all } A\neq A' \text{ and } i\in[p].
\end{equation}
For $A<A'$ this is the first implication. For $A>A'$, $d_{AA',i}>0$ means $d_{A'A,i}<0$, so $U_{A'A,i}<0$ by the second implication and $L_{AA',i}=-U_{A'A,i}>0$.

\emph{Every model is certified.} We work on $\mathcal B_L$. Let $A\in\mathcal P^\star(\mathbf z)$ and fix any $A'\neq A$. If $d_{AA',i}\le0$ held for all $i$, then, since no difference is zero, $d_{A'A,i}>0$ for all $i$ and $A'$ would dominate $A$, a contradiction. So $d_{AA',i}>0$ for some $i$, and $L_{AA',i}>0$ by \eqref{eq:cert-sign}. Since $A'$ was arbitrary, $A\in\widehat{\mathcal P}(\mathbf z)$. Now let $A\in\mathcal F^\star(\mathbf z)$. Some $A'\neq A$ dominates $A$, so $d_{A'A,i}\ge0$ for all $i$, and since no difference is zero, $d_{A'A,i}>0$ for all $i$. By \eqref{eq:cert-sign}, $L_{A'A,i}>0$ for all $i$, so $A\in\widehat{\mathcal F}(\mathbf z)$. Thus $\mathcal P^\star(\mathbf z)\subseteq\widehat{\mathcal P}(\mathbf z)$ and $\mathcal F^\star(\mathbf z)\subseteq\widehat{\mathcal F}(\mathbf z)$ on $\mathcal B_L$.

\emph{Equality of the sets.} The sets $\mathcal P^\star(\mathbf z)$ and $\mathcal F^\star(\mathbf z)$ partition $[M]$, and $\widehat{\mathcal P}(\mathbf z)$ and $\widehat{\mathcal F}(\mathbf z)$ are disjoint (Section~\ref{sec:cert}). If some $A\in\widehat{\mathcal P}(\mathbf z)$ were not in $\mathcal P^\star(\mathbf z)$, then $A\in\mathcal F^\star(\mathbf z)\subseteq\widehat{\mathcal F}(\mathbf z)$, which contradicts disjointness. Hence $\widehat{\mathcal P}(\mathbf z)=\mathcal P^\star(\mathbf z)$ on $\mathcal B_L$, and in the same way $\widehat{\mathcal F}(\mathbf z)=\mathcal F^\star(\mathbf z)$. Therefore
\[
P\big\{\widehat{\mathcal P}(\mathbf z)=\mathcal P^\star(\mathbf z)\ \text{and}\ \widehat{\mathcal F}(\mathbf z)=\mathcal F^\star(\mathbf z)\big\}\ge P(\mathcal B_L)\longrightarrow1 .
\]
On $\mathcal B_L$ no model is unresolved, so for every $\varepsilon>0$ the probability that the unresolved fraction exceeds $\varepsilon$ is at most $P(\mathcal B_L^c)\to0$, which is the last claim. \qed

\subsection{Rank confidence sets}\label{app:rank}
The rectangles of Section~\ref{sec:maxt} also give simultaneous confidence sets for the rank of every model on every objective. Let $C_L=C_{\rm symm,L}(1-\alpha,\mathcal S,\mathbf z)$ with coordinates $[L_s,U_s]$. For a coordinate $(A,A',i)$ with $A>A'$, use the reflected interval $[-U_{A'A,i},-L_{A'A,i}]$ for $d_{AA',i}=-d_{A'A,i}$, and write $C_{AA',i}$ for the interval of $d_{AA',i}$ in either case. Define
\[
N^+_{A,i}=\{A'\ne A: C_{AA',i}\subset(0,\infty)\},\quad
N^-_{A,i}=\{A'\ne A: C_{AA',i}\subset(-\infty,0)\},
\]
\[
\mathcal R_{L,A,i}(\mathbf z)=\{|N^-_{A,i}|+1,\dots,M-|N^+_{A,i}|\}.
\]
\begin{theorem}[Rank confidence sets]\label{thm:rank}
Under the conditions of Theorem~\ref{thm:maxt}, with $\mathcal S=\mathcal S_i$ (resp.\ $\mathcal S_{\rm all}$), $\liminf_LP\{\bigcap_{A}\{{\rm rank}_{A,i}(\mathbf z)\in\mathcal R_{L,A,i}\}\}\ge1-\alpha$ for each $i$ (resp.\ simultaneously over all $(A,i)$).
\end{theorem}
\emph{Proof.} Let $\mathcal A_L=\{L_s\le d_s\le U_s\ \text{for every } s\in\mathcal S\}$ be the coverage event for the family $\mathcal S$ at hand, as in the proof of Theorem~\ref{thm:pareto-valid}; $P(\mathcal A_L)\to1-\alpha$ by Theorem~\ref{thm:maxt}. Reflected intervals are valid on $\mathcal A_L$ because $d_{A'A,i}=-d_{AA',i}$. On $\mathcal A_L$, if $A'\in N^+_{A,i}$ then $d_{AA',i}>0$, i.e.\ $\bar\pi_{A,i}>\bar\pi_{A',i}$; if $A'\in N^-_{A,i}$ then $\bar\pi_{A',i}>\bar\pi_{A,i}$. The true rank (rank 1 = largest, with a fixed ordering convention for equal scores) satisfies
\[
1+\#\{A':\bar\pi_{A',i}>\bar\pi_{A,i}\}\le\mathrm{rank}_{A,i}\le M-\#\{A':\bar\pi_{A',i}<\bar\pi_{A,i}\}.
\]
Since $N^-\subseteq\{A':\bar\pi_{A'}>\bar\pi_A\}$ and $N^+\subseteq\{A':\bar\pi_{A'}<\bar\pi_A\}$, we get $|N^-_{A,i}|+1\le\mathrm{rank}_{A,i}\le M-|N^+_{A,i}|$, i.e.\ $\mathrm{rank}_{A,i}\in\mathcal R_{L,A,i}$ for all $(A,i)$ simultaneously. With $\mathcal S=\mathcal S_i$ this is per objective; with $\mathcal S_{\rm all}$ it is over all $(A,i)$. No further union bound is needed because a single rectangle controls everything. \qed

\section{Experimental details}\label{app:exp}
This appendix specifies the four methods and how they are computed, defines the evaluation metrics, lists the settings of the simulation experiments together with the protocols that need more than a table, and describes the UltraFeedback analysis.

\subsection{Methods and computation}\label{app:exp-conv}
Throughout, there are $M$ models, $p$ objectives and $d$ prompt features; indices are fixed as: model $A,B,A'\in[M]$, objective $i,j\in[p]$, training/validation record $k$, evaluation prompt $q\in[Q]$, Monte Carlo replication $\rho\in[R]$, bootstrap draw $b$, method $m$. Here $n$ is the total number of generated records, $\tau$ the training ratio, $\mathcal D_{\rm tr}$ the training set and $L=|\mathcal D_{\rm tr}|$ the number of training comparisons of Section~\ref{sec:est}. The pair list is $\mathsf{PAIRS}=\{(A,A'):1\le A<A'\le M\}$, and $\mathcal S_{\rm all}=\{(A,A',i):(A,A')\in\mathsf{PAIRS},\,i\in[p]\}$ with $|\mathcal S_{\rm all}|=p\binom M2$, ordered pair-major (pair $1$ with objectives $1,\dots,p$, then pair $2$, \dots). The four candidate methods are
\[
m\in\mathcal M=\{\text{Prompt-MV},\text{Constant-MV},\text{Separate},\text{Scalar}\}.
\]
All fitted parameters are re-centered over models, $\sum_A(\cdot)_{A,\cdot}=0$, which is the gauge \eqref{eq:gauge}. The methods are summarized in \cref{tab:methods} and specified below. Experiments~1--3 split the generated records at random into training and validation sets; Experiments~4 and~5 fit on all records and evaluate inference at the prompts $\mathbf z_q$ against the known truth, so they need no validation set. Random numbers are fixed per replication, so within a replication all methods see the same data, splits, evaluation prompts and bootstrap resamples. Where error bars are shown, they are one Monte Carlo standard error, $\mathrm{SD}/\sqrt R$; the bands in \cref{fig:pred-n,fig:par-n} are the normal intervals $\bar E\pm\Phi^{-1}(1-\alpha_{\rm mc}/2)\,\mathrm{SD}/\sqrt R$.

\label{app:exp-methods}All four methods are instances of \eqref{eq:model}. They differ only in how $\theta_i(A,B\mid\mathbf z)$ is parameterized, whether $W$ is estimated, and whether the outcome vector is used as it is (\cref{tab:methods}). Each method is fitted by minimizing the negative log-likelihood of its own model over the training records, with the partition function computed exactly by enumerating the $2^p$ states. Given a fit, the pairwise win probability is $\pi^{(m)}_{AB,i}(\mathbf z)=\{1+\mu_i(\eta_{AB}(\mathbf z))\}/2$, the leaderboard is $\bar\pi_{A,i}(\mathbf z)=\frac1{M-1}\sum_{B\ne A}\pi^{(m)}_{AB,i}(\mathbf z)$, and the gradient of a score difference is $\mathbf d_{AA',i}=\mathbf g_{A,i}-\mathbf g_{A',i}$ with $\mathbf g_{A,i}=\frac1{2(M-1)}\sum_{B\ne A}D_{AB,\mathbf z}^\top\mathcal J(\eta_{AB})\mathbf e_i$ (Section~\ref{sec:delta}), where $D_{AB,\mathbf z}$ is the design map of the method. In the code these gradients are obtained by automatic differentiation of the exact enumeration, which gives the same values as the analytic expressions below.

Prompt-MV, the proposed model, has parameter $\tilde\psi=(\mathrm{vec}(\tilde\beta),w)\in\R^{Mpd+\binom p2}$, where $w$ stacks the strict lower triangle of the symmetric, zero-diagonal $W$, and $\theta_i=\tfrac12(\bm\beta_{A,i}-\bm\beta_{B,i})^\top\mathbf z$. Its loss is the CMLE objective \eqref{eq:cmle}.

Each baseline removes one of these ingredients. Constant-MV drops the prompt: $\theta_i(A,B)=\tfrac12(r_{A,i}-r_{B,i})$ with $r\in\R^{M\times p}$, so $\tilde\psi=(\mathrm{vec}(r),w)\in\R^{Mp+\binom p2}$ and the design map
\[
D_{AB}=\begin{pmatrix}\tfrac12(\mathbf e_A-\mathbf e_B)^\top\!\otimes I_p & 0\\ 0& I_{\binom p2}\end{pmatrix}
\]
does not depend on $\mathbf z$; its gradients are therefore the same at every evaluation prompt. Separate sets $W=0$ and keeps prompt-dependent abilities, written $S\in\R^{M\times p\times d}$, so $\tilde\psi=\mathrm{vec}(S)\in\R^{Mpd}$. By Lemma~\ref{lem:independent} its likelihood factorizes over objectives, the loss is the sum of $p$ logistic losses $-\sum_k\sum_i\ln\sigma(2y_{k,i}\theta_{k,i})$ with $\theta_{k,i}=\tfrac12(S_{A_k,i}-S_{B_k,i})^\top\mathbf z_k$, and $\pi^{(m)}_{AB,i}(\mathbf z)=\sigma(\Delta_{AB,i})$ with $\Delta_{AB,i}=(S_{A,i}-S_{B,i})^\top\mathbf z$. Its gradient $\nabla_{\tilde\psi}\bar\pi_{A,i}=\frac1{M-1}\sum_{B\ne A}\sigma'(\Delta_{AB,i})\,\tilde z_{AB,i}$, with $\sigma'=\sigma(1-\sigma)$ and $\tilde z_{AB,i}$ as in Section~\ref{sec:est}, is the $W=0$ case of Proposition~\ref{prop:Wsens}.

Scalar collapses the outcome to the label $\ell_k=1$ if $\sum_iy_{k,i}>0$ and $\ell_k=-1$ otherwise, and fits the $p=1$ model to it, with $\theta_k=\tfrac12(S_{A_k}-S_{B_k})^\top\mathbf z_k$, $S\in\R^{M\times d}$, and loss $-\sum_k\ln\sigma(2\ell_k\theta_k)$. For even $p$, a record with $\sum_iy_{k,i}=0$ therefore counts as a loss for $A_k$, in the point fit and in the bootstrap refits alike. Because the simulations list the two models of a pair in random order, this rule amounts to breaking ties by a fair coin and favors neither model; in the UltraFeedback analysis $p=5$ is odd and no such tie occurs. The single fitted probability $\sigma(\Delta_{AB})$, $\Delta_{AB}=(S_A-S_B)^\top\mathbf z$, is copied to all $p$ objectives, so the gradient $\nabla_{\tilde\psi}\bar\pi_{A,i}=\frac1{M-1}\sum_{B\ne A}\sigma'(\Delta_{AB})\,(\mathbf e_A-\mathbf e_B)\otimes\mathbf z$ is the same for every $i$. The differences $d_{AA',i}$ then coincide across objectives and $\hat V_{\mathcal S}$ is rank-deficient, which the eigendecomposition described below handles.

\label{app:exp-setting}Each method is fitted by minimizing its loss with the optimizer settings of \cref{tab:setting}, which are shared by all methods and experiments. The win probabilities $\pi^{(m)}_{AB,i}(\mathbf z;\hat{\tilde\psi}_m)$, the leaderboard $\hat{\bar\pi}^{(m)}(\mathbf z)$, the score differences $\hat d_{\mathcal S}(\mathbf z)$ and the Jacobian $\hat G_{\mathcal S}(\mathbf z)$, whose rows are $\mathbf d_s(\mathbf z)^\top$, then follow from the fit as described above. The true quantities $\pi^\star_{AB,i}(\mathbf z)$, $\bar\pi^\star(\mathbf z)$ and $d^\star_{\mathcal S}(\mathbf z)$ are the same maps for Prompt-MV evaluated at $\tilde\psi^\star$ by exact enumeration of $\mathcal Y=\{-1,1\}^p$.

\begin{table}[htbp]
\centering\small
\begin{tabular}{ll}
\toprule
Item & Value\\
\midrule
Optimizer & L-BFGS, learning rate $1$, strong-Wolfe line search\\
L-BFGS settings & max\_iter $=100$ per step, at most $2$ steps, history size $10$\\
Stopping tolerances & tolerance\_grad $=10^{-4}$, tolerance\_change $=10^{-9}$; stop early if $\|\nabla\|<10^{-4}$\\
Objective & total loss divided by number of training records $L$\\
Precision & float64 during fitting\\
Initialization & $r,\tilde\beta,S\sim\mathcal N(0,0.2^2)$ i.i.d.; $W_{\rm raw}\sim\mathcal N(0,0.1^2)$\\
Gauge & zero-sum over models, re-applied at every evaluation\\
\bottomrule
\end{tabular}
\caption{Optimization settings shared by all methods and experiments.}\label{tab:setting}
\end{table}

\label{app:exp-cov}For inference, the finite-sample parameter covariance of every method $m$ is estimated by the nonparametric bootstrap. Specifically, $B_{\rm boot}$ bootstrap samples of the training records are drawn with replacement and the corresponding models are refitted, which gives $\hat{\tilde\psi}_m^{*1},\dots,\hat{\tilde\psi}_m^{*B_{\rm boot}}$. Every refit is finite because L-BFGS stops after a bounded number of iterations (\cref{tab:setting}). Each refit is then truncated as in Section~\ref{sec:delta} at the fixed level $\|\hat{\tilde\psi}_m^{*b}-\hat{\tilde\psi}_m\|\le100$, i.e.\ $\tau_L=100\sqrt L$, and we write $\hat{\tilde\psi}_{m,\tau}^{*b}$ for the truncated replicate of method $m$; as in that section, the subscript $\tau$ marks truncation and is unrelated to the training ratio. We compute
\[
\widehat V_{\tilde\psi_m}
=\mathrm{Cov}\left(\hat{\tilde\psi}_{m,\tau}^{*1},\dots,\hat{\tilde\psi}_{m,\tau}^{*B_{\rm boot}}\right),
\]
using the sample covariance ($\mathrm{ddof}=1$), followed by symmetrization. The delta method then gives
\[
\hat V_{\mathcal S}(\mathbf z)
=\hat G_{\mathcal S}(\mathbf z)\widehat V_{\tilde\psi_m}\hat G_{\mathcal S}(\mathbf z)^\top,
\]
where the Jacobian $\hat G_{\mathcal S}(\mathbf z)$ is evaluated at the full-data estimate $\hat{\tilde\psi}_m$, not at the bootstrap replicates. For the baselines this bootstrap estimates the sandwich covariance around the pseudo-true value (Appendix~\ref{app:misspec}). In the simulations no refit exceeds the truncation level, so the truncated and untruncated covariances coincide.

\label{app:exp-iface}From $\hat V_{\mathcal S}(\mathbf z)$, the critical value of Section~\ref{sec:maxt} is computed as follows. Given an estimated covariance $V$ of the differences, let $\se=\sqrt{\mathrm{diag}(V)_+}$, where $(\cdot)_+$ removes small negative values caused by rounding, and $\hat R=\hat\Gamma^{-1}V\hat\Gamma^{-1}$ with $\hat\Gamma=\mathrm{diag}(\se)$. An entry with $\se\le10^{-12}$ is replaced by $1$ in $\hat\Gamma$. The corresponding row and column of $V$ are then numerically zero, so the coordinate never attains the maximum below and receives a zero-width interval, as stated in Section~\ref{sec:maxt}. Because $\hat R$ can be singular, we draw from $\mathcal N(0,\hat R)$ through its eigendecomposition $\hat R=\sum_j\lambda_j\mathbf v_j\mathbf v_j^\top$, keeping the eigenvalues $\lambda_j>10^{-10}$: $\mathbf Z^{(b)}=\sum_{j:\lambda_j>10^{-10}}\sqrt{\lambda_j}\,\xi^{(b)}_j\mathbf v_j$ with $\xi^{(b)}\sim\mathcal N(0,I)$, $b=1,\dots,B_{\rm par}$. The critical value $\hat t$ is the empirical $(1-\alpha)$-quantile of $\max_s|Z^{(b)}_s|$, and the intervals are $\hat d_s\pm\hat t\,\se_s$.

\subsection{Evaluation metrics}\label{app:exp-metrics}
We now define the criteria used in Section~\ref{sec:exp}.
\paragraph{Prediction metrics.}
For a validation record $k\in\mathcal D_{\rm val}$ with $(A_k,B_k,\mathbf z_k)$, write
\[
\boldsymbol\pi^\star_k=\big(\pi^\star_{A_kB_k,i}(\mathbf z_k)\big)_{i\in[p]},\qquad
\hat{\boldsymbol\pi}_{k,m}=\big(\pi^{(m)}_{A_kB_k,i}(\mathbf z_k;\hat{\tilde\psi}_m)\big)_{i\in[p]}.
\]
The errors used in all prediction experiments are, with $n_{\rm val}=|\mathcal D_{\rm val}|$,
\begin{align*}
e_{k,m}&=\tfrac1{\sqrt p}\|\hat{\boldsymbol\pi}_{k,m}-\boldsymbol\pi^\star_k\|_2,\qquad
E^{\rm marg}_m=\frac1{n_{\rm val}}\sum_{k\in\mathcal D_{\rm val}}e_{k,m},\\
E^{\bar\pi}_m&=\Big(\frac1{QMp}\sum_{q=1}^Q\sum_{A=1}^M\sum_{i=1}^p\big(\hat{\bar\pi}_{q,A,i}-\bar\pi^\star_{q,A,i}\big)^2\Big)^{1/2},\quad
\hat{\bar\pi}_q=\hat{\bar\pi}^{(m)}(\mathbf z_q),\ \bar\pi^\star_q=\bar\pi^\star(\mathbf z_q).
\end{align*}
In Experiment~2 the marginal error is reported without the normalization by $\sqrt p$. The joint error compares the full outcome distributions,
\[
E^{\rm joint}_m=\frac1{n_{\rm val}}\sum_{k\in\mathcal D_{\rm val}}\sum_{\mathbf y\in\{-1,1\}^p}P^\star(\mathbf y\mid A_k,B_k,\mathbf z_k)\,\ln\frac{P^\star(\mathbf y\mid A_k,B_k,\mathbf z_k)}{\hat P_m(\mathbf y\mid A_k,B_k,\mathbf z_k)},
\]
with both sums evaluated exactly. For Prompt-MV and Constant-MV, $\hat P_m$ is the fitted law \eqref{eq:model}. For Separate it is the product $\prod_i\sigma(y_i\hat\Delta_{AB,i})$ of its marginals, which is its own independence model. For Scalar we use, by convention, the product $\prod_i\sigma(y_i\hat\Delta_{AB})$, consistent with copying its single win probability to every objective.
Over replications $\rho=1,\dots,R$, the mean is $\bar E=R^{-1}\sum_\rho E_\rho$, the Monte Carlo standard error is $\mathrm{se}_E=\mathrm{SD}(\{E_\rho\})/\sqrt R$, and the interval is $\bar E\pm z_{1-\alpha_{\rm mc}/2}\mathrm{se}_E$ with $z_{1-\alpha_{\rm mc}/2}=\Phi^{-1}(1-\alpha_{\rm mc}/2)$, $\alpha_{\rm mc}=0.05$.

\paragraph{Parameter-estimation metrics.}
We compare latent scores in the common gauge. For each method let $\hat r^{(m)}_{A,i}(\mathbf z)$ be its fitted ability: $\hat{\bm\beta}_{A,i}^\top\mathbf z$ (Prompt-MV), $\hat r_{A,i}$ (Constant-MV), $\hat S_{A,i}^\top\mathbf z$ (Separate), $\hat S_A^\top\mathbf z$ for every $i$ (Scalar); and $r^\star_{A,i}(\mathbf z)=\bm\beta^{\star\top}_{A,i}\mathbf z$. With $\hat W_m$ the fitted interaction matrix ($\hat W_m\equiv0$ for Separate and Scalar),
\[
E^{r}_{m}=\frac1{|\mathcal Z_{\rm eval}|}\sum_{\mathbf z\in\mathcal Z_{\rm eval}}\big\|\hat r^{(m)}(\mathbf z)-r^\star(\mathbf z)\big\|_2,\qquad
E^{W}_m=\|\hat W_m-W^\star\|_2 ,
\]
where $\hat r^{(m)}(\mathbf z),r^\star(\mathbf z)\in\R^{M\times p}$ collect the abilities, $\|\cdot\|_2$ applied to a matrix is the Euclidean norm of its vectorized entries (not the spectral norm), and $\mathcal Z_{\rm eval}$ consists of $500$ prompts drawn once from $\mathcal N(0,I_d)$ and shared by all methods and replications.
For Separate, $\hat S_{A,i}^\top\mathbf z$ estimates a \emph{marginal} log-odds score, which differs from the conditional baseline $r^\star$ when $W^\star\neq0$; its $E^r$ therefore has a bias floor. For Separate and Scalar, $E^W=\|W^\star\|_2$ does not depend on $n$.

\paragraph{Notation for the uncertainty evaluation.}
Write $\mathcal S=\mathcal S_{\rm all}$. For method $m$, replication $\rho$ and prompt $\mathbf z_q$, the inputs are $\hat d_s=\hat d_s(\mathbf z_q)$ and $d^\star_s=d^\star_s(\mathbf z_q)$ for $s=(A,A',i)\in\mathcal S$, the standard error $\se_s$ (the square root of $\hat V_{\mathcal S,ss}(\mathbf z_q)$, set to $0$ if $\le10^{-12}$), the critical value $\hat t=\hat t_{\rm symm}(\alpha,\mathbf z_q)$, and
\[
L_s=\hat d_s-\hat t\,\se_s,\qquad U_s=\hat d_s+\hat t\,\se_s,\qquad
\mathrm{cov}_s=\I\{L_s\le d_s^\star\le U_s\}.
\]
Write $\mathbb E_{\rho,q}$ for the average over all $R\cdot Q$ pairs $(\rho,q)$, and $\overline{\mathbb E}_{\rho,q}$ for the average that ignores undefined ($\mathrm{NaN}$) entries. Reverse-direction bounds are $L_{A'A,i}=-U_{AA',i}$, $U_{A'A,i}=-L_{AA',i}$.

\paragraph{Interval and accuracy metrics.}
\begin{align*}
\text{Joint coverage}&=\mathbb E_{\rho,q}\Big[\prod_{s\in\mathcal S}\mathrm{cov}_s\Big],\\
\text{Elementary coverage}&=\mathbb E_{\rho,q}\Big[\frac1{|\mathcal S|}\sum_{s\in\mathcal S}\mathrm{cov}_s\Big],\\
\text{Pair-joint coverage}&=\mathbb E_{\rho,q}\Big[\frac1{\binom M2}\sum_{(A,A')\in\mathsf{PAIRS}}\prod_{i=1}^p\mathrm{cov}_{(A,A',i)}\Big],\\
\text{Global joint coverage}&=\frac1Q\sum_{q}\Big(\frac1R\sum_\rho\prod_{s\in\mathcal S}\mathrm{cov}_s\Big),\\
\text{Avg CI width}&=\mathbb E_{\rho,q}\Big[\frac1{|\mathcal S|}\sum_s(U_s-L_s)\Big],\quad
\text{Avg SE}=\mathbb E_{\rho,q}\Big[\frac1{|\mathcal S|}\sum_s\se_s\Big],\\
\text{Avg critical}&=\mathbb E_{\rho,q}[\hat t],\\
\text{Bias}&=\mathbb E_{\rho,q}\Big[\frac1{|\mathcal S|}\sum_s(\hat d_s-d_s^\star)\Big],\quad
\text{RMSE}=\mathbb E_{\rho,q}\Big[\Big(\frac1{|\mathcal S|}\sum_s(\hat d_s-d_s^\star)^2\Big)^{1/2}\Big].
\end{align*}
(The coverage in the main figures is the joint coverage, which is the quantity guaranteed by Theorem~\ref{thm:maxt}.) Let $\mathrm{res}_s=\I\{0\notin[L_s,U_s]\}$ (resolved) and $\mathrm{nz}_s=\I\{|d_s^\star|>\epsilon_{\rm sign}\}$, $\epsilon_{\rm sign}=10^{-12}$. Then
\begin{align*}
\text{Resolved rate}&=\mathbb E_{\rho,q}\Big[\frac1{|\mathcal S|}\sum_s\mathrm{res}_s\Big],\\
\text{Sign accuracy}&=\overline{\mathbb E}_{\rho,q}\Bigg[\frac{\sum_s\mathrm{res}_s\mathrm{nz}_s\,\I\{\mathrm{sign}(\hat d_s)=\mathrm{sign}(d_s^\star)\}}{\sum_s\mathrm{res}_s\mathrm{nz}_s}\Bigg]\quad(\mathrm{NaN\ if\ denominator}=0).
\end{align*}

\paragraph{Rank-coverage metric.}
Let $\mathrm{rank}^\star_{A,i}(\mathbf z)\in[M]$ be the true rank of $A$ on objective $i$ (rank $1$ = largest $\bar\pi^\star_{\cdot,i}(\mathbf z)$). With the reflected bounds above, $N^+_{A,i}=\{A'\ne A:L_{AA',i}>0\}$, $N^-_{A,i}=\{A'\ne A:U_{AA',i}<0\}$ and $\mathcal R_{A,i}=\{|N^-_{A,i}|+1,\dots,M-|N^+_{A,i}|\}$ as in Appendix~\ref{app:rank}. Then
\[
\text{Rank coverage}=\mathbb E_{\rho,q}\Big[\frac1{Mp}\sum_{A,i}\I\{\mathrm{rank}^\star_{A,i}\in\mathcal R_{A,i}\}\Big].
\]

\paragraph{Pareto certification metrics.}
For $\bar\pi^\star=\bar\pi^\star(\mathbf z_q)$ the true non-dominated set $\mathcal P^\star$ is that of Section~\ref{sec:targets}, and the true dominated set is $\mathcal F^\star=[M]\setminus\mathcal P^\star$. The certified sets of Definition~\ref{def:cert} are
\begin{align*}
\widehat{\mathcal P}&=\{A:\forall A'\ne A,\ \exists i,\ L_{AA',i}>0\},\\
\widehat{\mathcal F}&=\{A:\exists A'\ne A,\ L_{A'A,i}>0\ \forall i\}.
\end{align*}
\begin{align*}
\text{Cert.\ validity}&=\mathbb E_{\rho,q}\big[\I\{\widehat{\mathcal P}\subseteq\mathcal P^\star\ \wedge\ \widehat{\mathcal F}\subseteq\mathcal F^\star\}\big],\\
\text{Pareto precision}&=\overline{\mathbb E}_{\rho,q}\Big[\tfrac{|\widehat{\mathcal P}\cap\mathcal P^\star|}{|\widehat{\mathcal P}|}\Big]\ (\mathrm{NaN\ if}\ \widehat{\mathcal P}=\emptyset),\quad
\text{Pareto recall}=\mathbb E_{\rho,q}\Big[\tfrac{|\widehat{\mathcal P}\cap\mathcal P^\star|}{|\mathcal P^\star|}\Big],\\
\text{Dominated precision}&=\overline{\mathbb E}_{\rho,q}\Big[\tfrac{|\widehat{\mathcal F}\cap\mathcal F^\star|}{|\widehat{\mathcal F}|}\Big],\quad
\text{Dominated recall}=\overline{\mathbb E}_{\rho,q}\Big[\tfrac{|\widehat{\mathcal F}\cap\mathcal F^\star|}{|\mathcal F^\star|}\Big]\ (\mathrm{NaN\ if}\ \mathcal F^\star=\emptyset),\\
\text{Unresolved rate}&=\mathbb E_{\rho,q}\Big[\tfrac1M\big|[M]\setminus(\widehat{\mathcal P}\cup\widehat{\mathcal F})\big|\Big].
\end{align*}

\subsection{Simulation settings and protocols}\label{app:exp-settings}
\Cref{tab:exp-overview} lists the five simulation experiments of Section~\ref{sec:exp} in the order in which they are discussed, with the factor that is varied, the settings that are held fixed, and the corresponding figures. Experiments 1--3 concern point estimation and prediction (Section~\ref{sec:exp-point}), Experiment~4 the inferential guarantees (Section~\ref{sec:exp-uq}), and Experiment~5 Pareto identification under controlled difficulty (Section~\ref{sec:exp-scen}). Settings not listed are those of Section~\ref{sec:exp-dgp}.
\begin{table}[htbp]
\centering\small
\begin{tabular}{p{0.5cm}p{3.0cm}p{3.6cm}p{4.4cm}p{2.6cm}}
\toprule
Exp. & Question & Varied factor & Fixed settings & Pseudocode; figures\\
\midrule
1 & How do errors scale with $p$ and $M$? & $p\in\{2,4,6,8,10\}$, $M\in\{10,30,50\}$ & $n=\max\{6000,40(Mp+p^2)\}$, $d=5$, $\tau=0.8$, $R=100$, $\omega=2$ & \cref{fig:pM}\\
2 & Are $\beta$ and $W$ recovered? & $n\in\{2000,4000,8000,$ $16000,32000\}$ & $M=10$, $p=4$, $d=5$, $\omega=2$, $\tau=0.8$ for prediction and $\tau=1$ for $E^r,E^W$, $R=100$, $\alpha_{\rm mc}=0.05$ & \cref{fig:pred-n,fig:par-n}\\
3 & Does ignoring $W$ hurt prediction? & $\omega\in\{0,0.1,0.5,1,2,4,$ $10,50,100,500\}$ & $M=10$, $p=4$, $d=8$, $n=20000$, $\tau=0.8$, $Q=50$, $R=100$ & \cref{fig:wrange}\\
4 & Are the intervals and certificates valid? & $n\in\{1,2,4,8,16\}\times10^4$ & $M=15$, $p=4$, $d=8$, $\omega=1$, $\tau=1$, $Q=20$ (redrawn per replication), $R=50$, $B_{\rm boot}=400$, $B_{\rm par}=5000$, $\alpha=0.05$ & \cref{alg:mc}; \cref{fig:uq-n}\\
5 & When does certification help? & $(s,\nu)\in\{(0.85,0.5),$ $(0.95,0.08),$ $(0.99,0.05)\}$; $n\in\{1,2,4,8,16\}\times10^4$ in \cref{fig:frac-n} & five true Pareto points; in \cref{fig:pareto-combos}: $M=30$, $p=2$, $d=8$, $w^\star_{12}=0.5$, $n=1.2\times10^5$, $\tau=0.99$, $B_{\rm boot}=400$, $B_{\rm par}=5000$, $\alpha=0.05$, one run; in \cref{fig:frac-n}: $M=25$, $p=2$, $d=8$, $\omega=2$, $\tau=0.99$, $Q=20$, $R=10$, same $B_{\rm boot}$, $B_{\rm par}$ and $\alpha$ & \cref{fig:intro-cert,fig:pareto-combos}\\
\bottomrule
\end{tabular}
\caption{Overview and numerical settings of the simulation experiments.}
\label{tab:exp-overview}
\end{table}

\label{app:exp-algs}Experiments~1--3 are standard Monte Carlo loops whose settings are given in \cref{tab:exp-overview}, and Experiment~5 consists of single runs on constructed examples and of the averaged simulation in \cref{fig:frac-n}, both described below. Experiment~4 nests a bootstrap inside each replication, and \cref{alg:mc} makes explicit which quantities are shared across methods and where the Jacobian is evaluated. It uses the bootstrap covariance of Appendix~\ref{app:exp-cov} and the critical value of Appendix~\ref{app:exp-iface}.

\begin{algorithm}[htbp]
\caption{Simultaneous coverage: outer Monte Carlo with an inner bootstrap, for one sample size $n$}\label{alg:mc}
\begin{algorithmic}[1]
\Require methods $\mathcal M$, sample size $n$, replications $R$, bootstrap size $B_{\rm boot}$, Gaussian draws $B_{\rm par}$, level $\alpha$, number of evaluation prompts $Q$
\For{$\rho=1,\dots,R$} \Comment{the data depend only on $(n,\rho)$}
  \State generate $\mathcal D$ with $n$ records as in Section~\ref{sec:exp-dgp}; \quad $\mathcal D_{\rm tr}\gets\mathcal D$ \ ($\tau=1$); \quad draw $\mathbf z_1,\dots,\mathbf z_Q\overset{iid}\sim\mathcal N(0,I_d)$
  \State compute $\bar\pi^\star(\mathbf z_q)$, $d^\star_{\mathcal S}(\mathbf z_q)$, $\mathrm{rank}^\star_q$ and $\mathcal P^\star_q$ for all $q$
  \For{each method $m\in\mathcal M$}
    \State fit $m$ on $\mathcal D_{\rm tr}$ to obtain $\hat{\tilde\psi}_m$; \ compute $\hat{\bar\pi}^{(m)}(\mathbf z_q)$ and $\hat d_{\mathcal S}(\mathbf z_q)$ for all $q$
    \For{$b=1,\dots,B_{\rm boot}$} \Comment{inner bootstrap for $\widehat V_{\tilde\psi_m}$}
      \State resample $\mathcal D^{*b}_{\rm tr}$ from $\mathcal D_{\rm tr}$ with replacement, $|\mathcal D^{*b}_{\rm tr}|=L$ (same resampling indices for every method)
      \State refit $m$ on $\mathcal D^{*b}_{\rm tr}$ to obtain $\hat{\tilde\psi}_m^{*b}$ and truncate it to $\hat{\tilde\psi}_{m,\tau}^{*b}$ (Appendix~\ref{app:exp-cov})
    \EndFor
    \State $\widehat V_{\tilde\psi_m}\gets\mathrm{Cov}\big(\{\hat{\tilde\psi}_{m,\tau}^{*b}\}_{b}\big)$, symmetrized
    \For{$q=1,\dots,Q$}
      \State $\hat G_{\mathcal S}(\mathbf z_q)\gets$ Jacobian at the full-data estimate $\hat{\tilde\psi}_m$; \quad $\hat V_{\mathcal S}(\mathbf z_q)\gets\hat G_{\mathcal S}\widehat V_{\tilde\psi_m}\hat G_{\mathcal S}^\top$, symmetrized
      \State $(\hat t_q,\se_q)\gets$ max-$t$ critical value and standard errors from $\hat V_{\mathcal S}(\mathbf z_q)$ with $B_{\rm par}$ draws (Appendix~\ref{app:exp-iface})
      \State $\se_q\gets\se_q\cdot\I\{\se_q>10^{-12}\}$; \quad $L_q\gets\hat d_{\mathcal S}(\mathbf z_q)-\hat t_q\se_q$, \ $U_q\gets\hat d_{\mathcal S}(\mathbf z_q)+\hat t_q\se_q$
      \State compute the metrics of Appendix~\ref{app:exp-metrics} for $(m,\rho,q)$
    \EndFor
  \EndFor
\EndFor
\State \textbf{Aggregate:} for every $m$, average each metric over $(\rho,q)$, ignoring NaN where specified.
\end{algorithmic}
\end{algorithm}

\begin{figure}[htbp]
    \centering
    \includegraphics[width=1\linewidth]{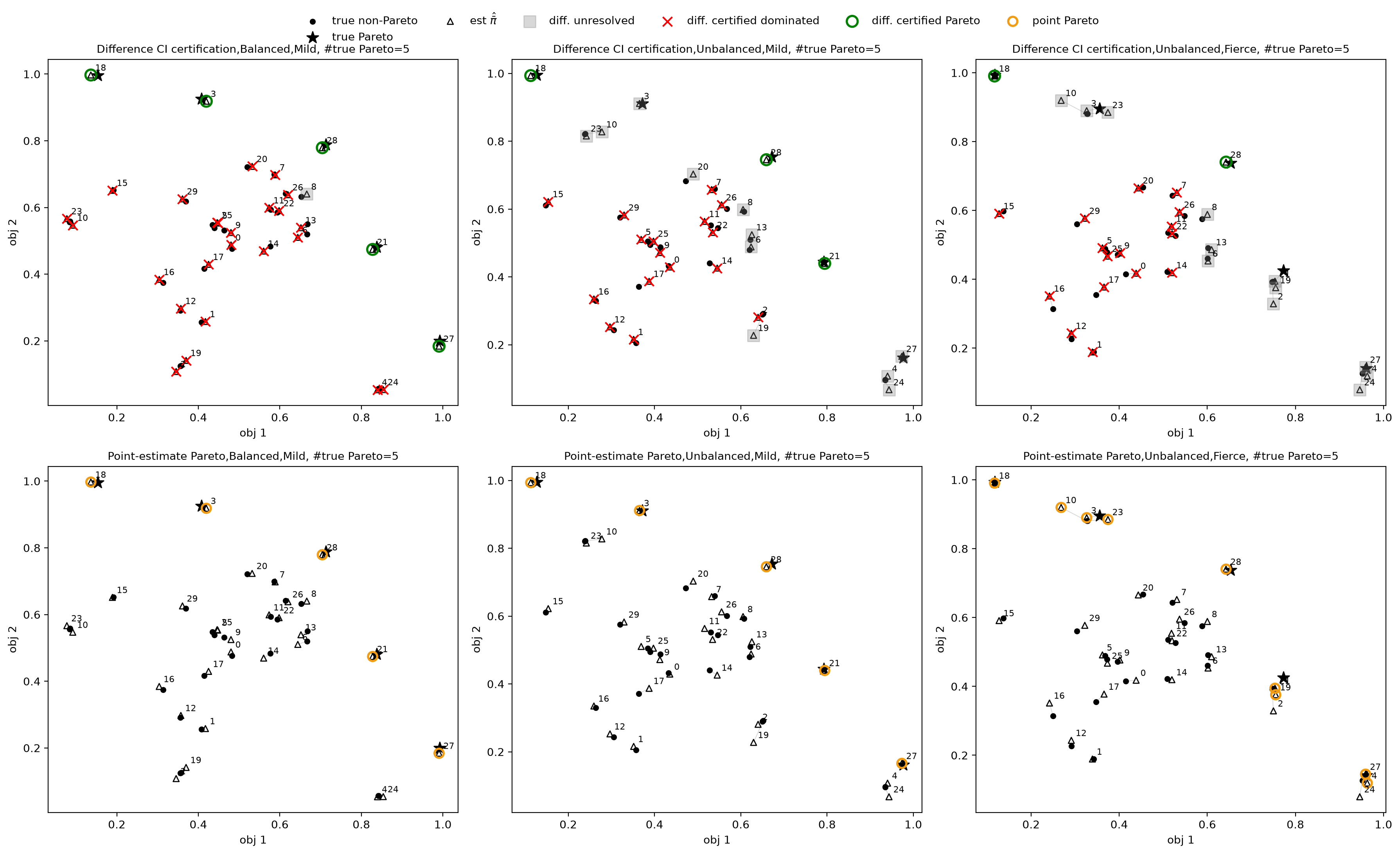}
    \caption{Pareto identification in three scenarios (columns: balanced data with mild competition; imbalanced data with mild competition; imbalanced data with fierce competition; five true Pareto points in each) by two rules (rows: score-difference certification, point estimate). Point estimation is reliable only in the easy first column and over-claims Pareto membership in the third; difference certification does not over-claim and returns ``unresolved'' when evidence is insufficient (columns 2--3).}
    \label{fig:pareto-combos}
\end{figure}

Experiment~5 uses the controlled scenarios behind the figures of the Introduction.\phantomsection\label{app:intro-demo} \Cref{fig:pareto-combos} compares, on simulated data with five true Pareto points, two ways of deciding Pareto membership: our score-difference certification, which labels each model as certified non-dominated, certified dominated, or unresolved (top row), and reading the Pareto frontier directly off the point estimate of $\bar\pi$ (``point estimation'', bottom row). The three columns vary the two factors that make the problem hard, namely the \emph{competition strength} (how large the gap is between the competitors and the true Pareto points: ``mild'' competition means a large gap and ``fierce'' competition a small one) and the \emph{balance} of the data (how evenly the battles are spread over the models).
\begin{itemize}[leftmargin=1.5em,itemsep=1pt]
\item \emph{Column 1: large gap (mild competition), fairly balanced battle counts} ($s=0.85$, $\nu=0.5$). The competitors are clearly dominated and no model is rarely compared, so both point estimation and difference certification identify the Pareto points accurately.
\item \emph{Column 2: mild competition, low and imbalanced data for the competitors} ($s=0.95$, $\nu=0.08$). The gap is smaller than in Column~1 but larger than in Column~3, and the competitors are rarely compared, so uncertainty is high. Point estimation still captures all Pareto points by luck of a favourable point estimate, whereas difference certification accounts for the uncertainty and classifies some true Pareto points as ``unresolved''. This is the price of its guarantee, and no true Pareto point is certified dominated, so all of them stay among the candidates.
\item \emph{Column 3: small gap (fierce competition) and imbalanced data} ($s=0.99$, $\nu=0.05$). Now the point estimate itself is inaccurate. Direct point estimation over-estimates some dominated models as Pareto points, while difference certification classifies them as unresolved, thereby avoiding the error caused by over-estimation.
\end{itemize}
The third column is the panel shown in \cref{fig:combos-simple} of the Introduction. The dependence on the sample size is shown in \cref{fig:frac-n}, which comes from a different simulation. There the data follow the mechanism of Section~\ref{sec:exp-dgp} with $M=25$, $p=2$, $d=8$, $\omega=2$ and uniform sampling of the pairs, $99\%$ of the records are used for fitting, and the shares are averaged over $R=10$ replications and $Q=20$ evaluation prompts drawn from $\mathcal N(0,I_d)$. The averaged unresolved share falls from roughly $38\%$ at $n=10^4$ to roughly $20\%$ at $n=1.6\times10^5$ and the certified non-dominated share rises from about $2\%$ to about $10\%$, with the certified dominated share growing as well. The three scenarios of \cref{fig:pareto-combos} are constructed as follows. There are $M=30$ models, $p=2$ objectives and $d=8$ features, the interaction is $w^\star_{12}=0.5$, and the sensitivities are fixed by hand so that five models are Pareto-optimal at the evaluation prompt $\mathbf z=(1,\dots,1)^\top$. Six competitors are built as weakened copies of three of these five models, two copies each: the sensitivities of a competitor are those of the model it copies, multiplied by a factor drawn uniformly from $[s-0.0005,s+0.0005]$, after which all sensitivities are centered. The closer $s$ is to one, the smaller the gap between a competitor and the Pareto point it copies. The balance of the data is controlled by a sampling weight $\nu$: the two models of a comparison are drawn without replacement with weight $\nu$ for the six competitors and weight one for all other models, which replaces the uniform pair distribution of Section~\ref{sec:exp-dgp}, and are listed in random order. The three columns of \cref{fig:pareto-combos} use the values of $(s,\nu)$ given above, so both factors change from the first column to the second. For each scenario we generate one data set of $n=1.2\times10^5$ records, fit Prompt-MV on $99\%$ of them, compute the point frontier $\mathrm{PF}(\hat{\bar\pi})$ and the certified labels, and compare them with the truth. The covariance is computed from $B_{\rm boot}=400$ bootstrap refits and the critical value from $B_{\rm par}=5000$ Gaussian draws.
Across the three columns, certification never labels a dominated model as Pareto. The results are discussed in Section~\ref{sec:exp-scen}.

\subsection{UltraFeedback: preprocessing, example prompt, metrics and protocol}\label{app:uf-details}
\paragraph{Dataset and pairwise outcomes.}
UltraFeedback~\citep{cui2023ultrafeedback} is a large-scale fine-grained preference dataset with about $64$k prompts collected from diverse sources (e.g., UltraChat, ShareGPT, Evol-Instruct, TruthfulQA, FLAN). Each prompt is answered by four completions, sampled from a pool of $M=17$ LLMs, and each completion is rated by GPT-4 on four aspects, instruction-following, truthfulness, honesty, and helpfulness, with an integer score from $1$ to $5$ per aspect. We add a fifth, operational objective, \emph{conciseness}, measured by the response length in tokens: the \emph{shorter} response is regarded as the winner. We use the training split of the release ($63{,}967$ prompts) and exclude one malformed record. For each prompt, the four completions form $\binom{4}{2}=6$ model pairs $(A,B)$. For each pair and each quality aspect $i\le4$, we set $y_i=+1$ if $A$ receives the higher rating and $y_i=-1$ if $B$ does. For conciseness, we count the tokens of each response with the \texttt{cl100k\_base} tokenizer of \texttt{tiktoken}\footnote{\url{https://github.com/openai/tiktoken}} and set $y_5=+1$ if $A$'s response is strictly shorter and $y_5=-1$ if it is strictly longer. A tie, either equal ratings on a quality aspect or equal token counts, cannot be encoded in $\{-1,1\}^p$, so every pair with a tie on any of the five objectives is removed. Ties in token count are very rare, so almost all removed pairs are ties in the integer ratings. About $150$k comparisons remain, and a prompt contributes up to six comparisons, in general fewer.

\paragraph{Prompt features.}
The feature map $\phi(\cdot)$ is built in four steps. Each prompt text is first embedded with the pretrained sentence encoder \texttt{BAAI/bge-small-en-v1.5}~\citep{xiao2024cpack}, through the \texttt{sentence-transformers} library~\citep{reimers2019sentence}, which gives a unit-norm $384$-dimensional vector. The embeddings of the \emph{distinct} prompts are then centred, and a truncated singular value decomposition keeps the top $32$ components for the prediction experiment, which explain $43.7\%$ of the variance, and the top $12$ for the full-data analyses, which explain $26.8\%$; because the data are centred, this is principal component analysis, and the decomposition is fitted on distinct prompts so that prompts appearing in several records are not over-weighted. The decomposition and the standardisation use all prompts, including those later assigned to test sets; this is unsupervised preprocessing that uses no comparison outcome. Each component score is standardised to mean zero and unit variance, and finally a constant coordinate is appended. Hence $\mathbf z=\phi(\text{prompt})\in\R^{d}$ with $d=33$ for prediction and $d=13$ for the full-data analyses. The smaller $d$ is used where uncertainty matters: the number of ability parameters $Mpd$ grows linearly in $d$, so a coarser description of the prompt gives narrower simultaneous intervals, while the held-out metrics are essentially unchanged (Section~\ref{sec:uf-pred}). The constant coordinate carries a prompt-independent baseline ability $\beta_{A,i,d}$ for every model and objective, and the other $d-1$ coordinates carry the prompt-dependent part of $r_{A,i}(\mathbf z)=\bm\beta_{A,i}^\top\mathbf z$. By construction, the second-moment matrix of $\mathbf z$ over distinct prompts is the identity, so the covariate condition of Assumption~\ref{ass:design} holds on every edge that is observed with a non-degenerate set of prompts, and $\mathbf z$ is bounded, so condition (ii) holds.
\paragraph{Use of the data and dependence within prompts.}
The leaderboard, $\hat W$ and the Pareto certification are computed from the full data set, and only the prediction experiment splits the data into training and test sets. Comparisons from the same prompt share completions and are dependent (Appendix~\ref{app:misspec}). Both uses of the data respect this. The train/test split is done at the prompt level, and the bootstrap used for certification resamples prompts rather than comparisons: each of the $B_{\rm boot}=200$ resamples draws as many distinct prompts as the data contain, with replacement, keeps all comparisons of every drawn prompt and refits Prompt-MV. The refits $\hat{\tilde\psi}^{*b}$ are truncated at the same level as in the simulations, $\|\hat{\tilde\psi}^{*b}-\hat{\tilde\psi}\|\le100$ (that is, $\tau_G=100\sqrt G$ in Appendix~\ref{app:misspec}), and $\widehat V_{\tilde\psi}$ is the sample covariance of the truncated replicates $\hat{\tilde\psi}^{*b}_\tau$. Across the $200$ resamples the largest deviation $\|\hat{\tilde\psi}^{*b}-\hat{\tilde\psi}\|$ is $1.67$, so the cap is never reached and the truncated and untruncated covariances coincide. The number of comparisons therefore varies slightly from one resample to the next, and the standard errors reflect the dependence within a prompt. The max-$t$ critical value uses $B_{\rm par}=5000$ Gaussian draws, and all certificates are at level $\alpha=0.05$.

\begin{figure}[htbp]
    \centering
    \includegraphics[width=1\linewidth]{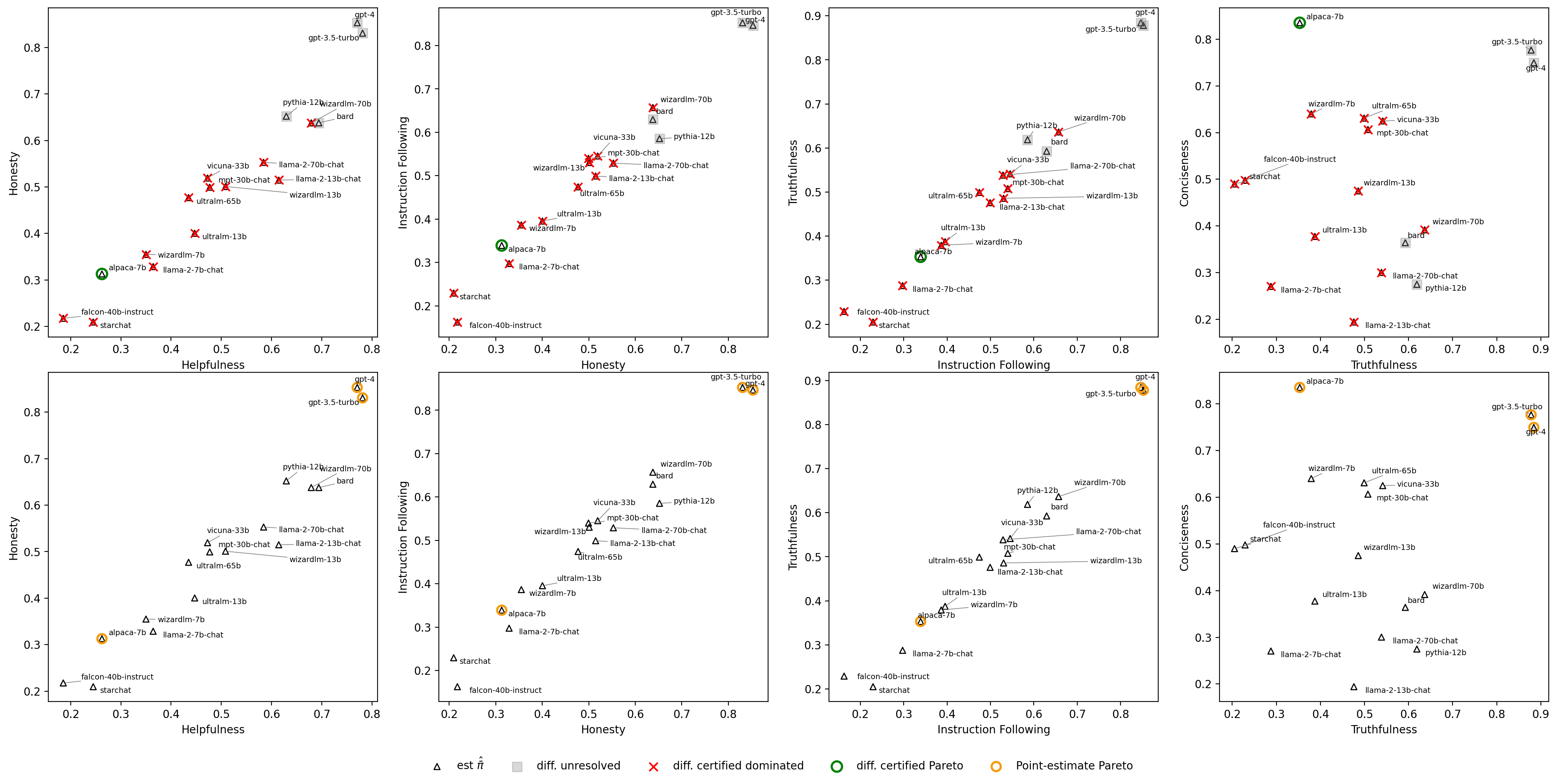}
    \caption{Pareto labels for the language prompt of \cref{tab:uf-prompts}. Layout and colors as in \cref{fig:uf-pareto}.}
    \label{fig:uf-pareto-lang}
\end{figure}

\begin{figure}[htbp]
    \centering
    \includegraphics[width=1\linewidth]{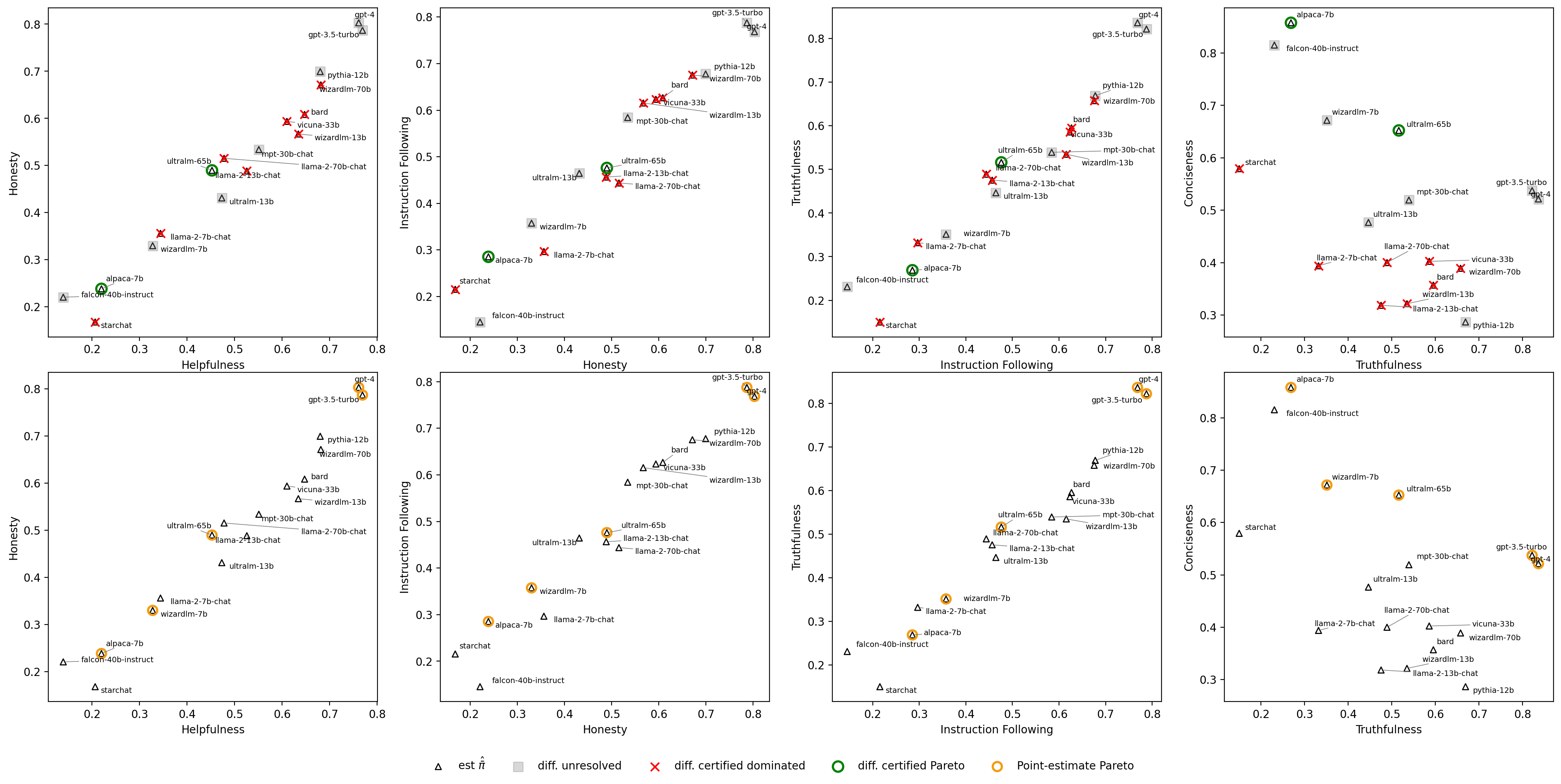}
    \caption{Pareto labels for the history-and-culture prompt of \cref{tab:uf-prompts}. Layout and colors as in \cref{fig:uf-pareto}.}
    \label{fig:uf-pareto-hist}
\end{figure}

\begin{figure}[htbp]
    \centering
    \includegraphics[width=1\linewidth]{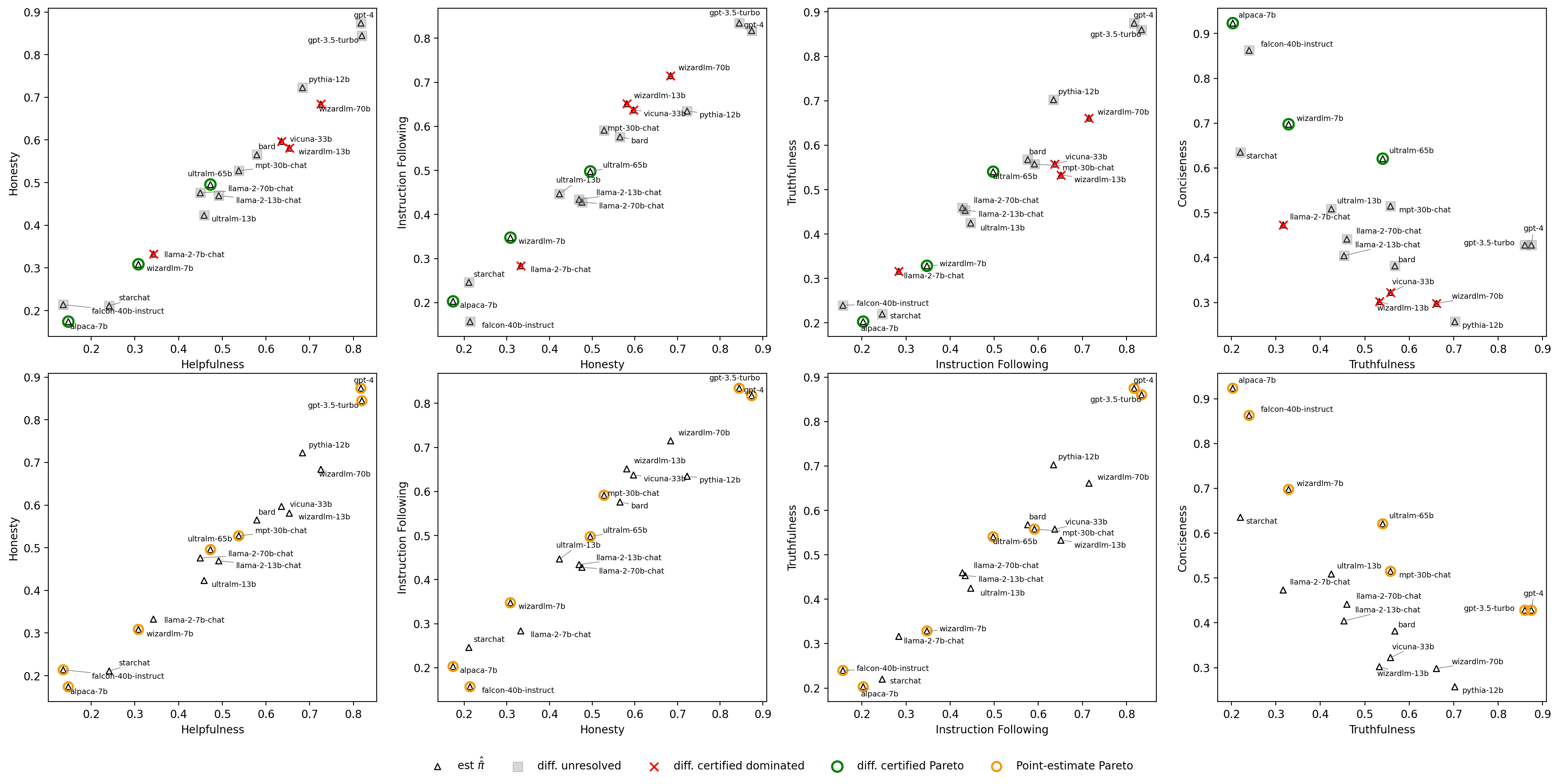}
    \caption{Pareto labels for the general-knowledge prompt of \cref{tab:uf-prompts}. Layout and colors as in \cref{fig:uf-pareto}.}
    \label{fig:uf-pareto-know}
\end{figure}

\begin{figure}[htbp]
    \centering
    \includegraphics[width=1\linewidth]{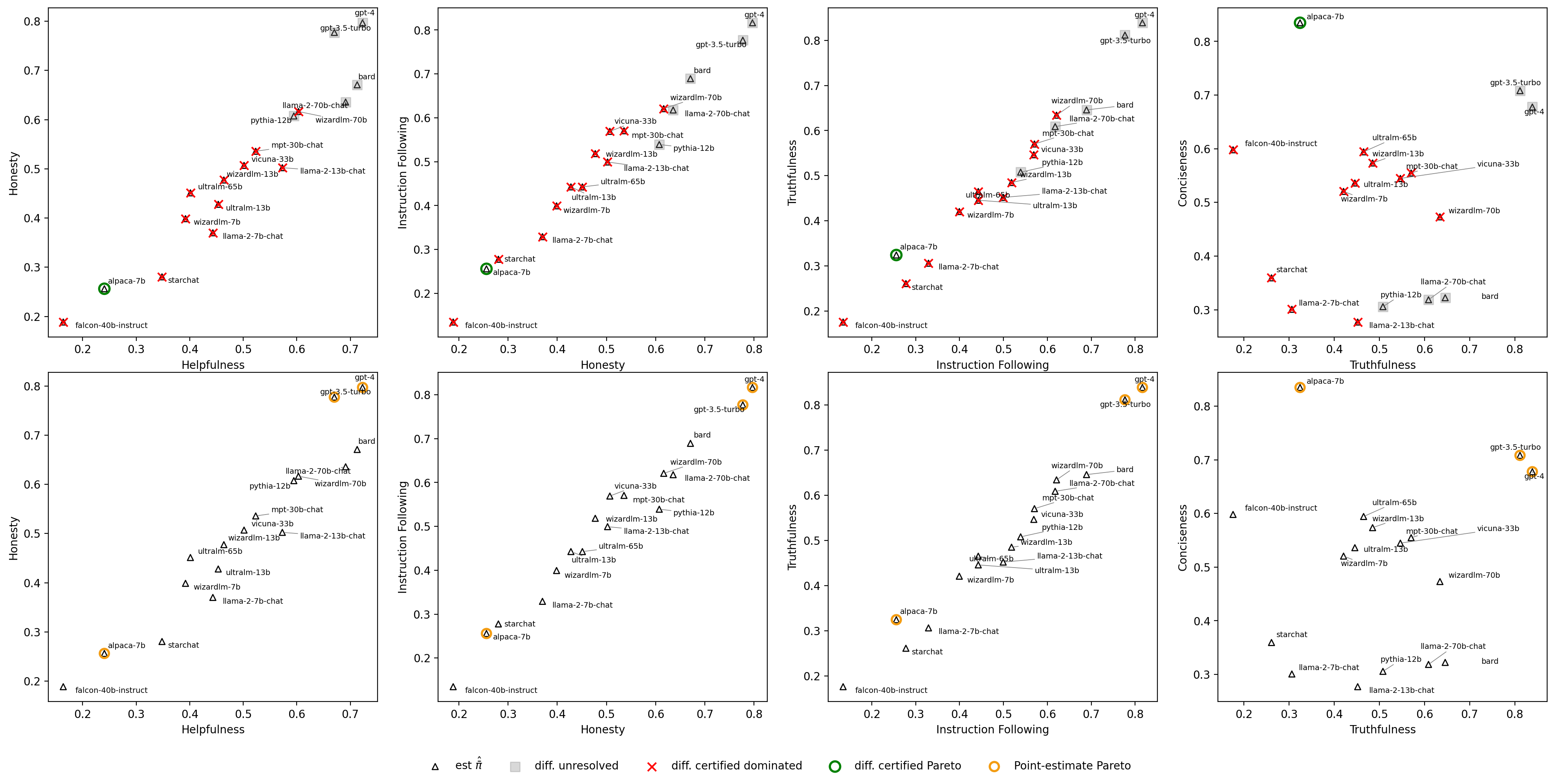}
    \caption{Pareto labels for the logical-reasoning prompt of \cref{tab:uf-prompts}. Layout and colors as in \cref{fig:uf-pareto}.}
    \label{fig:uf-pareto-logic}
\end{figure}

\paragraph{Evaluation prompts.}
The fitted model is evaluated at the five prompts of \cref{tab:uf-prompts}. The first, a travel-planning request, is the example prompt $\mathbf z_{\text{eval}}$ of \cref{fig:uf-lb,fig:uf-pareto}; the remaining four are used in \cref{fig:uf-pareto-lang,fig:uf-pareto-hist,fig:uf-pareto-know,fig:uf-pareto-logic}. All are taken from the data, they cover five different task types, and each is mapped to $\mathbf z$ by the feature map described above. We chose them to illustrate the output of the procedure; the guarantee of Theorem~\ref{thm:pareto-valid} is for a single prompt fixed in advance.

\begin{table}[htbp]
\centering\small
\begin{tabular}{p{2.3cm}p{13.6cm}}
\toprule
Type & Prompt text\\
\midrule
Travel planning ($\mathbf z_{\text{eval}}$) & \textit{We are planning a road trip from San Francisco to Seattle and back over 7 days. We will spend a day in Sacramento, a day in Bend, and 3 days in Seattle. Can you recommend interesting things to see/experience in those locations, as well as along the way? Our preference is leaning towards odd/obscure things and away from tourist staples.}\\
\addlinespace
Language & \textit{Detailed Instructions: Read the passage and find the corresponding pronoun for the given name. The word between ** ** is the target name. The pronoun should be one of `her', `him', `he', `she' and `his' with proper casing based on the position in the passage. Q: At age fifteen or sixteen she married Marco Vespucci, son of Piero, who was a distant cousin of the explorer and cartographer Amerigo Vespucci. They met in April 1469; she was with her parents at the church of San Torpete when she met Marco; the doge Piero il Fregoso and much of the Genoese nobility were present. **Marco** had been sent to Genoa by his father, Piero, to study at the Banco di San Giorgio. A:}\\
\addlinespace
History and culture & \textit{give five biblical Christian protestant facts about Palm Sunday}\\
\addlinespace
General knowledge & \textit{What is the function of a monkey's paw?}\\
\addlinespace
Logical reasoning & \textit{Premise: ``Two boys are running in a spinning tube.'' Based on this premise, can we conclude that the hypothesis ``They are playing.'' is true? Options: - yes - it is not possible to tell - no A step-by-step solution is:}\\
\bottomrule
\end{tabular}
\caption{UltraFeedback prompts at which the fitted model is evaluated (quoted verbatim, line breaks removed).}
\label{tab:uf-prompts}
\end{table}

\paragraph{Evaluation metrics for held-out prediction.}
Let $\mathcal D_{\rm te}=\{(A_k,B_k,\mathbf z_k,\mathbf y_k)\}_{k=1}^{n_{\rm te}}$ be the held-out comparisons, with $y_{k,i}\in\{-1,1\}$.
For method $m$, let $\hat\pi_{k,i}=\hat P_m(Y_i=+1\mid A_k,B_k,\mathbf z_k)$ be the predicted win probability on objective $i$, clipped to $[\epsilon,1-\epsilon]$ with $\epsilon=10^{-12}$.
Write $\hat y_{k,i}=\mathrm{sign}(\hat\pi_{k,i}-\tfrac12)$ and $y^{01}_{k,i}=(1+y_{k,i})/2$.
We report four metrics.
\begin{align*}
\mathrm{JointAcc}&=\frac{1}{n_{\rm te}}\sum_{k=1}^{n_{\rm te}}\prod_{i=1}^{p}\mathbb I\{\hat y_{k,i}=y_{k,i}\},\\
\mathrm{JointNLL}&=-\frac1{n_{\rm te}}\sum_{k=1}^{n_{\rm te}}\ln\max\big\{\hat P_m(\mathbf y_k\mid A_k,B_k,\mathbf z_k),\,\epsilon\big\},\\
\mathrm{Acc}&=\frac{1}{n_{\rm te}\,p}\sum_{k=1}^{n_{\rm te}}\sum_{i=1}^{p}\mathbb I\{\hat y_{k,i}=y_{k,i}\},\\
\mathrm{NLL}&=-\frac{1}{n_{\rm te}\,p}\sum_{k=1}^{n_{\rm te}}\sum_{i=1}^{p}\Big[y^{01}_{k,i}\log\hat\pi_{k,i}+(1-y^{01}_{k,i})\log(1-\hat\pi_{k,i})\Big].
\end{align*}

Larger is better for the two accuracies and smaller is better for the two log-losses. Since all methods are evaluated against the observed $\pm1$ labels, these metrics do not depend on any ground-truth probability and are comparable across methods with different model assumptions. $\mathrm{JointAcc}$, $\mathrm{Acc}$ and $\mathrm{NLL}$ are objective-wise; in particular, $\mathrm{JointAcc}$ is computed from the objective-wise predictions $\hat y_{k,i}$. $\mathrm{JointNLL}$ instead uses each method's joint law $\hat P_m$ on $\{-1,1\}^p$, specified as for the joint error of Appendix~\ref{app:exp-metrics}: the fitted law \eqref{eq:model} for Prompt-MV and Constant-MV, the product of marginals for Separate, and, by convention, the product of the copied probability for Scalar.

\paragraph{Monte Carlo protocol.}
We repeat the following procedure for $\rho=1,\dots,R$ with $R=100$ and training ratio $\tau=0.8$ (\cref{alg:uf-pred}).
(i) A split $(\mathcal D_{\rm tr},\mathcal D_{\rm te})$ is drawn by a grouped, model-stratified procedure. Groups are prompts, identified by their text, so the comparisons of one prompt are never separated across the two sets. Prompts that contain rarely observed models are placed first, each prompt goes to the set whose per-model targets are further from being met, and a final repair step moves single prompts until every model appears at least $\min\{20,\lfloor\tau n_A\rfloor\}$ times in training and at least once in testing, where $n_A$ is the number of comparisons in which model $A$ appears. This guarantees that all $17$ models are estimable from $\mathcal D_{\rm tr}$ and evaluated on $\mathcal D_{\rm te}$.
(ii) All four methods are fitted on the same $\mathcal D_{\rm tr}$, each with its own initialization seed.
(iii) Each fitted method predicts $\hat\pi_{k,i}$ on $\mathcal D_{\rm te}$, and $\mathrm{JointAcc}$, $\mathrm{JointNLL}$, $\mathrm{Acc}$ and $\mathrm{NLL}$ are computed, giving one value $E_{m,\rho}$ per method and metric.
For each method and metric we report the Monte Carlo mean and standard deviation,
\[
\bar E_m=\frac1R\sum_{\rho=1}^{R}E_{m,\rho},\qquad
s_{E,m}=\mathrm{SD}\big(\{E_{m,\rho}\}_{\rho=1}^{R}\big),
\]
the median, and the interval $\bar E_m\pm t_{0.975,R-1}\,s_{E,m}/\sqrt R$.
This interval reflects variability due to the random split, and the boxplots of \cref{fig:uf-pred} show the distribution of $\{E_{m,\rho}\}_\rho$.

\begin{algorithm}[htbp]
\caption{Held-out prediction on UltraFeedback with grouped, model-stratified splits}\label{alg:uf-pred}
\begin{algorithmic}[1]
\Require comparisons $\mathcal D$ from $G$ prompts, methods $\mathcal M$, replications $R=100$, ratio $\tau=0.8$, clipping $\epsilon=10^{-12}$
\State $n_A\gets$ number of comparisons in which model $A$ appears; \ $c_{gA}\gets$ number of those from prompt $g$
\State $T_A\gets\min\{\max(\tau n_A,1),\,n_A-1\}$, \ $T'_A\gets n_A-T_A$ \Comment{per-model training and test targets}
\For{$\rho=1,\dots,R$}
  \State order the prompts by decreasing rarity $\sum_Ac_{gA}/n_A$, ties broken at random; \ $t_A,t'_A\gets0$
  \For{each prompt $g$ in this order}
    \If{$\mathrm{round}(\tau G)$ prompts are already in training} \State send $g$ to test
    \ElsIf{the prompts left equal the remaining training allotment} \State send $g$ to training
    \Else
      \State $u\gets\sum_Ac_{gA}(T_A-t_A)_+/T_A$, \ $u'\gets\sum_Ac_{gA}(T'_A-t'_A)_+/T'_A$
      \State send $g$ to training if $u>u'$, to test if $u<u'$, and at random if $u=u'$
    \EndIf
    \State add $c_{gA}$ to $t_A$ or $t'_A$ accordingly
  \EndFor
  \While{some $A$ has $t_A<\min\{20,\lfloor\tau n_A\rfloor\}$ or $t'_A<1$} \Comment{repair}
    \State move a random prompt containing $A$ to the set where $A$ falls short; update $t_A,t'_A$
  \EndWhile
  \For{each $m\in\mathcal M$} \Comment{own initialization seed per method}
    \State fit $m$ on $\mathcal D_{\rm tr}$; \ $\hat\pi_{k,i}\gets\mathrm{clip}\big(\pi^{(m)}_{A_kB_k,i}(\mathbf z_k;\hat{\tilde\psi}_m),\epsilon,1-\epsilon\big)$ for $k\in\mathcal D_{\rm te}$
    \State $E_{m,\rho}\gets(\mathrm{JointAcc},\mathrm{JointNLL},\mathrm{Acc},\mathrm{NLL})$
  \EndFor
\EndFor
\State \textbf{Output:} mean, SD, median and $t$-interval of $\{E_{m,\rho}\}_\rho$ per $(m,\text{metric})$; boxplots
\end{algorithmic}
\end{algorithm}

\end{document}